%% file: example_paper.tex
\documentclass{article}

\usepackage{microtype}
\usepackage{graphicx}
\usepackage{subcaption}
\usepackage{booktabs} 

\usepackage{hyperref}

\usepackage[preprint]{icml2027}

\usepackage{amsmath}
\usepackage{amssymb}
\usepackage{mathtools}
\usepackage{amsthm}

\usepackage[capitalize,noabbrev]{cleveref}

\usepackage[utf8]{inputenc}
\usepackage[T1]{fontenc}
\usepackage{hyperref}
\usepackage{url}
\usepackage{booktabs}
\usepackage{amsfonts}
\usepackage{nicefrac}
\usepackage{microtype}
\usepackage{xcolor}
\usepackage{graphicx}
\usepackage{bm}
\usepackage{multirow}
\usepackage{algorithm}
\usepackage{algorithmic}

\usepackage{placeins}

\theoremstyle{plain}
\newtheorem{theorem}{Theorem}[section]
\newtheorem{proposition}[theorem]{Proposition}
\newtheorem{lemma}[theorem]{Lemma}
\newtheorem{corollary}[theorem]{Corollary}
\theoremstyle{definition}
\newtheorem{definition}[theorem]{Definition}

\theoremstyle{remark}
\newtheorem{remark}[theorem]{Remark}

\usepackage[textsize=tiny]{todonotes}

\icmltitlerunning{Lifted Geometry-Aligned GNNs for Max-$k$-Cut}

\newcommand{\R}{\mathbb{R}}
\newcommand{\one}{\bm{1}}
\newcommand{\indic}{\mathbf{1}}
\newcommand{\Dkl}{D_{\mathrm{KL}}}
\newcommand{\softmax}{\operatorname{Softmax}}
\newcommand{\diag}{\operatorname{diag}}
\newcommand{\tr}{\operatorname{Tr}}

\newcommand{\zero}{\bm{0}}

\begin{document}

\twocolumn[
  \icmltitle{Lifted Geometry-Aligned GNNs for Max-$k$-Cut}



  \icmlsetsymbol{equal}{*}

  \begin{icmlauthorlist}
    \icmlauthor{Yeqing Qiu}{sse,sribd}
    \icmlauthor{Ye Xue}{sysu}
    \icmlauthor{Akang Wang}{sribd,sds}
    \icmlauthor{Fan Xu}{tjueie}
    \icmlauthor{Ruoyu Sun}{sribd,sds}
    \icmlauthor{Qingjiang Shi}{sribd,tjucst}
    \icmlauthor{Zhi-Quan Luo}{sribd,cuhk}
  \end{icmlauthorlist}

\icmlaffiliation{sse}{School of Science and Engineering, The Chinese University of Hong Kong, Shenzhen, China}
\icmlaffiliation{sribd}{Shenzhen Research Institute of Big Data, Shenzhen, China}
\icmlaffiliation{sysu}{School of Intelligent Systems Engineering, Sun Yat-sen University, Shenzhen, China}
\icmlaffiliation{sds}{School of Data Science, The Chinese University of Hong Kong, Shenzhen, China}
\icmlaffiliation{tjueie}{College of Electronic and Information Engineering, Tongji University, Shanghai, China}
\icmlaffiliation{tjucst}{School of Computer Science and Technology, Tongji University, Shanghai, China}
\icmlaffiliation{cuhk}{The Chinese University of Hong Kong, Shenzhen, China}

  \icmlcorrespondingauthor{Qingjiang Shi}{shiqj@tongji.edu.cn}
  \icmlcorrespondingauthor{Zhi-Quan Luo}{luozq@cuhk.edu.cn}

  \icmlkeywords{Combinatorial Optimization, Architecture Design, Graph Neural Networks, Learning to Optimize}

  \vskip 0.3in
]



\printAffiliationsAndNotice{}  

\begin{abstract}
Max-$k$-Cut is a fundamental NP-hard combinatorial optimization problem. 
Although learning methods have shown promise, generic architectures often overlook the underlying problem geometry, potentially limiting generalization, while some approaches require costly instance-specific adaptation at inference.
In this paper, we introduce a family of KL divergences with node-specific weights for probability simplex relaxation, capturing node heterogeneity in the objective while respecting the simplex constraints.
Under a unit-mean constraint on the weights, normalized node degrees uniquely minimize the exact relative smoothness constant, yielding the Geometry-Aligned KL (GA-KL) divergence.
The resulting GA-KL mirror descent (GA-KL MD) provides an analytical solver tailored to the relaxed Max-$k$-Cut problem. 
We develop Lifted Geometry-Aligned Graph Neural Networks (LGA-GNNs) by lifting these updates into higher-dimensional latent spaces and incorporating trainable transformations to enhance representation ability.
Recurrent application of the learned operator enables further refinement at inference without increasing model size. 
Experiments on random geometric graphs (RGGs) with up to $10^6$ nodes, Gset instances, and diverse real-world networks demonstrate strong solution quality and practical scalability under matched runtime budgets for $k\in\{2, 3, 4, 5\}$. 
Moreover, LGA-GNN generalizes effectively to graphs that are $100\times$ larger and to heterogeneous real-world structures.
\end{abstract}

\input{sections/introduction}
\input{sections/preliminaries}

\input{sections/geometry}

\input{sections/lifting}
\input{sections/experiments}

\input{sections/conclusion}

\bibliography{example_paper}
\bibliographystyle{icml2027}

\newpage
\appendix
\onecolumn

\input{sections/appendix}


\end{document}

%% file: sections/introduction.tex
\section{Introduction}
\label{sec:intro}

Max-$k$-Cut is a fundamental NP-hard graph optimization problem that partitions the vertices of a weighted graph into $k$ groups to maximize the total weight of edges between groups~\citep{frieze1997improved}.
This objective naturally arises when assigning strongly connected vertex pairs to the same group is undesirable, such as frequency allocation and interference mitigation in wireless systems~\citep{eisenblatter2002frequency,qiu2025relaxed}, as well as related partitioning formulations in chip design~\citep{alpert1997multilevel} and statistical physics~\citep{mezard1987spin,d1997optimal}. The special case $k=2$, well known as MaxCut, is one of Karp’s 21 NP-complete decision problems~\citep{karp2010reducibility}.

Classical approaches to Max-$k$-Cut include exact solvers based on semidefinite branch-and-cut or mixed-integer optimization, which provide optimality certificates but can be computationally expensive on large instances~\citep{ghaddar2011branch,ge2022cardinal}.
Approximation algorithms typically start from semidefinite relaxations with randomized rounding, including the Goemans--Williamson method for $k=2$~\citep{goemans1995improved}, its extension to general $k$~\citep{frieze1997improved}, and approaches based on $\vartheta$-function relaxations~\citep{de2004approximate}.
To improve computational scalability, subsequent work develops memory-efficient SDP algorithms~\citep{shinde2021memory} and low-rank approaches for MaxCut, including rank-two relaxation heuristics~\citep{burer2002rank}, coordinate-descent methods~\citep{wang2017mixing}, and GPU-accelerated SDP solvers~\citep{han2026large}.
Discrete search heuristics include tabu search~\citep{kochenberger2013solving}, local search~\citep{benlic2013breakout,ma2017multiple}, and evolutionary frameworks~\citep{wu2012memetic,goudet2024large}.
Continuous and probabilistic formulations provide another route: FEM minimizes an annealed mean-field free energy~\citep{shen2025free}, while PDBO applies gradient descent--ascent to a continuous minimax reformulation~\citep{liu2025smoothing}.
MCPG optimizes a sampling distribution through Monte Carlo policy gradients with MCMC sampling and local-search filtering~\citep{chen2025monte}.
Despite these advances, obtaining high-quality solutions under tight computational budgets remains challenging on large graphs.

To improve scalability, \emph{learning to optimize} (L2O) trains parameterized optimizers over task distributions, exploiting distributional priors to solve unseen instances in fewer iterations and improve solution quality under comparable computational budgets~\citep{bengio2021machine,gasse2022machine,chen2024learning}.
Early work learns reinforcement learning policies that construct or iteratively improve graph partitions through sequential vertex-level decisions~\citep{khalil2017learning,barrett2020exploratory,barrett2022learning}.
\texttt{ANYCSP} learns a recurrent GNN policy for global search, sampling complete assignments with parallel updates across variables~\citep{tonshoff2022one}.
Although effective, these learned search methods can require substantial inference-time exploration on large graphs.

Unsupervised approaches include \texttt{RUN-CSP}, which learns recurrent message passing from a constraint-satisfaction objective and keeps the learned parameters fixed during inference~\citep{toenshoff2021graph}.
Another line of unsupervised GNN and hypergraph solvers optimizes relaxed objectives through per-instance parameter updates, followed by rounding~\citep{schuetz2022combinatorial,heydaribeni2024distributed,chen2026hypersat}. \citet{qiu2024ros} further combine pretraining with adaptation for each instance. 
These methods incur substantial inference latency and sensitivity to the adaptation budget, initialization, and hyperparameters, motivating architectures that exploit problem geometry to transfer effective update rules without per-instance parameter updates.

A useful route maps principled optimization updates to neural layers, combining explicit algorithmic structure with trainable transformations~\citep{monga2021algorithm}. 
Examples include LISTA~\citep{gregor2010learning}, ADMM-Net~\citep{yang2016deep}, PDHG-Net~\citep{li2024pdhg}, unrolled primal--dual GNNs~\citep{hadou2025unrolled}, and learned mirror descent~\citep{tan2023data}.
For graph optimization, OptGNN derives message-passing architectures from SDP relaxations~\citep{yau2024graph}.
However, principled geometry selection for transferable update rules on graphs remains comparatively underexplored.

In this work, we propose Lifted Geometry-Aligned Graph Neural Networks (LGA-GNNs), a principled L2O framework for Max-$k$-Cut.
We introduce a family of node-weighted KL divergences for the probability simplex relaxation, capturing node heterogeneity in the objective while respecting simplex constraints.
We show that normalized degrees uniquely minimize the relative smoothness constant of the relaxed objective. These weights define the Geometry-Aligned KL (GA-KL) divergence.
The resulting GA-KL mirror descent (GA-KL MD) provides an analytical solver tailored to the relaxed Max-$k$-Cut problem. 
To enhance representation ability, we lift these updates into higher-dimensional latent spaces and incorporate trainable transformations to obtain a richer class of update rules. 
Recurrent application of the learned operator enables progressive refinement at inference with fixed parameters, without increasing model size.

Our main contributions are as follows:
\begin{itemize}
    \item \textbf{Geometry-Aligned Divergence.} We derive an exact spectral expression for the relative smoothness constant under node-weighted KL divergences and prove that normalized degrees uniquely minimize it.
    \item \textbf{Expressive Lifting.} We extend GA-KL MD to a richer class of learnable updates and prove that a finite-width LGA-GNN can represent an output with an arbitrarily small residual under the GA-KL map.
    \item \textbf{Efficient Recurrent Refinement.} Reusing a shared learned operator with fixed inference-time parameters enables deeper refinement without parameter updates or growth in model size.
    \item \textbf{Comprehensive Empirical Evaluation.} Experiments on random geometric graphs (RGGs), Gset, and diverse real-world networks demonstrate strong solution quality and practical scalability under matched computational budgets for $k\in\{2,3,4,5\}$.
    Moreover, LGA-GNNs generalize effectively to graphs that are $100\times$ larger and to heterogeneous real-world structures.
\end{itemize}

\begin{figure*}[t]
    \centering
    \includegraphics[width=0.9\linewidth]{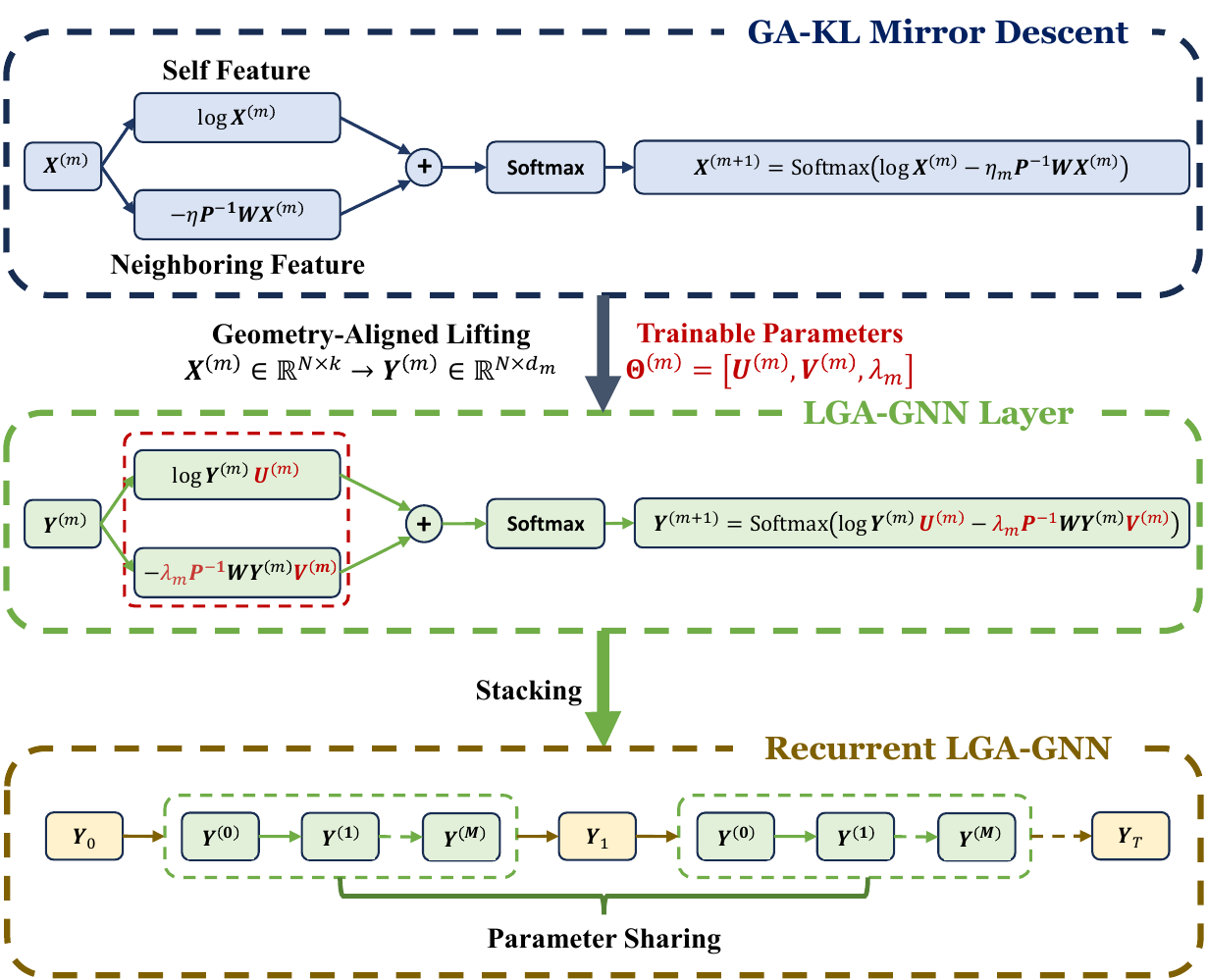}
    \caption{Overview of LGA-GNN. GA-KL mirror updates are lifted into trainable layers, which are stacked into a refinement operator reused with shared parameters across recurrent steps.}
    \label{fig:mdgnn}
\end{figure*}

%% file: sections/preliminaries.tex
\section{Preliminaries: Max-$k$-Cut Problem}
\label{sec:problem}

Let $\mathcal G=(\mathcal V,\mathcal E)$ be an undirected graph with $\mathcal V=[N]$ and a non-negative adjacency matrix $W\in\mathbb{R}_+^{N\times N}$. We exclude self-loops and isolated vertices, as they do not affect the partition objective and can be removed during preprocessing. For an assignment $ r\in[k]^N$, Max-$k$-Cut is
\begin{equation}
    \max_{r\in[k]^N} \quad \text{Cut}(r)=\sum_{(i,j)\in\mathcal{E}} W_{ij}\indic\{r_i\neq r_j\}. \label{prob:original}
\end{equation}
Using one-hot rows $X_i= e_{r_i}$ gives the equivalent quadratic form in minimization
\begin{align*}
    \min_{X}\quad & f(X)\coloneqq \frac12\tr( X^\top W X), \\
    \qquad \text{s.t.}\quad  & X_i\in\{ e_1,\ldots, e_k\},\quad \forall i\in\mathcal V.
\end{align*}
Let $\Delta_k\coloneqq\{ x\in\R_+^k:\one^\top x=1\}$ and $\Delta_k^N$ denote the Cartesian product of $N$ simplices. Replacing the one-hot constraint by its convex hull yields the probability simplex relaxation~\citep{qiu2024ros}
\begin{equation}
    \min_{ X\in\Delta_k^N} \quad f(X).
    \label{prob:relaxed}
\end{equation}
This probability simplex relaxation establishes an equivalence between the discrete and continuous problems in expectation~\citep{qiu2024ros} and admits a conditional expectation recovery (CER) algorithm that recovers a discrete solution from any feasible relaxed solution without worsening the objective loss~\citep{qiu2026congruence}, as shown in Appendix \ref{app:cer}.

%% file: sections/geometry.tex
\section{Geometry-Aligned KL Divergence for Max-$k$-Cut}
\label{sec:geometry}

\subsection{Geometry-Aligned Divergence}

A geometry for the relaxed problem~\eqref{prob:relaxed} specifies how changes between feasible assignments are measured. Bregman divergences provide a general mechanism for encoding such geometry. Given a strictly convex differentiable generator $\omega$, its associated Bregman divergence is
\begin{equation*}
    B_\omega(Y, X)=\omega(Y)-\omega(X)-\langle\nabla\omega(X),Y-X\rangle
\end{equation*}
where different choices of $\omega$ induce different notions of proximity~\citep{bregman1967relaxation,beck2017first}. For Max-$k$-Cut, the generator should reflect two complementary structures:
\begin{itemize}
    \item \textbf{Constraint geometry.} Each row of $X$ is a probability distribution on the simplex.
    \item \textbf{Objective geometry.} The quadratic objective couples node variables through the adjacency matrix $W$, and the strength of these interactions varies across nodes.
\end{itemize}
These structures motivate a node-wise weighted KL divergence. Specifically, given $p\in\R_{++}^N$ satisfying $\one^\top p=N$, define the weighted negative entropy and its induced Bregman divergence by
\begin{equation}
    \begin{aligned}
        &\omega(X;p)=\sum_{i=1}^N p_i\sum_{c=1}^k X_{ic}\log X_{ic},\\ 
        &B_\omega(Y,X;p)=\sum_{i=1}^N p_i\Dkl(Y_{i}\Vert X_{i}).
    \end{aligned}
    \label{eq:weighted_kl}
\end{equation}
Multiplying all entries of $p$ by a common scalar rescales the divergence without changing its relative weighting across nodes. The unit-average constraint $\one^\top p=N$ therefore selects a canonical representative, places all candidate geometries on a common scale, and makes $p=\one$ the natural uniform reference~\citep{qiu2025relaxation}.

We measure how well a weighted-KL geometry matches the objective through relative smoothness, which bounds the deviation of the objective from its first-order approximation.
\begin{theorem}[Exact relative smoothness under weighted KL]
\label{thm:relative_smoothness}
Fix $k\ge 2$ and $p\in\R_{++}^N$ with $\one^\top p=N$.
Let $P=\diag(p)$ and
$L_p=\lambda_{\max}(P^{-1/2}WP^{-1/2})$.
For all $X,Y\in\Delta_k^N$,
\begin{equation}
    f(Y)\le f(X)+\langle WX,Y-X\rangle
    +\tfrac{L_p}{2}B_\omega(Y,X;p).
    \label{eq:relative_smoothness}
\end{equation}
For each fixed $W$ and $p$, the constant $L_p/2$ is sharp.
\end{theorem}

Since the exact relative smoothness constant is $L_p/2$, the optimal weights solve
\begin{equation}
\begin{aligned}
    \min_{p\in\R_{++}^N}\quad \lambda_{\max} \left( P^{-1/2} W P^{-1/2}\right),\quad \text{s.t.}\  \one^\top p=N.
\end{aligned}
\label{prob:geometry_selection}
\end{equation}
The normalization fixes the overall scale of the geometry, so the optimization redistributes weight across nodes instead of enlarging all weights simultaneously.

\begin{theorem}[Optimal geometry for nonnegative graphs]
\label{thm:nonnegative}
For nonnegative edge weights and $d_i>0$ for all $i$, the unique solution of~\eqref{prob:geometry_selection} is
\begin{equation}
    \begin{aligned}
        p_i^\star=\frac{d_i}{\bar d}, \text{ and }L_{ p^\star}=\bar d,
    \end{aligned}
\end{equation}
where $d_i=\sum_{j=1}^N W_{ij}$ and $\bar d=N^{-1}\sum_{i=1}^N d_i$.
\end{theorem}

The minimum relative smoothness constant is therefore $\bar d/2$. The optimal geometry scales each node's interaction term by $\bar d/d_i$, yielding degree-normalized aggregation up to a common factor.
\begin{corollary}[Comparison with uniform KL]
\label{cor:nondegradation}
The weights $p^\star$ in Theorem~\ref{thm:nonnegative} define the \emph{Geometry-Aligned KL} (GA-KL) divergence via~\eqref{eq:weighted_kl}.
The exact relative smoothness constants satisfy
\begin{equation*}
    \frac{L_{p^\star}}{2}=\frac{\bar d}{2}
    \le \frac{L_{\one}}{2}=\frac{\lambda_{\max}(W)}{2}.
\end{equation*}
Equality holds if and only if all weighted degrees are equal.
\end{corollary}

\subsection{Mirror Descent Induced by GA-KL}
\label{sec:gakl_md}

Mirror descent minimizes a local linear approximation of the objective regularized by a Bregman divergence. Given the current iterate $ X$, the GA-KL geometry produces
\begin{equation}
    \begin{aligned}
     X^+=\arg\min_{ Y\in\Delta_k^N}\Bigg\{&f(X)+ \left\langle\nabla f(X), Y- X\right\rangle\\
     &+\frac1\eta B_\omega(Y, X;{p})\Bigg\}.
    \end{aligned}
    \label{eq:general_md}
\end{equation}
Euclidean and uniform KL divergences recover projected gradient descent and exponentiated gradient descent on the simplex, respectively~\citep{kivinen1997exponentiated,beck2003mirror}. Substituting the selected GA-KL weights gives a similarly explicit update with node-adaptive scaling.

\begin{proposition}[Closed form GA-KL mirror update]
\label{prop:gakl_update}
Let $p=p^\star$ be the optimal node weights by Theorem~\ref{thm:nonnegative}. For a strictly positive $X\in\mathrm{ri}(\Delta_k^N)$, the solution of~\eqref{eq:general_md} is
\begin{equation}
     X^+ =\softmax\left(\log X-\eta P^{-1}WX\right) \eqqcolon\mathcal T(X;\eta, p),
    \label{eq:gakl_update}
\end{equation}
where the logarithm is applied entrywise, and softmax is applied row-wise.
\end{proposition}

\begin{definition}[First-order stationary]
    \label{defn:stationary}
    Let $p=p^\star$ be the optimal node weights by Theorem~\ref{thm:nonnegative}. $X\in\Delta_k^N$ is first-order stationary if $\langle \nabla f(X), Y-X\rangle\ge 0$ for all $Y\in\Delta_k^N$. Equivalently, $X\in\mathrm{ri}(\Delta_k^N)$ is first-order stationary if and only if 
    \begin{align}
        S(X)\coloneqq B_\omega(X^+,X;p^\star)=0, \ X^+=\mathcal{T}(X;\eta, p^\star).
    \end{align}
\end{definition}

The quadratic structure of $f$ yields a descent bound for a range of constant step sizes.
\begin{theorem}[Convergence rate of GA-KL MD]
\label{thm:gakl_convergence}
Let $p=p^\star$ and $\lVert W\rVert_{1,1}:=\sum_{i,j=1}^N \lvert W_{ij}\rvert$.
Starting from any $X^{(0)}\in\mathrm{ri}(\Delta_k^N)$, apply~\eqref{eq:gakl_update} with a fixed $0<\eta<4/L_p$. For every $M\ge 1$,
\begin{align*}
    \min_{0\le m<M} S(X^{(m)}) \le \frac{\lVert W\rVert_{1,1}}{2M(\eta^{-1}-L_p/4)}.
\end{align*}
\end{theorem}

\begin{remark}[Comparison at a common step size]
For any $0<\eta<4/L_{\one}$, the bound on the corresponding Bregman step residual is no larger for GA-KL than for uniform KL. By Corollary~\ref{cor:nondegradation}, it is strictly smaller when the weighted degrees are unequal.
\end{remark}

Although the GA-KL mirror update is aligned with the geometry of the relaxed problem, it remains a fixed analytical iteration in the original $k$-dimensional assignment space. 
Its representational capacity is therefore restricted to a prescribed family of trajectories. We next lift the simplex states into higher-dimensional latent spaces and parameterize both the mirror transformation and the graph-interaction transformation. 
Complete proofs of the theoretical results in this section are collected in Appendix~\ref{app:geometry_proofs}.

%% file: sections/lifting.tex
\section{Lifted Geometry-Aligned GNNs}
\label{sec:lga}

\subsection{Design of Lifted Geometry-Aligned GNNs}

Each GA-KL mirror update in~\eqref{eq:gakl_update} of variable $i$ consists of three steps:
\begin{enumerate}
    \item[(i)] \textbf{Mirror map:} applying $\log(X^{(m)}_i)$ to map simplex variables into dual coordinates.
    \item[(ii)] \textbf{Gradient step with geometry scaling:} incorporating $-\frac{\eta}{p_i}\sum_{j}W_{ij}X_j^{(m)}$.
    \item[(iii)] \textbf{Softmax retraction:} mapping the result back to $\Delta_k^N$ by applying softmax to each row.
\end{enumerate}

Each $X_i^{(m)}$ represents node $i$ by a probability vector over partitions. With $p=p^\star$, the interaction $p_i^{-1}\sum_j W_{ij}X_j^{(m)}$ is a scaled weighted average of neighboring states.
Thus, the selected KL geometry yields degree-normalized aggregation, while the logarithmic mirror map and softmax
preserve the simplex structure.
This interpretation motivates our learnable architecture.

To enhance representation ability while retaining this structure, we lift the node states to higher-dimensional latent embeddings. Concretely, we generalize
\begin{equation*}
     X^{(m)}\in\Delta_k^N
    \quad\Longrightarrow\quad
     Y^{(m)}\in\Delta_{d_m}^N,
    \qquad d_m\ge k.
\end{equation*}
The mirror map and graph interaction are extended as
\begin{equation*}
\begin{aligned}
    &\log( X^{(m)})\  \Longrightarrow\  \log( Y^{(m)}) U^{(m)},\\
     &P^{-1} W X^{(m)}\  \Longrightarrow\ P^{-1} W Y^{(m)} V^{(m)},
\end{aligned}
\end{equation*}
where $ U^{(m)}$ maps the dual variables to the next latent dimension and $ V^{(m)}$ adapts the graph-based message passing to the underlying data distribution. We retain softmax to ensure feasibility in the next probability simplex.

Accordingly, each lifted layer generalizes one GA-KL iteration through trainable transformations:
\begin{equation}
    \begin{aligned}
     Y^{(m+1)}=\softmax \Big(&\log( Y^{(m)}) U^{(m)} \\ 
      &-\lambda_m P^{-1} W Y^{(m)} V^{(m)}\Big),
    \end{aligned}
    \label{eq:lga_layer}
\end{equation}
where $ U^{(m)}, V^{(m)}\in\R^{d_m\times d_{m+1}}$ and $\lambda_m\in\R$ are trainable, with $d_0=d_M=k$ and internal widths $d_m\ge k$. Stacking $M$ such layers yields an LGA-GNN. The trainable transformations enlarge the update family while the architecture retains an explicit realization of the GA-KL updates.

\begin{theorem}[Layerwise alignment with GA-KL updates]
\label{thm:alignment}
Fix $k\ge2$, $M\ge1$, $\eta>0$, and widths $d_0=d_M=k$, $d_m\ge k$.
For each instance $W$, let $p=p^\star(W)$ be the optimal node weights by Theorem~\ref{thm:nonnegative}.
For every $\varepsilon_{\mathrm{align}}>0$, there exists an $M$-layer LGA-GNN with parameters $\Theta=\{U^{(m)},V^{(m)},\lambda_m\}_{m=0}^{M-1}$, independent of $N$, $W$, and the initialization, such that for \textbf{all} Max-$k$-Cut instances $W$ and for \textbf{any} initialization $Y^{(0)}=X^{(0)}\in\mathrm{ri}(\Delta_k^N)$, the layer outputs $Y^{(m)}$ and GA-KL MD iterates $X^{(m)}$ satisfy
\begin{equation}
    \max_{i\in[N]}
    \left\lVert
    Y^{(m)}_i-
    \begin{bmatrix}X^{(m)}_i&\zero_{d_m-k}\end{bmatrix}
    \right\rVert_1
    \le\varepsilon_{\mathrm{align}}
    \label{eq:alignment}
\end{equation}
for every $0\le m\le M$.
\end{theorem}

Theorem~\ref{thm:alignment} establishes representation inclusion for arbitrary prescribed lifted widths, using one parameter construction uniformly across graph sizes, instances, and strictly positive initializations.
Combined with the finite-iteration GA-KL guarantee, this inclusion shows that LGA-GNN can represent an output with a small residual under the analytical GA-KL map.

\begin{theorem}[Representation of GA-KL near-stationarity via normalized outputs]
\label{thm:stationarity_lga}
Fix $k\ge2$ and $C_W>0$, and set $\eta=(C_W+1)^{-1}$.
For every $\varepsilon_{\mathrm{stat}}>0$, let $M=\lceil2C_W/\varepsilon_{\mathrm{stat}}\rceil$ and choose widths $d_0=d_M=k$, $d_m\ge k$.
For each instance $W$, let $p=p^\star(W)$ be the optimal node weights by Theorem~\ref{thm:nonnegative}.
For every $\varepsilon_{\mathrm{align}}>0$, there exists an $M$-layer LGA-GNN with parameters $\Theta=\{U^{(m)},V^{(m)},\lambda_m\}_{m=0}^{M-1}$, independent of $N$, $W$, and the initialization, such that for \textbf{all} Max-$k$-Cut instances $W$ satisfying $\lVert W\rVert_{1,1}\le C_W$ and \textbf{any} initialization $Y^{(0)}=X^{(0)}\in\mathrm{ri}(\Delta_k^N)$, the same parameters satisfy~\eqref{eq:alignment}, and at least one normalized layer output $\widehat Y^{(m)}\in\Delta_k^N$, $0\le m<M$, satisfies
\begin{equation}
    S(\widehat Y^{(m)})\le\varepsilon_{\mathrm{stat}}.
    \label{eq:lga_stationarity}
\end{equation}
Here, the first $k$ channels are normalized rowwise as
$\widehat Y^{(m)}_{ic}=Y^{(m)}_{ic}/\sum_{j=1}^kY^{(m)}_{ij}$ for $i\in[N]$, $c\in[k]$.
\end{theorem}

\subsection{Recurrent Refinement via Parameter Sharing}
\label{sec:recurrent}

The LGA-GNN with $M$ layers defines a recurrent refinement operator $\mathcal F_{\Theta}$ that maps a relaxed solution in $\Delta_k^N$ to a refined solution. Given Gaussian logits $ H\in\R^{N\times k}$, we initialize $ Y_0=\softmax( H)\in\Delta_k^N$ and recursively apply the same operator,
\begin{equation*}
     Y_{t+1}=\mathcal F_{\Theta}(Y_t),
    \qquad t=0,1,\ldots,T-1.
\end{equation*}
Reusing the same parameters extends the search horizon without increasing model size. Since learned updates may be nonmonotone, inference retains the best relaxed solution encountered.

\subsection{Network Training and Inference}
\label{sec:training}

We define the multi-step empirical objective
\begin{equation}
\begin{aligned}
    \min_{\Theta}\quad\mathcal L_{\Theta}&:=\frac{1}{\lvert\mathcal D\rvert}\sum_{W\in\mathcal D}\sum_{t=1}^{T_{\mathrm{train}}}\frac{f(Y_t)}{\lvert\mathcal E_W\rvert},\\
    \mathrm{s.t.}\quad Y_{t+1}&=\mathcal F_{\Theta}(Y_t),\quad t=0,\ldots,T_{\mathrm{train}}-1.
\end{aligned}
\label{eq:train_objective}
\end{equation}
We optimize a detached-state surrogate: at each refinement step $t$, we hold $Y_{t-1}$ fixed, differentiate only $f(\mathcal F_\Theta(Y_{t-1}))/\lvert\mathcal E_W\rvert$, take one optimizer update, and detach $Y_t$ before continuing.

\begin{remark}[Empirical risk containment]
\label{rem:risk}
For a finite training set and recurrent horizon, let $\mathcal L_{\mathrm{GAKL}}$ denote the edge-normalized empirical objective in~\eqref{eq:train_objective} produced by the analytical GA-KL updates under the same initialization and a common step size, with $M$ analytical updates per recurrent step.
For every $\delta>0$, there exists a parameter-shared recurrent LGA-GNN satisfying
\begin{equation}
    \begin{aligned}
    \mathcal L_\Theta&\le\mathcal L_{\mathrm{GAKL}}+\delta, \text{ and hence } \inf_\Theta\mathcal L_\Theta&\le\mathcal L_{\mathrm{GAKL}}.
    \end{aligned}
    \label{eq:risk_containment}
\end{equation}
\end{remark}

At inference, we freeze $\Theta$ and retain the best relaxed solution over $T_{\mathrm{infer}}$ recurrent steps:
\begin{equation*}
    t^\star = \arg\min_{0 \le t \le T_{\mathrm{infer}}} f({Y}_t), \qquad 
     Y^\star =  Y_{t^\star}.
\end{equation*}
The complete training and inference procedure is summarized in Appendix~\ref{app:implementation-details}.  Proofs and supporting constructions for the representation results in this section are collected in Appendix~\ref{app:representation}.

%% file: sections/experiments.tex
\section{Numerical Evaluation}
\label{sec:experiments}

\subsection{Experimental Setup}

We evaluate \texttt{LGA-GNN} against a diverse set of baselines for Max-$k$-Cut. Appendix~\ref{app:implementation-details} shows the implementation details of \texttt{LGA-GNN} and runtime measurements.

\paragraph{Baseline Algorithms.} We compare our method against the following baselines:
(i)~\texttt{Mixing}~\citep{wang2017mixing}: a low-rank coordinate descent method for the Goemans--Williamson SDP relaxation~\citep{goemans1995improved}, used for $k=2$.
(ii)~\texttt{cuLoRADS}~\citep{han2026large}: a GPU-accelerated low-rank SDP solver instantiated on the same relaxation, used for $k=2$.
(iii)~\texttt{Rank-2}~\citep{burer2002rank}: a Burer--Monteiro factorization-based SDP solver with rank $2$, used for $k=2$.
(iv)~\texttt{BLS}~\citep{benlic2013breakout}: a breakout local search heuristic for Max-Cut, used for $k=2$.
(v)~\texttt{MCPG}~\citep{chen2025monte}: a Monte Carlo policy gradient method combining MCMC sampling with local-search filtering, used for $k=2$.
(vi)~\texttt{FEM}~\citep{shen2025free}: a gradient-based method that minimizes an annealed mean-field free energy.
(vii)~\texttt{PDBO}~\citep{liu2025smoothing}: a primal-dual framework that applies gradient descent--ascent to a continuous minimax reformulation of binary optimization.
(viii)~\texttt{COPT}~\citep{ge2022cardinal}: a commercial MIQP solver for the discrete problem.
(ix)~\texttt{RUN-CSP}~\citep{toenshoff2021graph}: an unsupervised recurrent GNN solver for maximum constraint satisfaction.
(x)~\texttt{ANYCSP}~\citep{tonshoff2022one}: an RL approach using GNNs to learn global search heuristics for constraint satisfaction.
(xi)~\texttt{PI-GNN}~\citep{schuetz2022combinatorial}: an unsupervised GNN solver based on continuous relaxations of discrete objectives.
(xii)~\texttt{HypOp}~\citep{heydaribeni2024distributed}: an unsupervised hypergraph neural solver for combinatorial optimization.
(xiii)~\texttt{ROS}~\citep{qiu2024ros}: a relax-optimize-and-sample framework based on unsupervised GNNs for Max-$k$-Cut.

\paragraph{Testing Datasets.}
We evaluate Max-$k$-Cut for $k\in\{2,3,4,5\}$ on the following benchmarks. Each time-budgeted evaluation is repeated over five independent runs.
\begin{itemize}
    \item \textbf{Random geometric graphs (RGGs)} \citep{qiu2025relaxation}: Vertices are sampled uniformly from the unit square, and pairs are connected within a radius chosen for a target mean degree of $16$.
    We use graph sizes $N\in\{10^2,10^3,10^4,10^5,10^6\}$, generating ten independent graphs at each size for a total of $50$ instances.
    The same graphs are evaluated for all four values of $k$.
    \item \textbf{Gset} \citep{ye2003}:
    A standard graph benchmark suite containing toroidal, planar, and random graphs.
    We evaluate its $35$ instances with unit positive edge weights, with $N$ ranging from $800$ to $10{,}000$.
    Their edge densities range from approximately $0.02\%$ to $6\%$.
    \item \textbf{Real-world datasets} \citep{snapnets,yang2016revisiting}:
    We consider $14$ graphs: two citation networks (Cora and cit-HepTh), three coauthorship networks (ca-GrQc, ca-HepTh, and ca-CondMat), two communication networks (email-Eu-core and CollegeMsg), four social networks (LastFM-Asia, Deezer-Europe, Twitch-FR, and Twitch-RU), and three Wikipedia article networks (Chameleon, Crocodile, and Squirrel).
    All datasets are converted into undirected simple graphs by removing self-loops and duplicate edges. 
    For Cora, we retain the largest connected component.
    The resulting graphs range from $N=1{,}005$ to $28{,}281$ nodes and contain between $5{,}069$ and $352{,}285$ edges. The specific statistics of testing datasets are shown in Appendix~\ref{app:implementation-details}. 
\end{itemize}

\begin{table*}[!t]
\centering
\caption{
Solution quality comparison under the runtime budgets of \texttt{LGA-GNN} with $T_{\mathrm{infer}}=100$, with \texttt{COPT (1 h)} results included as a one-hour reference. 
Valid reports the number of instances for which every run returns a feasible solution within budget, out of the total. 
On each instance, methods that fail this requirement are ranked below valid methods and lose pairwise comparisons against them.
Avg. Cut is the mean cut percentage across instances and is omitted (---) unless all instances are valid. 
Avg. rank is the average rank across evaluated instances. 
W/T/L counts the wins, ties, and losses of \texttt{LGA-GNN} against each baseline, based on mean Cut.
$p_{\mathrm{Holm}}$ gives two-sided exact sign-test $p$-values on valid instance pairs, with Holm correction across baselines within each $(k,\text{dataset group})$ block.
}
\label{tab:main-summary}
\input{sections/table_body}
\end{table*}

\begin{figure}
    \centering
    \includegraphics[width=0.95\linewidth]{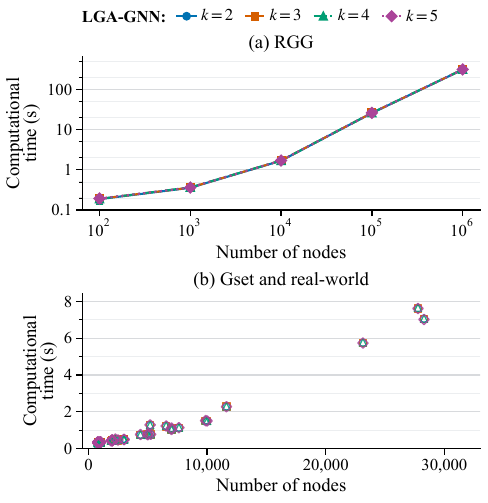}
    \caption{Computational time of \texttt{LGA-GNN} with $T_{\mathrm{infer}}=100$ on (a) RGGs and (b) Gset and real-world instances.}
    \label{fig:computational-time}
\end{figure}

\subsection{Main Results}
\label{sec:main-results}

Table~\ref{tab:main-summary} summarizes solution quality on RGGs, Gset, and real-world instances for $k\in\{2,3,4,5\}$, while Figure~\ref{fig:computational-time} reports the runtime of \texttt{LGA-GNN}, which defines the common computational budget.
We normalize the cut value as $100\times\mathrm{Cut}/|\mathcal{E}|$, where higher values are better.
For each instance and $k$, baselines are assigned the end-to-end runtime of \texttt{LGA-GNN} with $T_{\mathrm{infer}}=100$ as their wall-clock limit.
We additionally report \texttt{COPT (1 h)} as a one-hour reference.
Figure~\ref{fig:computational-time} plots the computational time against graph size on RGGs in panel~(a) and Gset and real-world instances in panel~(b).
Objective--time curves on all three benchmarks are provided in Appendix~\ref{app:obj-time}.

\paragraph{RGGs.}
We first evaluate in-distribution generalization and extrapolation to larger graphs on RGGs.
Under matched runtime budgets, \texttt{LGA-GNN} achieves the best or tied-best Cut in $198$ of the $200$ instance--$k$ settings.
Compared with \texttt{FEM}, it improves the average Cut by $0.06$, $0.36$, $0.34$ and $0.32$ percentage points for $k=2,3,4,5$, respectively.
Although trained only on graphs with at most $10^4$ nodes, \texttt{LGA-GNN} generalizes directly to graphs that are $100\times$ larger without retraining, processing the $10^6$-node instances in approximately $316$--$318$ seconds across the four values of $k$.
Against the one-hour \texttt{COPT} reference, \texttt{LGA-GNN} records $198$ wins, one tie, and one loss across the $200$ RGG instance--$k$ settings, including $118$ wins in the $120$ settings where \texttt{COPT} returns a feasible solution.
These results indicate that the advantage of \texttt{LGA-GNN} extends beyond rapid convergence under tight budgets to strong solution quality against a solver given substantially more time.

\paragraph{Gset and Real-World Graphs.}
We next evaluate out-of-distribution generalization on Gset and real-world networks, covering diverse graph types and heterogeneous structures beyond the training RGGs.
Under matched runtime budgets, \texttt{LGA-GNN} achieves the best or tied-best Cut in $153$ of the $196$ instance--$k$ settings.
Relative to the strongest baseline on each instance, it improves Cut by an average of $0.02$, $0.47$, $0.34$, and $0.44$ percentage points for $k=2,3,4,5$, respectively.
Its advantage is particularly consistent on Gset, where it achieves the best or tied-best Cut on all $35$ instances for both $k=4$ and $k=5$.
Across the $196$ instance--$k$ settings on Gset and the real-world graphs, \texttt{LGA-GNN} also outperforms the one-hour \texttt{COPT} reference in $173$ settings and ties in $18$, with average Cut improvements ranging from $1.53$ to $3.51$ percentage points across the four values of $k$.
These results demonstrate effective transfer from synthetic RGGs to diverse benchmark and real-world structures without retraining, with computational times ranging from approximately $0.3$ to $7.7$ seconds.

\paragraph{Ablation Study.}
We conduct comprehensive ablation studies in Appendix~\ref{app:ablation}. 
The architecture ablation in Appendix~\ref{app:signed-geometry-ablation} isolates the GA-KL divergence's contribution. 
\texttt{LGA-GNN} achieves higher mean Cut than matched generic \texttt{GNN} and \texttt{Uniform-KL-GNN} across the 14 real-world graphs for all $k\in\{2,3,4,5\}$, supporting the effectiveness of the GA-KL design. Further experiments on RGGs in Appendix~\ref{app:lga-ablation-details} show that increasing depth improves solution quality with diminishing gains as performance approaches saturation.
At depth $20$, the width-$k$ network already outperforms both analytical MD methods run for up to $300{,}000$ iterations. Wider networks yield modest additional gains.
Finally, the ablation on recurrent steps shows that $T_{\mathrm{train}}=5$ steps yield the highest mean Cut, while increasing inference iterations $T_{\mathrm{infer}}$ further improves solution quality at the cost of longer runtime.

%% file: sections/table_body.tex
\begingroup
\fontsize{9}{10}\selectfont
\setlength{\tabcolsep}{2.4pt}
\renewcommand{\arraystretch}{1.0}
\begin{tabular*}{\textwidth}{@{\extracolsep{\fill}}*{11}{l}@{}}
\toprule
 & \multicolumn{5}{c}{RGG instances} & \multicolumn{5}{c}{Gset and real-world instances} \\
\cmidrule(lr){2-6}\cmidrule(l){7-11}
Method & Valid & \begin{tabular}[c]{@{}l@{}}Avg. Cut\\(\%) $\uparrow$\end{tabular} & W/T/L & Avg. rank $\downarrow$ & $p_{\mathrm{Holm}}$ & Valid & \begin{tabular}[c]{@{}l@{}}Avg. Cut\\(\%) $\uparrow$\end{tabular} & W/T/L & Avg. rank $\downarrow$ & $p_{\mathrm{Holm}}$ \\
\midrule
\multicolumn{11}{@{}l}{\boldmath$k=2$} \\[-1pt]
\textbf{\texttt{LGA-GNN}} & $50/50$ & $\mathbf{62.477}$ & --- & $\mathbf{1.41}$ & --- & $49/49$ & $\mathbf{71.004}$ & --- & $\mathbf{2.20}$ & --- \\
\texttt{FEM} & $50/50$ & $62.413$ & $46/4/0$ & $3.58$ & $3.41\times10^{-13}$ & $49/49$ & $70.595$ & $35/1/13$ & $3.89$ & $4.18\times10^{-3}$ \\
\texttt{PDBO} & $50/50$ & $61.956$ & $50/0/0$ & $5.22$ & $2.49\times10^{-14}$ & $49/49$ & $69.059$ & $46/0/3$ & $7.00$ & $4.19\times10^{-10}$ \\
\texttt{cuLoRADS} & $47/50$ & --- & $50/0/0$ & $7.98$ & $1.85\times10^{-13}$ & $46/49$ & --- & $46/2/1$ & $9.60$ & $5.12\times10^{-11}$ \\
\texttt{Mixing} & $46/50$ & --- & $45/5/0$ & $7.37$ & $1.00\times10^{-11}$ & $49/49$ & $69.808$ & $44/3/2$ & $7.05$ & $2.46\times10^{-10}$ \\
\texttt{Rank-2} & $50/50$ & $62.224$ & $40/10/0$ & $3.61$ & $1.82\times10^{-11}$ & $49/49$ & $70.752$ & $45/2/2$ & $4.40$ & $1.44\times10^{-10}$ \\
\texttt{BLS} & $50/50$ & $61.392$ & $40/10/0$ & $4.99$ & $1.82\times10^{-11}$ & $49/49$ & $70.567$ & $28/2/19$ & $3.54$ & $2.43\times10^{-1}$ \\
\texttt{ANYCSP} & $30/50$ & --- & $44/6/0$ & $8.34$ & $3.58\times10^{-7}$ & $41/49$ & --- & $42/2/5$ & $6.47$ & $9.72\times10^{-6}$ \\
\texttt{RUN-CSP} & $40/50$ & --- & $50/0/0$ & $10.47$ & $1.82\times10^{-11}$ & $49/49$ & $69.308$ & $46/2/1$ & $9.36$ & $7.50\times10^{-12}$ \\
\texttt{PI-GNN} & $40/50$ & --- & $50/0/0$ & $12.77$ & $1.82\times10^{-11}$ & $49/49$ & $49.734$ & $49/0/0$ & $13.59$ & $4.97\times10^{-14}$ \\
\texttt{HypOp} & $40/50$ & --- & $50/0/0$ & $9.93$ & $1.82\times10^{-11}$ & $49/49$ & $67.213$ & $48/0/1$ & $10.76$ & $2.13\times10^{-12}$ \\
\texttt{ROS} & $28/50$ & --- & $50/0/0$ & $11.89$ & $2.98\times10^{-8}$ & $45/49$ & --- & $49/0/0$ & $11.18$ & $7.39\times10^{-13}$ \\
\texttt{MCPG} & $20/50$ & --- & $45/5/0$ & $10.36$ & $6.10\times10^{-5}$ & $35/49$ & --- & $49/0/0$ & $10.48$ & $4.07\times10^{-10}$ \\
\texttt{COPT} & $20/50$ & --- & $50/0/0$ & $12.87$ & $3.81\times10^{-6}$ & $19/49$ & --- & $47/2/0$ & $13.68$ & $4.58\times10^{-5}$ \\
\texttt{COPT (1 h)} & $30/50$ & --- & $49/1/0$ & $9.21$ & $1.86\times10^{-8}$ & $49/49$ & $69.473$ & $44/2/3$ & $6.80$ & $1.23\times10^{-9}$ \\
\midrule
\multicolumn{11}{@{}l}{\boldmath$k=3$} \\[-1pt]
\textbf{\texttt{LGA-GNN}} & $50/50$ & $\mathbf{80.873}$ & --- & $\mathbf{1.08}$ & --- & $49/49$ & $\mathbf{87.294}$ & --- & $\mathbf{1.33}$ & --- \\
\texttt{FEM} & $50/50$ & $80.512$ & $50/0/0$ & $2.19$ & $1.60\times10^{-14}$ & $49/49$ & $86.668$ & $43/2/4$ & $2.49$ & $5.56\times10^{-9}$ \\
\texttt{PDBO} & $50/50$ & $77.786$ & $50/0/0$ & $4.60$ & $1.60\times10^{-14}$ & $49/49$ & $83.437$ & $45/0/4$ & $5.78$ & $2.47\times10^{-9}$ \\
\texttt{ANYCSP} & $20/50$ & --- & $46/2/2$ & $6.09$ & $2.62\times10^{-3}$ & $29/49$ & --- & $49/0/0$ & $6.15$ & $5.56\times10^{-9}$ \\
\texttt{RUN-CSP} & $40/50$ & --- & $50/0/0$ & $7.46$ & $1.09\times10^{-11}$ & $49/49$ & $82.853$ & $43/3/3$ & $6.33$ & $1.85\times10^{-9}$ \\
\texttt{PI-GNN} & $50/50$ & $77.925$ & $50/0/0$ & $5.22$ & $1.60\times10^{-14}$ & $49/49$ & $84.717$ & $49/0/0$ & $5.53$ & $2.84\times10^{-14}$ \\
\texttt{HypOp} & $40/50$ & --- & $50/0/0$ & $7.24$ & $1.09\times10^{-11}$ & $49/49$ & $79.491$ & $49/0/0$ & $7.35$ & $2.84\times10^{-14}$ \\
\texttt{ROS} & $29/50$ & --- & $50/0/0$ & $6.04$ & $1.49\times10^{-8}$ & $46/49$ & --- & $49/0/0$ & $5.43$ & $1.71\times10^{-13}$ \\
\texttt{COPT} & $10/50$ & --- & $50/0/0$ & $8.88$ & $2.62\times10^{-3}$ & $0/49$ & --- & $49/0/0$ & $9.77$ & --- \\
\texttt{COPT (1 h)} & $30/50$ & --- & $49/0/1$ & $6.20$ & $1.73\times10^{-7}$ & $49/49$ & $83.788$ & $45/3/1$ & $4.86$ & $6.68\times10^{-12}$ \\
\midrule
\multicolumn{11}{@{}l}{\boldmath$k=4$} \\[-1pt]
\textbf{\texttt{LGA-GNN}} & $50/50$ & $\mathbf{89.053}$ & --- & $\mathbf{1.00}$ & --- & $49/49$ & $\mathbf{93.865}$ & --- & $\mathbf{1.55}$ & --- \\
\texttt{FEM} & $50/50$ & $88.709$ & $50/0/0$ & $2.12$ & $1.60\times10^{-14}$ & $49/49$ & $93.259$ & $38/6/5$ & $2.92$ & $5.00\times10^{-7}$ \\
\texttt{PDBO} & $50/50$ & $84.909$ & $50/0/0$ & $5.38$ & $1.60\times10^{-14}$ & $49/49$ & $89.374$ & $46/0/3$ & $6.51$ & $2.36\times10^{-10}$ \\
\texttt{ANYCSP} & $19/50$ & --- & $50/0/0$ & $6.69$ & $7.63\times10^{-6}$ & $21/49$ & --- & $43/4/2$ & $6.95$ & $2.35\times10^{-3}$ \\
\texttt{RUN-CSP} & $40/50$ & --- & $50/0/0$ & $4.02$ & $1.09\times10^{-11}$ & $49/49$ & $93.351$ & $43/4/2$ & $2.98$ & $2.36\times10^{-10}$ \\
\texttt{PI-GNN} & $50/50$ & $86.064$ & $50/0/0$ & $5.74$ & $1.60\times10^{-14}$ & $49/49$ & $91.522$ & $44/4/1$ & $5.71$ & $1.57\times10^{-11}$ \\
\texttt{HypOp} & $40/50$ & --- & $50/0/0$ & $8.04$ & $1.09\times10^{-11}$ & $49/49$ & $84.480$ & $48/1/0$ & $7.72$ & $5.68\times10^{-14}$ \\
\texttt{ROS} & $28/50$ & --- & $50/0/0$ & $6.67$ & $2.24\times10^{-8}$ & $46/49$ & --- & $48/1/0$ & $5.60$ & $3.98\times10^{-13}$ \\
\texttt{COPT} & $10/50$ & --- & $50/0/0$ & $8.87$ & $1.95\times10^{-3}$ & $0/49$ & --- & $49/0/0$ & $9.68$ & --- \\
\texttt{COPT (1 h)} & $30/50$ & --- & $50/0/0$ & $6.47$ & $7.45\times10^{-9}$ & $49/49$ & $90.772$ & $42/6/1$ & $5.37$ & $5.00\times10^{-11}$ \\
\midrule
\multicolumn{11}{@{}l}{\boldmath$k=5$} \\[-1pt]
\textbf{\texttt{LGA-GNN}} & $50/50$ & $\mathbf{93.434}$ & --- & $\mathbf{1.00}$ & --- & $49/49$ & $\mathbf{97.107}$ & --- & $\mathbf{1.44}$ & --- \\
\texttt{FEM} & $50/50$ & $93.114$ & $50/0/0$ & $2.20$ & $1.60\times10^{-14}$ & $49/49$ & $96.552$ & $39/6/4$ & $2.31$ & $6.22\times10^{-8}$ \\
\texttt{PDBO} & $50/50$ & $88.758$ & $50/0/0$ & $6.09$ & $1.60\times10^{-14}$ & $49/49$ & $92.191$ & $47/0/2$ & $6.84$ & $1.31\times10^{-11}$ \\
\texttt{ANYCSP} & $18/50$ & --- & $50/0/0$ & $6.98$ & $1.53\times10^{-5}$ & $17/49$ & --- & $45/4/0$ & $7.66$ & $2.44\times10^{-4}$ \\
\texttt{RUN-CSP} & $40/50$ & --- & $50/0/0$ & $4.10$ & $1.09\times10^{-11}$ & $49/49$ & $96.089$ & $43/6/0$ & $3.78$ & $1.36\times10^{-12}$ \\
\texttt{PI-GNN} & $50/50$ & $90.564$ & $50/0/0$ & $5.20$ & $1.60\times10^{-14}$ & $49/49$ & $94.874$ & $44/4/1$ & $5.51$ & $1.05\times10^{-11}$ \\
\texttt{HypOp} & $40/50$ & --- & $50/0/0$ & $8.04$ & $1.09\times10^{-11}$ & $49/49$ & $87.236$ & $48/1/0$ & $7.64$ & $5.68\times10^{-14}$ \\
\texttt{ROS} & $29/50$ & --- & $50/0/0$ & $6.22$ & $1.12\times10^{-8}$ & $46/49$ & --- & $48/1/0$ & $5.30$ & $3.98\times10^{-13}$ \\
\texttt{COPT} & $10/50$ & --- & $50/0/0$ & $8.71$ & $1.95\times10^{-3}$ & $0/49$ & --- & $49/0/0$ & $9.64$ & --- \\
\texttt{COPT (1 h)} & $30/50$ & --- & $50/0/0$ & $6.46$ & $7.45\times10^{-9}$ & $49/49$ & $94.471$ & $42/7/0$ & $4.89$ & $2.27\times10^{-12}$ \\
\bottomrule
\end{tabular*}
\endgroup

%% file: sections/conclusion.tex
\section{Conclusion}
We developed LGA-GNNs, a geometry-aligned L2O framework for Max-$k$-Cut.
We showed that normalized degrees uniquely minimize the exact relative smoothness constant over the family of node-weighted KL divergences.
Lifting the resulting updates into higher-dimensional latent spaces yields expressive learnable operators that retain the ability to represent analytical GA-KL trajectories.
Recurrent parameter sharing supports further refinement at inference without parameter updates or growth in model size.
Experiments on random geometric graphs, Gset instances, and diverse real-world networks demonstrate strong solution quality under matched runtime budgets.
Trained on graphs with at most $10^4$ nodes, LGA-GNNs generalize without retraining to RGGs with $10^6$ nodes and transfer effectively across heterogeneous real-world structures.
More broadly, the results suggest that learned graph optimizers benefit from coupling geometry aligned with the optimization problem and latent representations that expand the analytical updates. 

\subsection*{AI use statement}

We used large language models to assist with drafting and revising portions of the manuscript, improving readability, and checking consistency across the text, equations, and reported results. This assistance included refining the wording of mathematical statements and their proofs. The authors reviewed and revised all AI-assisted text and checked the mathematical arguments and empirical claims against the underlying derivations and experimental results. The authors take full responsibility for the final content of the paper, including all claims, proofs, and reported results.

\subsection*{Impact Statement}

This paper presents work whose goal is to advance the field of Machine Learning. There are many potential societal consequences of our work, none of which we feel must be specifically highlighted here.

%% file: sections/appendix.tex
\section{Conditional Expectation Recovery}
\label{app:cer}

\begin{algorithm}[ht]
\caption{Conditional Expectation Recovery~\citep{qiu2026congruence}}
\label{alg:conditional}
\begin{algorithmic}[1]
\STATE \textbf{Input:} Relaxed solution $X\in\Delta_k^N$\;
\STATE \textbf{Output:} The discrete assignment $r\in[k]^N$\;
\FOR{$i=1$ to $N$}
    \STATE \textbf{Set} $q_c\leftarrow \sum_{j\in\mathcal{N}(i)}W_{ij}X_{jc}$ for each $c\in[k]$\;
    \STATE \textbf{Set} $c_i\leftarrow \arg\min_{c\in[k]}q_c$\;
    \STATE \textbf{Set} $ X_{i}\leftarrow  e_{c_i}$\;
    \STATE \textbf{Set} $r_i\leftarrow c_i$\;
\ENDFOR
\STATE \textbf{Output:} $r\in[k]^N$\;
\end{algorithmic}
\end{algorithm}

Conditional expectation recovery (CER) converts a relaxed solution
$X\in\Delta_k^N$ into a discrete partition by fixing one node at a time.
For the relaxed objective in \eqref{prob:relaxed}, the score for assigning node $i$ to label $c$ is
\begin{align*}
    q_c=\sum_{j\in\mathcal{N}(i)}W_{ij}X_{jc},
\end{align*}
where previously assigned rows are one-hot vectors and unassigned rows retain their relaxed probabilities.
This score is the conditional expected weight of uncut edges incident to $i$.
Since $f(e_c;X_{-i})=C_i+q_c$, where $C_i$ is independent of $c$, CER selects a label minimizing $q_c$ and replaces $X_i$ by the corresponding one-hot vector.
Repeating this procedure over all nodes yields a discrete assignment.

\begin{proposition}[Conditional expectation recovery~\citep{qiu2026congruence}]
\label{prop:cer}
For any relaxed solution $X\in\Delta_k^N$ on a loop-free undirected graph, Algorithm~\ref{alg:conditional} returns an assignment $r$  of the original Max-$k$-Cut problem \eqref{prob:original} which satisfies
\begin{align*}
    \operatorname{Cut}(r)
    \ge \sum_{\{i,j\}\in \mathcal{E}}W_{ij}-f(X).
\end{align*}
\end{proposition}

\begin{algorithm}[t]
\caption{Training and inference of recurrent LGA-GNN}
\label{alg:train_infer}
\begin{algorithmic}[1]
\STATE \textbf{Training phase:}
\STATE \textbf{Input:} Mini batches $\mathcal B$, $T_{\mathrm{train}}$, and optimizer \textsc{Opt}.
\STATE \textbf{Output:} Trained parameters $\Theta_{\mathrm{train}}$.
\FOR{$B \in\mathcal{B}$}
    \STATE \textbf{Compute} $ p$ by Theorem~\ref{thm:nonnegative}\;
    \STATE \textbf{Initialize} $ Y_0=\softmax( H)\in\Delta_k^N$\;
    \FOR{$t=1$ to $T_{\mathrm{train}}$}
        \STATE $ Y_{t}\leftarrow\mathcal F_{\Theta}( Y_{t-1})$\;
        \STATE $ g\leftarrow\nabla_{\Theta}\left( \frac{1}{\lvert B\rvert} \sum_{W\in B}\frac{f(Y_{t,W})}{\lvert\mathcal E_W\rvert}\right)$\;
        \STATE $\Theta\leftarrow\textsc{Opt}(\Theta, g)$\;
        \STATE $ Y_{t}\leftarrow\operatorname{stopgrad}( Y_{t})$\;
    \ENDFOR
\ENDFOR
\STATE $\Theta_{\mathrm{train}}\leftarrow\Theta$\;
\STATE \textbf{Inference phase:}
\STATE \textbf{Input:} Trained LGA-GNN parameters $\Theta_{\mathrm{train}}$, test graph $ W$, $T_{\mathrm{infer}}$.
\STATE \textbf{Output:} Best relaxed solution $ Y^\star$.
\STATE \textbf{Compute} $ p$ by Theorem~\ref{thm:nonnegative}\;
\STATE \textbf{Initialize} $ Y_0=\softmax( H)\in\Delta_k^N$\;
\STATE \textbf{Set} $\ell^\star\leftarrow f( Y_0)$ and $ Y^\star\leftarrow Y_0$\;
    \FOR{$t=1$ to $T_{\mathrm{infer}}$}
        \STATE $ Y_{t}\leftarrow\mathcal F_{\Theta_{\mathrm{train}}}( Y_{t-1})$\;
        \STATE $\ell_t\leftarrow f( Y_{t})$\;
        \IF{$\ell_t<\ell^\star$}
            \STATE $(\ell^\star, Y^\star)\leftarrow(\ell_t, Y_{t})$\;
        \ENDIF
    \ENDFOR
\end{algorithmic}
\end{algorithm}

\section{Baseline Implementation Details}
\label{app:baseline-implementation-details}

We first describe the runtime protocol for fair comparison with the baselines. For each instance and $k$, we measure the search and decoding times of \texttt{LGA-GNN} with $T_{\mathrm{infer}}=100$, averaged over five independent runs, and denote them by $S$ and $D$, respectively. Search includes instance-specific preparation, while decoding consists of CER. Methods that maintain the best feasible solution found during search or use inexpensive terminal decoding, such as thresholding or argmax, receive a search budget of $S+D$, since they require little or no additional decoding time. Methods with more costly terminal decoding receive separate search and decoding budgets of $S$ and $D$. These include \texttt{ROS}, which samples assignments from categorical distributions, and \texttt{Mixing} and \texttt{cuLoRADS}, which use randomized hyperplane rounding. For these methods, we retain the best feasible solution generated and evaluated before the total budget $S+D$ expires.

Each runtime-matched baseline evaluation is repeated over five independent runs. For methods using multiple starts, each run uses eight search trajectories and returns the best feasible solution obtained across them. We preserve each method's core search mechanism and native decoding procedure. Local-search operations intrinsic to the search are retained, while additional post-search local refinement is disabled to focus the comparison on the core search and decoding procedures.

We next describe the implementation sources, configurations, and necessary adaptations of each baseline.

\paragraph{\texttt{Mixing}.}
We use the C implementation with automatic rank $r=\lceil\sqrt{2N}\rceil$ and convergence threshold $10^{-3}$. The resulting SDP factors are decoded by randomized hyperplane rounding, with up to $10{,}000$ samples per trajectory within the decoding budget.

\paragraph{\texttt{cuLoRADS}.}
We apply the GPU solver to the Goemans--Williamson SDP relaxation, retaining its native ALM and ADMM updates. Eight independent workers share one GPU, with one Julia thread and one BLAS thread per worker. Runtime initialization precedes timing, while instance-specific preparation and optimization are charged to search. We decode the retained factors using up to $10{,}000$ Gaussian hyperplanes per trajectory.

\paragraph{\texttt{Rank-2}.}
We use the MQLib implementation with rank-two angle optimization, Procedure-CUT, and perturbed restarts. The perturbation scale is $0.2\pi$, and the nonimproving-perturbation parameter is set to $10$. Procedure-CUT produces discrete candidates during search; additional one- and two-vertex local improvements are disabled.

\paragraph{\texttt{BLS}.}
Our C++ implementation uses sparse adjacency lists and incremental move-gain updates for steepest-ascent search and adaptive perturbations.
Each run uses eight single-threaded workers in parallel on a compute instance with $14$ vCPUs. The $S+D$ budget includes instance-specific graph preparation and initialization.
We retain the breakout mechanism and its perturbation parameters.
Completed improving moves update a separate output incumbent without altering the internal search state.

\paragraph{\texttt{MCPG}.}
We follow the authors' Max-Cut configuration, using Adam with learning rate $0.25$, $130$ MCMC chains, $120$ sample repetitions, and three local-search sweeps. The configuration permits $800$ policy epochs, with sampling every eight epochs and parameter resets every $80$ epochs. MCMC sampling and local-search filtering remain part of the search, which directly maintains discrete solutions.

\paragraph{\texttt{FEM}.}
We follow the implementation and hyperparameter settings provided by \texttt{PDBO}, using RMSprop with learning rate $0.1$, Gaussian logit initialization with standard deviation $0.01$, and a $1{,}000$-step annealing schedule. Binary outputs are thresholded, while categorical outputs use argmax. We retain the best discrete solution encountered during search.

\paragraph{\texttt{PDBO}.}
We implement the binary and categorical primal-dual updates in JAX, following the PDBO formulations and task-level settings. Both primal and dual learning rates are $0.025$ for $k=2$ and $0.01$ for $k>2$, with dual variables initialized to $6$. The categorical configuration uses softmax parameterization and a $5{,}000$-step limit, retaining the best discrete incumbent.

\paragraph{\texttt{COPT}.}
We formulate Max-$k$-Cut as a binary assignment MIQP minimizing $\sum_{\{i,j\}\in\mathcal E}\sum_{c=1}^{k}x_{ic}x_{jc}$ subject to $\sum_{c=1}^{k}x_{ic}=1$ for every vertex. Each run uses a single invocation of \texttt{COPT}~8.0.7 with eight threads. Runtime-matched runs retain the default cut settings. The one-hour reference runs use \texttt{RootCutLevel=0} and zero absolute and relative optimality-gap tolerances, recording both the best incumbent and the solver bound.

\paragraph{\texttt{RUN-CSP}.}
We reuse the existing checkpoints for $k=2,3$ and train additional $k=4,5$ models using the authors' PyTorch implementation with hidden dimension $128$. Training uses $4{,}000$ graphs from the authors' generator, $32$ recurrent steps, batch size $10$, and Adam with learning rate $10^{-4}$ for $100$ epochs; checkpoints are selected on $200$ independent validation graphs. Inference keeps the parameters fixed and retains the best discrete assignment across recurrent updates.

\paragraph{\texttt{ANYCSP}.}
We use the authors' recurrent GNN and global assignment-sampling procedure, encoding each edge as a not-equal constraint over $k$ labels. Existing checkpoints are reused for $k=2,3$. For $k=4,5$, we train hidden-width-$128$ models for $500{,}000$ updates with batches of $25$ Erdős--Rényi graphs, $N=100$, and edge probability sampled uniformly from $[0.05,0.3]$. Training uses $40$ recurrent steps, and checkpoint selection uses $200$ steps on $100$ independent validation graphs.

\paragraph{\texttt{PI-GNN}.}
We use sparse PyTorch implementations of the GCN/QUBO configuration for $k=2$ and the GraphSAGE/Potts configuration for $k>2$. The binary model uses input and hidden dimensions $\lfloor\sqrt N\rfloor$ and $\lfloor\sqrt N/2\rfloor$, with Adam at learning rate $10^{-4}$. The categorical model uses dimensions $77$ and $32$, dropout $0.3784$, and AdamW at learning rate $0.02988$. Outputs are decoded by thresholding or argmax, respectively. We retain the best discrete solution encountered during optimization.

\paragraph{\texttt{HypOp}.}
We use the centralized graph model with the authors' layer definitions, trainable node embeddings, and Adam with learning rate $10^{-3}$. For $k>2$, we use a categorical softmax head and the relaxed uncut-edge objective. The best relaxed state is decoded by thresholding or argmax, without the final simulated-annealing stage.

\paragraph{\texttt{ROS}.}
We reuse the existing pretrained checkpoints for $k=2,3$ and pretrain additional $k=4,5$ models on $2{,}500$ three-regular graphs with $100$ vertices for $20$ epochs, selecting checkpoints on $100$ independent validation graphs. Instance-specific adaptation optimizes the network and node embeddings using Adam with learning rate $0.01$ and weight decay $10^{-4}$. Each trajectory retains its best relaxed state, from which we draw up to $100$ categorical samples within the decoding budget.

\section{Implementation Details}
\label{app:implementation-details}

\paragraph{Training Datasets.}
We train \texttt{LGA-GNN} on unit-weight two-dimensional RGGs. 
For each graph, the number of nodes is sampled log-uniformly as $N \sim \mathcal{U}_{\log}[10^2,10^4]$, and the node coordinates are drawn independently and uniformly from $[0,1]^2$.
We sample a target degree $d_{\mathrm{tar}}$ uniformly from $\{3,4,6,8,12,16,24,32\}$ and connect two nodes when their Euclidean distance is at most $\rho=\sqrt{\frac{d_{\mathrm{tar}}}{\pi(N-1)}}$.
All edges have unit weight.
The training set contains $5{,}000$ independently generated graphs.
At each epoch, we shuffle the graphs and process them in batches of eight, with normalization computed separately for each graph.
We use $20$ independent validation graphs from the same distribution for checkpoint selection.

\paragraph{Test Dataset Statistics.}
Table~\ref{tab:test-dataset-statistics} reports instance-level statistics for all $99$ testing graphs: $50$ RGGs, $35$ Gset instances, and $14$ real-world networks.
For each graph, we list the number of vertices $N$, the number of undirected edges $\lvert\mathcal E\rvert$, the mean degree $\bar d=2\vert\mathcal E\vert/N$, the maximum degree $d_{\max}$, and the edge density $100\times 2\lvert\mathcal E\rvert/[N(N-1)]$.
Statistics are computed on the preprocessed undirected simple graphs used in the experiments.
All edges have unit weight, and the same graphs are evaluated for $k\in\{2,3,4,5\}$.
For RGGs, the reported mean degrees are the realized values, rather than the target degree of $16$.

\begin{table*}[!t]
\centering
\caption{Statistics of all testing instances. RGG identifiers specify the graph size and replicate index, with ten independently generated graphs at each size.}
\label{tab:test-dataset-statistics}
\begingroup
\fontsize{9}{9.8}\selectfont
\setlength{\tabcolsep}{2.7pt}
\renewcommand{\arraystretch}{1.0}
\begin{tabular}{@{}llllll@{\hspace{10pt}}llllll@{}}
\toprule
\multicolumn{6}{c}{RGG instances} & \multicolumn{6}{c}{Gset instances} \\
\cmidrule(r){1-6}\cmidrule(l){7-12}
Instance & $N$ & $\lvert\mathcal E\rvert$ & $\bar d$ & $d_{\max}$ & Density (\%) & Instance & $N$ & $\lvert\mathcal E\rvert$ & $\bar d$ & $d_{\max}$ & Density (\%) \\
\midrule
RGG-1e2-01 & 100 & 627 & 12.540 & 23 & 12.6667 & G1 & 800 & 19,176 & 47.940 & 67 & 6.0000 \\
RGG-1e2-02 & 100 & 586 & 11.720 & 20 & 11.8384 & G2 & 800 & 19,176 & 47.940 & 66 & 6.0000 \\
RGG-1e2-03 & 100 & 668 & 13.360 & 23 & 13.4949 & G3 & 800 & 19,176 & 47.940 & 69 & 6.0000 \\
RGG-1e2-04 & 100 & 655 & 13.100 & 24 & 13.2323 & G4 & 800 & 19,176 & 47.940 & 75 & 6.0000 \\
RGG-1e2-05 & 100 & 670 & 13.400 & 22 & 13.5354 & G5 & 800 & 19,176 & 47.940 & 70 & 6.0000 \\
RGG-1e2-06 & 100 & 672 & 13.440 & 25 & 13.5758 & G14 & 800 & 4,694 & 11.735 & 132 & 1.4687 \\
RGG-1e2-07 & 100 & 682 & 13.640 & 27 & 13.7778 & G15 & 800 & 4,661 & 11.652 & 153 & 1.4584 \\
RGG-1e2-08 & 100 & 644 & 12.880 & 21 & 13.0101 & G16 & 800 & 4,672 & 11.680 & 123 & 1.4618 \\
RGG-1e2-09 & 100 & 628 & 12.560 & 23 & 12.6869 & G17 & 800 & 4,667 & 11.668 & 143 & 1.4603 \\
RGG-1e2-10 & 100 & 593 & 11.860 & 18 & 11.9798 & G22 & 2,000 & 19,990 & 19.990 & 37 & 1.0000 \\
RGG-1e3-01 & 1,000 & 7,505 & 15.010 & 27 & 1.5025 & G23 & 2,000 & 19,990 & 19.990 & 36 & 1.0000 \\
RGG-1e3-02 & 1,000 & 7,526 & 15.052 & 29 & 1.5067 & G24 & 2,000 & 19,990 & 19.990 & 38 & 1.0000 \\
RGG-1e3-03 & 1,000 & 7,422 & 14.844 & 28 & 1.4859 & G25 & 2,000 & 19,990 & 19.990 & 39 & 1.0000 \\
RGG-1e3-04 & 1,000 & 7,388 & 14.776 & 27 & 1.4791 & G26 & 2,000 & 19,990 & 19.990 & 40 & 1.0000 \\
RGG-1e3-05 & 1,000 & 7,549 & 15.098 & 27 & 1.5113 & G35 & 2,000 & 11,778 & 11.778 & 210 & 0.5892 \\
RGG-1e3-06 & 1,000 & 7,472 & 14.944 & 30 & 1.4959 & G36 & 2,000 & 11,766 & 11.766 & 326 & 0.5886 \\
RGG-1e3-07 & 1,000 & 7,375 & 14.750 & 29 & 1.4765 & G37 & 2,000 & 11,785 & 11.785 & 279 & 0.5895 \\
RGG-1e3-08 & 1,000 & 7,426 & 14.852 & 28 & 1.4867 & G38 & 2,000 & 11,779 & 11.779 & 249 & 0.5892 \\
RGG-1e3-09 & 1,000 & 7,475 & 14.950 & 29 & 1.4965 & G43 & 1,000 & 9,990 & 19.980 & 36 & 2.0000 \\
RGG-1e3-10 & 1,000 & 7,453 & 14.906 & 30 & 1.4921 & G44 & 1,000 & 9,990 & 19.980 & 37 & 2.0000 \\
RGG-1e4-01 & 10,000 & 78,289 & 15.658 & 33 & 0.1566 & G45 & 1,000 & 9,990 & 19.980 & 35 & 2.0000 \\
RGG-1e4-02 & 10,000 & 77,965 & 15.593 & 31 & 0.1559 & G46 & 1,000 & 9,990 & 19.980 & 35 & 2.0000 \\
RGG-1e4-03 & 10,000 & 77,781 & 15.556 & 34 & 0.1556 & G47 & 1,000 & 9,990 & 19.980 & 34 & 2.0000 \\
RGG-1e4-04 & 10,000 & 78,611 & 15.722 & 34 & 0.1572 & G48 & 3,000 & 6,000 & 4.000 & 4 & 0.1334 \\
RGG-1e4-05 & 10,000 & 79,173 & 15.835 & 36 & 0.1584 & G49 & 3,000 & 6,000 & 4.000 & 4 & 0.1334 \\
RGG-1e4-06 & 10,000 & 77,953 & 15.591 & 31 & 0.1559 & G50 & 3,000 & 6,000 & 4.000 & 4 & 0.1334 \\
RGG-1e4-07 & 10,000 & 78,607 & 15.721 & 31 & 0.1572 & G51 & 1,000 & 5,909 & 11.818 & 156 & 1.1830 \\
RGG-1e4-08 & 10,000 & 78,307 & 15.661 & 35 & 0.1566 & G52 & 1,000 & 5,916 & 11.832 & 171 & 1.1844 \\
RGG-1e4-09 & 10,000 & 78,334 & 15.667 & 32 & 0.1567 & G53 & 1,000 & 5,914 & 11.828 & 136 & 1.1840 \\
RGG-1e4-10 & 10,000 & 78,299 & 15.660 & 33 & 0.1566 & G54 & 1,000 & 5,916 & 11.832 & 136 & 1.1844 \\
RGG-1e5-01 & 100,000 & 794,769 & 15.895 & 39 & 0.015896 & G55 & 5,000 & 12,498 & 4.999 & 15 & 0.1000 \\
RGG-1e5-02 & 100,000 & 796,610 & 15.932 & 39 & 0.015932 & G58 & 5,000 & 29,570 & 11.828 & 561 & 0.2366 \\
RGG-1e5-03 & 100,000 & 794,689 & 15.894 & 36 & 0.015894 & G60 & 7,000 & 17,148 & 4.899 & 14 & 0.070002 \\
RGG-1e5-04 & 100,000 & 794,477 & 15.890 & 38 & 0.015890 & G63 & 7,000 & 41,459 & 11.845 & 589 & 0.1692 \\
RGG-1e5-05 & 100,000 & 794,611 & 15.892 & 34 & 0.015892 & G70 & 10,000 & 9,999 & 2.000 & 9 & 0.020000 \\
\cmidrule(l){7-12}
RGG-1e5-06 & 100,000 & 795,146 & 15.903 & 35 & 0.015903 & \multicolumn{6}{c}{Real-world instances} \\
\cmidrule(l){7-12}
RGG-1e5-07 & 100,000 & 795,168 & 15.903 & 37 & 0.015904 & Cora & 2,485 & 5,069 & 4.080 & 168 & 0.1642 \\
RGG-1e5-08 & 100,000 & 796,746 & 15.935 & 36 & 0.015935 & ca-GrQc & 5,242 & 14,484 & 5.526 & 81 & 0.1054 \\
RGG-1e5-09 & 100,000 & 795,501 & 15.910 & 37 & 0.015910 & email-Eu-core & 1,005 & 16,064 & 31.968 & 345 & 3.1841 \\
RGG-1e5-10 & 100,000 & 795,642 & 15.913 & 34 & 0.015913 & ca-HepTh & 9,875 & 25,973 & 5.260 & 65 & 0.053275 \\
RGG-1e6-01 & 1,000,000 & 7,988,301 & 15.977 & 36 & 0.001598 & ca-CondMat & 23,133 & 93,439 & 8.078 & 279 & 0.034923 \\
RGG-1e6-02 & 1,000,000 & 7,988,373 & 15.977 & 37 & 0.001598 & CollegeMsg & 1,899 & 13,838 & 14.574 & 255 & 0.7679 \\
RGG-1e6-03 & 1,000,000 & 7,979,428 & 15.959 & 37 & 0.001596 & cit-HepTh & 27,769 & 352,285 & 25.373 & 2,468 & 0.091373 \\
RGG-1e6-04 & 1,000,000 & 7,984,658 & 15.969 & 39 & 0.001597 & LastFM-Asia & 7,624 & 27,806 & 7.294 & 216 & 0.095688 \\
RGG-1e6-05 & 1,000,000 & 7,985,980 & 15.972 & 38 & 0.001597 & Deezer-Europe & 28,281 & 92,752 & 6.559 & 172 & 0.023194 \\
RGG-1e6-06 & 1,000,000 & 7,986,335 & 15.973 & 38 & 0.001597 & Twitch-FR & 6,549 & 112,666 & 34.407 & 2,040 & 0.5255 \\
RGG-1e6-07 & 1,000,000 & 7,984,805 & 15.970 & 38 & 0.001597 & Twitch-RU & 4,385 & 37,304 & 17.014 & 1,229 & 0.3881 \\
RGG-1e6-08 & 1,000,000 & 7,985,934 & 15.972 & 38 & 0.001597 & Chameleon & 2,277 & 31,371 & 27.555 & 732 & 1.2107 \\
RGG-1e6-09 & 1,000,000 & 7,982,262 & 15.965 & 38 & 0.001596 & Crocodile & 11,631 & 170,773 & 29.365 & 3,546 & 0.2525 \\
RGG-1e6-10 & 1,000,000 & 7,986,737 & 15.973 & 38 & 0.001597 & Squirrel & 5,201 & 198,353 & 76.275 & 1,903 & 1.4668 \\
\bottomrule
\end{tabular}
\endgroup
\end{table*}

\paragraph{Model Training and Inference.}

Algorithm~\ref{alg:train_infer} summarizes the training and inference procedures.
We train one checkpoint for each $k\in\{2,3,4,5\}$ using a shared configuration of depth $20$ and hidden width $128$.
Training uses AdamW~\citep{loshchilovdecoupled} for $20$ epochs, with learning rate decaying from $10^{-3}$ to $10^{-4}$ by a cosine schedule, weight decay $10^{-4}$, $(\beta_1,\beta_2)=(0.9,0.99)$, and gradient clipping at $\ell_2$ norm $1$.
Each batch uses $T_{\mathrm{train}}=5$ refinement steps, with one parameter update per step and detached recurrent states, giving $62{,}500$ optimizer updates in total.
The loss averages the relaxed uncut fraction across graphs.
For numerical stability, we evaluate the logarithmic mirror map as $\log(\max\{Y_{ic},10^{-16}\})$ entrywise.
Layer-wise coefficients $\lambda_m$ are initialized to $1$, learned over $\mathbb R$, and shared across all test instances for each $k$.
We apply GraphNorm~\citep{cai2021graphnorm} separately to the transformed mirror and graph-interaction branches, with statistics computed per graph and trajectory, before combining them and applying row-wise softmax to preserve simplex feasibility.
The representation results concern the lifted architecture without GraphNorm.
Checkpoints are selected by mean validation Cut under the inference procedure below.  
Inference uses eight parallel trajectories initialized by applying softmax to independent standard Gaussian logits.
Each trajectory applies the fixed model for $T_{\mathrm{infer}}=100$ steps, retaining its best relaxed state.
CER decodes each retained state using one ascending-entropy vertex order and seven random permutations and finally returns the best partition.

\paragraph{Runtime Measurement.}
We measure \texttt{LGA-GNN} runtime on one NVIDIA RTX 5090 GPU, with eight concurrent trajectories, FP32 arithmetic, and PyTorch sparse--dense matrix multiplication.
Search and CER are timed separately and averaged over five runs for each instance and $k$.
Search includes instance-specific preprocessing, initialization, CUDA Graph construction, and state extraction.
Layer $m$ requires $O(\lvert\mathcal E\rvert d_m+Nd_md_{m+1})$ operations per trajectory.

\section{Proofs for Geometry-Aligned KL}
\label{app:geometry_proofs}

\subsection{Proof of Theorem~\ref{thm:relative_smoothness}}

\begin{proof}

Let $D=Y-X$, $A=P^{-1/2}WP^{-1/2}$, and $Z=P^{1/2}D$.
Since $f$ is quadratic and $\nabla f(X)=WX$, applying the Rayleigh bound to each column of $Z$ gives
\begin{align*}
    f(Y)-f(X)-\langle\nabla f(X),D\rangle=\frac12\tr(D^\top WD)=\frac12\tr(Z^\top AZ)\le \frac{L_p}{2}\lVert Z\rVert_F^2.
\end{align*}

Since $D_i\one=0$, the positive and negative parts of $D_i$ have the same $\ell_1$ norm, say $s_i$. Thus $\lVert D_i\rVert_2^2\le 2s_i^2=\tfrac12\lVert D_i\rVert_1^2$.
Pinsker's inequality gives
\begin{equation*}
    \Dkl(Y_i\Vert X_i)
    \ge \tfrac12\lVert D_i\rVert_1^2
    \ge \lVert D_i\rVert_2^2.
\end{equation*}
Multiplying by $p_i$ and summing yields $B_\omega(Y,X;p)\ge\lVert Z\rVert_F^2$.
Together with the Rayleigh bound, this proves~\eqref{eq:relative_smoothness}, using the usual extended-value convention for KL divergence at the boundary.

To prove sharpness, let $u$ be a unit eigenvector of $A$ associated with $L_p$ and set $v=P^{-1/2}u$. Then $Wv=L_pPv$ and $v^\top Pv=1$.
For $k=2$, set $a=1$. For $k>2$, fix $0<a<1$.
In every row of $X$, assign mass $a/2$ to each of the first two coordinates and distribute the remaining mass equally among the other coordinates, if any.
Set $Y_i=X_i+t v_i(e_1-e_2)$. For sufficiently small $|t|$, both $X$ and $Y$ lie in $\mathrm{ri}(\Delta_k^N)$.
The quadratic remainder is
\begin{equation*}
    \tfrac12\tr(D^\top WD)=t^2 v^\top Wv=t^2L_p.
\end{equation*}
Expanding the two varying coordinates at $t=0$ gives
\begin{align*}
    \Dkl(Y_i\Vert X_i)
    &=\left(\frac a2+t v_i\right)\log\left(1+\frac{2t v_i}{a}\right)
     +\left(\frac a2-t v_i\right)\log\left(1-\frac{2t v_i}{a}\right)\\
    &=\frac{2t^2 v_i^2}{a}+o(t^2).
\end{align*}
Hence $B_\omega(Y,X;p)=2t^2/a+o(t^2)$, and
\begin{equation*}
    \lim_{t\to0}
    \frac{f(Y)-f(X)-\langle\nabla f(X),Y-X\rangle}{B_\omega(Y,X;p)}
    =\frac{aL_p}{2}.
\end{equation*}
For $k=2$, this limit is $L_p/2$. For $k>2$, letting $a\uparrow1$ gives the same lower bound on any admissible constant. This proves sharpness.
    
\end{proof}

\subsection{Proof of Theorem~\ref{thm:nonnegative}}

\begin{proof}
We first derive a lower bound that holds for every feasible geometry.
Fix $ p$, let
\begin{equation*}
     A_{ p}
    = P^{-1/2} W P^{-1/2},
    \qquad
     z= P^{1/2}\one.
\end{equation*}
The Rayleigh quotient gives
\begin{equation}
\begin{aligned}
    L_{ p}\ge\frac{ z^\top A_{ p} z}{ z^\top z}=\frac{\one^\top W\one}{\one^\top p}=\frac{\sum_i d_i}{N}=\bar d.
\end{aligned}
\label{eq:nonnegative_geometry_lower_bound}
\end{equation}
Thus no feasible geometry can have objective smaller than $\bar d$.

Now define $p_i^\star=d_i/\bar d$. The standing graph assumptions
and nonnegative edge weights give $d_i>0$, while
\begin{equation*}
    \one^\top p^\star
    =\frac{\sum_i d_i}{\bar d}=N.
\end{equation*}
Hence $ p^\star$ is feasible.

It remains to evaluate its largest eigenvalue. Let
$ P_\star=\operatorname{diag}( p^\star)$. Since
$ W\one= d=\bar d\, p^\star$,
\begin{equation}
\begin{aligned}
     P_\star^{-1/2} W P_\star^{-1/2}
     P_\star^{1/2}\one
    = P_\star^{-1/2} W\one=\bar d\, P_\star^{1/2}\one.
\end{aligned}
\label{eq:degree_geometry_eigenvector}
\end{equation}
The normalized matrix is entrywise nonnegative, and
$ P_\star^{1/2}\one$ is strictly positive. Therefore the
eigenvalue in~\eqref{eq:degree_geometry_eigenvector} is its largest
eigenvalue, so
\begin{equation*}
    L_{ p^\star}=\bar d.
\end{equation*}
Thus $p^\star$ attains the lower bound in~\eqref{eq:nonnegative_geometry_lower_bound}.
If another feasible $p$ attains this bound, equality in the Rayleigh quotient implies $A_pz=\bar d\,z$ for $z=P^{1/2}\one$. Multiplying by $P^{1/2}$ yields
\begin{equation*}
    W\one=\bar d\,P\one=\bar d\,p.
\end{equation*}
Hence $p_i=d_i/\bar d$ for every $i$, proving uniqueness.
In particular, uniform weights attain the minimum if and only if $d_i=\bar d$ for every $i$, which also proves Corollary~\ref{cor:nondegradation}.
\end{proof}

\subsection{Proof of Proposition~\ref{prop:gakl_update}}

\begin{proof}
The mirror subproblem separates across rows. For row $i$, introduce a multiplier $\nu_i$ for $\one^\top y_i=1$. Ignoring terms independent of $ y_i$, the optimality condition is
\begin{equation*}
( W X^{(m)})_{ic}
+\frac{p_i}{\eta}\left(\log Y_{ic}-\log X^{(m)}_{ic}+1\right)
+\nu_i=0.
\end{equation*}
Exponentiation gives
$Y_{ic}\propto X^{(m)}_{ic}\exp[-\eta p_i^{-1}( W X^{(m)})_{ic}]$. Normalizing each row gives exactly the softmax operation in~\eqref{eq:gakl_update}.
\end{proof}

\subsection{Proof of Theorem~\ref{thm:gakl_convergence}}

\begin{proof}
We first establish descent for both $p=p^\star$ and $p=\one$.
Write $X=X^{(m)}$, $Y=X^{(m+1)}=\mathcal T(X;\eta,p)$, and $D=Y-X$.
The softmax update preserves strict positivity. Denote its normalizing factor in row $i$ by $Z_i$. Taking logarithms in~\eqref{eq:gakl_update} gives
\begin{equation*}
    \log Y_{ic}-\log X_{ic}=-\frac{\eta}{p_i}(WX)_{ic}-\log Z_i.
\end{equation*}
Multiplying by $p_i D_{ic}$ and summing over $i,c$ eliminates the last term because $\sum_c D_{ic}=0$. Since $\sum_c D_{ic}\log(Y_{ic}/X_{ic}) =\Dkl(Y_i\Vert X_i)+\Dkl(X_i\Vert Y_i)$, we obtain
\begin{equation}
    \langle WX,D\rangle=-\eta^{-1}J_p(Y,X), \qquad J_p(Y,X)=B_\omega(Y,X;p)+B_\omega(X,Y;p).
    \label{eq:mirror_optimality_iterate}
\end{equation}
For either geometry, Corollary~\ref{cor:nondegradation} gives
\begin{equation}
    L_p\le L_{\one}=\lambda_{\max}(W) \le\lVert W\rVert_2\le\lVert W\rVert_{1,1}.
    \label{eq:Lp_CW_bound}
\end{equation}
By the proof of Theorem~\ref{thm:relative_smoothness}, each term in $J_p(Y,X)$ is at least $\lVert P^{1/2}D\rVert_F^2$. Therefore,
\begin{equation*}
    \tfrac12\tr(D^\top WD) \le \tfrac{L_p}{2}\lVert P^{1/2}D\rVert_F^2 \le \tfrac{L_p}{4}J_p(Y,X).
\end{equation*}
Expanding $f(Y)$ and using~\eqref{eq:mirror_optimality_iterate} yields
\begin{equation}
    f(Y)\le f(X)-\left(\eta^{-1}-\frac{L_p}{4}\right)J_p(Y,X).
    \label{eq:gakl_descent_geometry}
\end{equation}
For $0<\eta<4/L_p$, set $\alpha_p=\eta^{-1}-L_p/4>0$.
Since $J_p(Y,X)\ge B_\omega(Y,X;p)$, summing~\eqref{eq:gakl_descent_geometry} over $m=0,\ldots,M-1$ gives
\begin{equation}
    \alpha_p\sum_{m=0}^{M-1} B_\omega(X^{(m+1)},X^{(m)};p) \le f(X^{(0)})-f(X^{(M)}).
    \label{eq:gakl_telescoping_geometry}
\end{equation}
Bounding the minimum by the average, we obtain
\begin{equation}
    \min_{0\le m<M} B_\omega(X^{(m+1)},X^{(m)};p) \le \frac{f(X^{(0)})-f(X^{(M)})}{M\alpha_p}.
    \label{eq:gakl_sum_bound_geometry}
\end{equation}
For any feasible $X$, nonnegative edge weights and $0\le\langle X_i,X_j\rangle\le1$ imply
\begin{equation}
    0\le f(X)=\frac12\sum_{i,j=1}^N W_{ij}\langle X_i,X_j\rangle \le \frac12\lVert W\rVert_{1,1}=\frac{N\bar d}{2}.
    \label{eq:objective_range_CW}
\end{equation}
Combining~\eqref{eq:gakl_sum_bound_geometry} and~\eqref{eq:objective_range_CW} and taking $p=p^\star$ proves the theorem.
For the common step $\eta=(C_W+1)^{-1}$ used in Theorem~\ref{thm:stationarity_lga}, the assumption $\lVert W\rVert_{1,1}\le C_W$ and~\eqref{eq:Lp_CW_bound} give $C_W+1-L_p\ge1$. In particular,
\begin{equation*}
    \min_{0\le m<M} S(X^{(m)}) \le \frac{\lVert W\rVert_{1,1}}{2M(C_W+1-L_p/4)} \le \frac{C_W}{M(C_W+1-L_p)}.
\end{equation*}
\end{proof}

\section{Representation Proofs}
\label{app:representation}

\subsection{Proof of Theorem~\ref{thm:alignment}}

\begin{proof}
We first state three auxiliary lemmas.
Throughout the proof, $p=p^\star(W)$ is the geometry selected for the given graph, $P=\diag(p)$, and $A=P^{-1}W$.
By Theorem~\ref{thm:nonnegative}, $p_i=d_i/\bar d$, where $d_i=\sum_jW_{ij}$ and $\bar d=N^{-1}\sum_i d_i$.
The standing graph assumptions give $d_i>0$, and hence
\begin{equation}
    A\ge0,\qquad
    (A\one)_i=\frac{\bar d}{d_i}\sum_jW_{ij}=\bar d,
    \qquad
    \sum_{i=1}^Np_i=N,
    \qquad
    N\bar d=\lVert W\rVert_{1,1}.
    \label{eq:representation_geometry}
\end{equation}
These identities provide bounds that are uniform over the graph size, edge weights, and initialization.

\begin{lemma}[Probability-vector comparison]
\label{lemma:representation_lip}
For a vector $v$, define $\operatorname{osc}(v)=\max_c v_c-\min_c v_c$.
For any $x,z\in\mathrm{ri}(\Delta_k)$,
\begin{equation*}
    \lVert x-z\rVert_1
    \le\operatorname{osc}(\log x-\log z).
\end{equation*}
\end{lemma}
\begin{proof}
Let $v=\log z-\log x$ and define $x(t)=\softmax(\log x+tv)$ for $t\in[0,1]$.
Since $x$ and $z$ are probability vectors, $x(0)=x$ and $x(1)=z$.
Differentiating each coordinate gives
\begin{equation*}
    \dot x_c(t)=x_c(t)\left(v_c-\sum_{\ell=1}^kx_\ell(t)v_\ell\right).
\end{equation*}
The weighted average $\sum_\ell x_\ell(t)v_\ell$ lies between $\min_\ell v_\ell$ and $\max_\ell v_\ell$.
Therefore,
\begin{equation*}
    \sum_{c=1}^k|\dot x_c(t)|
    \le\sum_{c=1}^kx_c(t)\operatorname{osc}(v)
    =\operatorname{osc}(v).
\end{equation*}
Integration over $t\in[0,1]$ yields
\begin{equation*}
    \lVert z-x\rVert_1
    \le\int_0^1\sum_{c=1}^k|\dot x_c(t)|\,dt
    \le\operatorname{osc}(v),
\end{equation*}
which proves the claim.
\end{proof}

\begin{lemma}[Uniform softmax channel suppression]
\label{lemma:representation_control}
Let $R\in\mathbb R_{>0}^k$ satisfy $s=\sum_{\ell=1}^kR_\ell\le1$, and let $g\in[0,u]^k$ for some $u\ge0$.
For an integer $q\ge1$, $b\ge1/k$, and $c\ge1$, define
\begin{equation*}
    \softmax\!\left(
    \begin{bmatrix}
    \log R-g&
    \left(b\sum_{\ell=1}^k\log R_\ell-cu\right)\one_q^\top
    \end{bmatrix}
    \right)
    =
    \begin{bmatrix}v&w\end{bmatrix}.
\end{equation*}
Then the total mass $r=\lVert w\rVert_1$ in the extra channels satisfies
\begin{equation}
    r\le qk^{-kb}s^{kb-1}e^{-(c-1)u}
    \le qk^{-kb}e^{-(c-1)u}.
    \label{eq:representation_bound_d}
\end{equation}
Moreover, $v/(1-r)=\softmax(\log R-g)$.
\end{lemma}
\begin{proof}
The exponential masses of the first $k$ and extra $q$ channels are
\begin{equation*}
    Z_0=\sum_{\ell=1}^kR_\ell e^{-g_\ell},
    \qquad
    Z_1=q\left(\prod_{\ell=1}^kR_\ell\right)^b e^{-cu}.
\end{equation*}
Since $0\le g_\ell\le u$, we have $Z_0\ge se^{-u}$.
The arithmetic--geometric mean inequality gives
\begin{equation*}
    \prod_{\ell=1}^kR_\ell
    \le\left(\frac{s}{k}\right)^k.
\end{equation*}
Consequently,
\begin{equation*}
    r=\frac{Z_1}{Z_0+Z_1}
    \le\frac{Z_1}{Z_0}
    \le\frac{q(s/k)^{kb}e^{-cu}}{se^{-u}}
    =qk^{-kb}s^{kb-1}e^{-(c-1)u}.
\end{equation*}
The last bound in~\eqref{eq:representation_bound_d} follows from $kb\ge1$ and $0<s\le1$.
Finally, $1-r=Z_0/(Z_0+Z_1)$, so
\begin{equation*}
    \frac{v_\ell}{1-r}
    =\frac{R_\ell e^{-g_\ell}}{Z_0}
    =\softmax(\log R-g)_\ell.
\end{equation*}
When $q=0$, there are no extra channels, $r=0$, and the same normalized identity holds.
\end{proof}

\begin{lemma}[Positive preservation]
\label{lemma:representation_positive}
If $X^{(0)}\in\Delta_k^N$ is strictly positive, then every iterate in the GA-KL mirror trajectory $\{X^{(m)}\}_{m=0}^M$ is strictly positive.
The same conclusion holds for the layer outputs of an LGA-GNN initialized at $Y^{(0)}=X^{(0)}$ with finite parameters.
\end{lemma}
\begin{proof}
The logarithmic and linear terms in~\eqref{eq:gakl_update} and~\eqref{eq:lga_layer} are finite at a strictly positive input.
Softmax has strictly positive outputs whose rows sum to one.
The claim follows by induction.
\end{proof}

We now construct the parameters and bound the layer errors.

\medskip
\noindent\textbf{Parameter construction.}
Fix $a>0$, to be chosen at the end of the proof, and let
\begin{equation*}
    q_m=d_{m+1}-k,\qquad
    q_\star=\max_{0\le m<M}q_m.
\end{equation*}
If $q_\star=0$, every layer has width $k$.
Taking $U^{(m)}=V^{(m)}=I_k$ and $\lambda_m=\eta$ reproduces the analytical trajectory exactly.
We therefore assume $q_\star>0$ and choose
\begin{equation}
    c=2M+1,\qquad
    b\ge\max\left\{\frac1k,\frac{\log(q_\star/a)}{k\log k}\right\},
    \qquad
    \lambda_m=\eta.
    \label{eq:representation_suppression_parameters}
\end{equation}
In particular, $kb\ge1$ and $q_\star k^{-kb}\le a$.
For each layer, set
\begin{equation}
    \begin{aligned}
    U^{(m)}
    &=
    \begin{pmatrix}
    I_k&b\one_{k\times q_m}\\
    \zero_{(d_m-k)\times k}&\zero_{(d_m-k)\times q_m}
    \end{pmatrix},\qquad
    V^{(m)}
    &=
    \begin{pmatrix}
    I_k&c\one_{k\times q_m}\\
    \zero_{(d_m-k)\times k}&c\one_{(d_m-k)\times q_m}
    \end{pmatrix}.
    \end{aligned}
    \label{eq:representation_choice_UV}
\end{equation}
Empty blocks are omitted.
These parameters depend only on $k$, $M$, $\eta$, the prescribed widths, and $a$.
They do not depend on $N$, $W$, or $X^{(0)}$.

\medskip
\noindent\textbf{Control of the extra channels.}
Fix an arbitrary graph and initialization.
Write
\begin{equation*}
    Y^{(m)}
    =\begin{bmatrix}R^{(m)}&E^{(m)}\end{bmatrix},
    \qquad
    s_i^{(m)}=\sum_{\ell=1}^kR_{i\ell}^{(m)},
    \qquad
    r_i^{(m)}=1-s_i^{(m)}.
\end{equation*}
By Lemma~\ref{lemma:representation_positive}, $0<s_i^{(m)}\le1$, and
$r_i^{(m)}=\lVert E_i^{(m)}\rVert_1$.
Let $u=\eta\bar d$.
Since $Y^{(m)}\one=\one$ and $A\one=\bar d\,\one$, substitution of~\eqref{eq:representation_choice_UV} into~\eqref{eq:lga_layer} gives the pre-softmax logits
\begin{equation}
    \begin{bmatrix}
    \log R^{(m)}-\eta AR^{(m)}
    &
    b\log R^{(m)}\one_{k\times q_m}
       -cu\,\one_{N\times q_m}
    \end{bmatrix}.
    \label{eq:representation_prelogits}
\end{equation}
Every entry of $R^{(m)}$ lies in $(0,1]$.
Together with~\eqref{eq:representation_geometry}, this implies
\begin{equation*}
    0\le\eta(AR^{(m)})_{i\ell}
    \le\eta\sum_jA_{ij}
    =u.
\end{equation*}
Applying Lemma~\ref{lemma:representation_control} rowwise yields
\begin{equation}
    r_i^{(m+1)}
    \le q_m k^{-kb}e^{-(c-1)u}
    \le a e^{-2Mu}.
    \label{eq:representation_extra_mass}
\end{equation}
When $q_m=0$, the left-hand side is zero and the same inequality holds.
Thus the extra-channel mass is controlled uniformly over all rows and layers.

\medskip
\noindent\textbf{Propagation of the normalized error.}
Define
\begin{equation*}
    Q_i^{(m)}=\frac{R_i^{(m)}}{s_i^{(m)}},
    \qquad
    h_m=\max_{i\in[N]}
    \operatorname{osc}\!\left(\log Q_i^{(m)}-\log X_i^{(m)}\right),
    \qquad
    r_m=\max_{i\in[N]}r_i^{(m)}.
\end{equation*}
The normalized output $Q^{(m)}$ is exactly $\widehat Y^{(m)}$.
By Lemma~\ref{lemma:representation_control}, the normalized first $k$ channels satisfy
\begin{equation*}
    Q^{(m+1)}
    =\softmax\!\left(\log R^{(m)}-\eta AR^{(m)}\right).
\end{equation*}
Since
$\log R_i^{(m)}=\log Q_i^{(m)}+(\log s_i^{(m)})\one_k^\top$,
the rowwise additive constant cancels under softmax, giving
\begin{equation}
    Q^{(m+1)}
    =\softmax\!\left(\log Q^{(m)}-\eta AR^{(m)}\right).
    \label{eq:representation_normalized_update}
\end{equation}
Lemma~\ref{lemma:representation_lip} gives
\begin{equation}
    \max_i\lVert Q_i^{(m)}-X_i^{(m)}\rVert_1\le h_m.
    \label{eq:representation_probability_error}
\end{equation}
Moreover,
\begin{equation*}
    R_i^{(m)}-X_i^{(m)}
    =s_i^{(m)}(Q_i^{(m)}-X_i^{(m)})
      -r_i^{(m)}X_i^{(m)}.
\end{equation*}
Using $\lVert X_i^{(m)}\rVert_1=1$ and $s_i^{(m)}\le1$, we obtain
\begin{equation}
    \max_i\lVert R_i^{(m)}-X_i^{(m)}\rVert_1
    \le h_m+r_m.
    \label{eq:representation_RS_error}
\end{equation}
Set $D^{(m)}=R^{(m)}-X^{(m)}$.
For every row $i$ and coordinate $\ell$,
\begin{equation*}
    |(AD^{(m)})_{i\ell}|
    \le\sum_jA_{ij}|D_{j\ell}^{(m)}|
    \le\bar d(h_m+r_m).
\end{equation*}
It follows that
\begin{equation*}
    \operatorname{osc}\!\left((AD^{(m)})_i\right)
    \le2\bar d(h_m+r_m).
\end{equation*}
The logarithm of a softmax output differs from its logits by a rowwise constant.
Such constants disappear under $\operatorname{osc}$.
Comparing~\eqref{eq:representation_normalized_update} with the analytical update~\eqref{eq:gakl_update} therefore yields
\begin{equation}
    \begin{aligned}
    h_{m+1}
    &\le h_m+\eta\max_i
       \operatorname{osc}\!\left((AD^{(m)})_i\right)\\
    &\le h_m+2u(h_m+r_m)
     =(1+2u)h_m+2ur_m.
    \end{aligned}
    \label{eq:representation_error_recursion}
\end{equation}

\medskip
\noindent\textbf{Base case and induction.}
At $m=0$, $R^{(0)}=Q^{(0)}=X^{(0)}$ and $r_0=h_0=0$.
Equation~\eqref{eq:representation_normalized_update} then gives
$Q^{(1)}=X^{(1)}$, so $h_1=0$.
We claim that, for $1\le m\le M$,
\begin{equation}
    h_m\le a e^{-2Mu}\left((1+2u)^{m-1}-1\right).
    \label{eq:representation_error_induction}
\end{equation}
The claim holds with equality at $m=1$.
Suppose it holds for some $1\le m<M$.
Combining~\eqref{eq:representation_extra_mass} and~\eqref{eq:representation_error_recursion} gives
\begin{equation*}
    \begin{aligned}
    h_{m+1}
    &\le (1+2u)a e^{-2Mu}
          \left((1+2u)^{m-1}-1\right)
          +2ua e^{-2Mu}\\
    &=a e^{-2Mu}\left((1+2u)^m-1\right),
    \end{aligned}
\end{equation*}
which proves the induction step.
Since $1+2u\le e^{2u}$, equation~\eqref{eq:representation_error_induction} implies
\begin{equation}
    h_m\le a e^{-2Mu}e^{2(m-1)u}\le a,
    \qquad 1\le m\le M.
    \label{eq:representation_normalized_error}
\end{equation}
The same bound holds at $m=0$ because $h_0=0$.

\medskip
\noindent\textbf{Conclusion.}
By~\eqref{eq:representation_RS_error}, the nonnegativity of $E^{(m)}$, and
equations~\eqref{eq:representation_extra_mass} and~\eqref{eq:representation_normalized_error},
\begin{equation*}
    \begin{aligned}
    \left\lVert
    Y_i^{(m)}-
    \begin{bmatrix}X_i^{(m)}&\zero_{d_m-k}\end{bmatrix}
    \right\rVert_1
    &=\lVert R_i^{(m)}-X_i^{(m)}\rVert_1
      +\lVert E_i^{(m)}\rVert_1\\
    &\le h_m+2r_m
    \le3a.
    \end{aligned}
\end{equation*}
Choosing $a=\varepsilon_{\mathrm{align}}/3$ proves~\eqref{eq:alignment}.
The same construction also gives
\begin{equation}
    \max_i\lVert\widehat Y_i^{(m)}-X_i^{(m)}\rVert_1
    \le a,\qquad 0\le m\le M.
    \label{eq:representation_normalized_alignment}
\end{equation}
The parameter choices in~\eqref{eq:representation_suppression_parameters} and~\eqref{eq:representation_choice_UV} are independent of $N$, $W$, and the initialization, completing the proof.
\end{proof}

\subsection{Proof of Theorem~\ref{thm:stationarity_lga}}

\begin{proof}
By Theorem~\ref{thm:gakl_convergence}, the analytical GA-KL iterates
$\{X^{(m)}\}_{m=0}^M$ with $\eta=(C_W+1)^{-1}$ satisfy
\begin{equation}
    \min_{0\le m<M}
    B_\omega\!\left(\mathcal T(X^{(m)};\eta,p),X^{(m)};p\right)
    \le\frac{C_W}{M(C_W+1-L_p)}.
    \label{eq:representation_GAKL_gap}
\end{equation}
By Theorem~\ref{thm:nonnegative},
\begin{equation*}
    L_p=\bar d
    =\frac{\lVert W\rVert_{1,1}}N
    \le C_W,
\end{equation*}
and therefore $C_W+1-L_p\ge1$.
Choosing $M=\lceil2C_W/\varepsilon_{\mathrm{stat}}\rceil$ ensures that, for some
$m_\star\in\{0,\ldots,M-1\}$,
\begin{equation}
    B_\omega\!\left(\mathcal T(X^{(m_\star)};\eta,p),X^{(m_\star)};p\right)
    \le\frac{C_W}{M}
    \le\frac{\varepsilon_{\mathrm{stat}}}{2}.
    \label{eq:representation_half_gap}
\end{equation}

We next establish a uniform continuity bound for the GA-KL residual.
Define
\begin{equation*}
    \rho(Z)
    =B_\omega\!\left(\mathcal T(Z;\eta,p),Z;p\right),
    \qquad A=P^{-1}W,\qquad u=\eta\bar d.
\end{equation*}
For a positive simplex-valued matrix $Z$, write
\begin{equation*}
    g_i(Z)=\eta(AZ)_i,\qquad
    v_i(Z)=Z_i\odot e^{-g_i(Z)},\qquad
    \zeta_i(Z)=\sum_{\ell=1}^kv_{i\ell}(Z),\qquad
    t_i(Z)=\frac{v_i(Z)}{\zeta_i(Z)}.
\end{equation*}
Here $t_i(Z)=\mathcal T(Z;\eta,p)_i$.
Since $A\ge0$ and $A\one=\bar d\,\one$,
\begin{equation}
    0\le g_{i\ell}(Z)\le u<1,\qquad
    e^{-u}\le\zeta_i(Z)\le1,
    \label{eq:representation_tilt_bounds}
\end{equation}
where $u=\eta\lVert W\rVert_{1,1}/N\le\eta C_W<1$.

Fix $Z,Z'\in\mathrm{ri}(\Delta_k^N)$ and let
$\Delta=\max_i\lVert Z_i-Z'_i\rVert_1$.
For every row $i$,
\begin{equation}
    \lVert g_i(Z)-g_i(Z')\rVert_\infty
    \le\eta\sum_jA_{ij}\lVert Z_j-Z'_j\rVert_1
    \le u\Delta.
    \label{eq:representation_tilt_difference}
\end{equation}
Using $\sum_\ell(Z_{i\ell}-Z'_{i\ell})=0$ and
$|e^{-s}-e^{-t}|\le|s-t|$ for $s,t\ge0$, we obtain
\begin{equation}
    \begin{aligned}
    |\zeta_i(Z)-\zeta_i(Z')|
    &\le
    \left|\sum_{\ell=1}^k
    (Z_{i\ell}-Z'_{i\ell})(e^{-g_{i\ell}(Z)}-1)\right|\\
    &\quad+
    \sum_{\ell=1}^k Z'_{i\ell}
       |e^{-g_{i\ell}(Z)}-e^{-g_{i\ell}(Z')}|\\
    &\le(1-e^{-u})\Delta+u\Delta
    \le2u\Delta.
    \end{aligned}
    \label{eq:representation_normalizer_difference}
\end{equation}
Equation~\eqref{eq:representation_tilt_bounds} and the mean value theorem then give
\begin{equation}
    |\log\zeta_i(Z)-\log\zeta_i(Z')|
    \le e^u|\zeta_i(Z)-\zeta_i(Z')|
    \le2ue^u\Delta.
    \label{eq:representation_log_normalizer_difference}
\end{equation}
Similarly,
\begin{equation*}
    \begin{aligned}
    \lVert v_i(Z)-v_i(Z')\rVert_1
    &\le
    \sum_{\ell=1}^k|Z_{i\ell}-Z'_{i\ell}|e^{-g_{i\ell}(Z)}\\
    &\quad+
    \sum_{\ell=1}^kZ'_{i\ell}
       |e^{-g_{i\ell}(Z)}-e^{-g_{i\ell}(Z')}|\\
    &\le(1+u)\Delta.
    \end{aligned}
\end{equation*}
Since $|\zeta_i(Z)-\zeta_i(Z')|\le\lVert v_i(Z)-v_i(Z')\rVert_1$, normalization yields
\begin{equation}
    \begin{aligned}
    \lVert t_i(Z)-t_i(Z')\rVert_1
    &\le
    \frac{\lVert v_i(Z)-v_i(Z')\rVert_1}{\zeta_i(Z)}
    +\frac{|\zeta_i(Z)-\zeta_i(Z')|}{\zeta_i(Z)}\\
    &\le2e^u\lVert v_i(Z)-v_i(Z')\rVert_1
    \le2e^u(1+u)\Delta.
    \end{aligned}
    \label{eq:representation_tilted_probability_difference}
\end{equation}

The identity
$t_{i\ell}(Z)/Z_{i\ell}=e^{-g_{i\ell}(Z)}/\zeta_i(Z)$ gives
\begin{equation}
    \begin{aligned}
    D_{\mathrm{KL}}(t_i(Z)\Vert Z_i)=\sum_{\ell=1}^k t_{i\ell}(Z)\bigl(-g_{i\ell}(Z)-\log\zeta_i(Z)\bigr)=-\langle t_i(Z),g_i(Z)\rangle-\log\zeta_i(Z).
    \end{aligned}
    \label{eq:representation_residual_identity}
\end{equation}
Combining~\eqref{eq:representation_tilt_bounds}--\eqref{eq:representation_residual_identity} gives
\begin{equation*}
    \begin{aligned}
    &\left|
    D_{\mathrm{KL}}(t_i(Z)\Vert Z_i)
    -D_{\mathrm{KL}}(t_i(Z')\Vert Z'_i)
    \right|\\
    &\quad\le
    u\lVert t_i(Z)-t_i(Z')\rVert_1
    +\lVert g_i(Z)-g_i(Z')\rVert_\infty
    +|\log\zeta_i(Z)-\log\zeta_i(Z')|\\
    &\quad\le
    \bigl(2ue^u(1+u)+u+2ue^u\bigr)\Delta\\
    &\quad=
    u\bigl(1+2e^u(2+u)\bigr)\Delta
    \le u(1+6e)\Delta.
    \end{aligned}
\end{equation*}
Multiplying by $p_i$ and summing over rows, using~\eqref{eq:representation_geometry}, yields
\begin{equation}
    \begin{aligned}
    |\rho(Z)-\rho(Z')|
    &\le\left(\sum_{i=1}^Np_i\right)u(1+6e)\Delta\\
    &=\eta\lVert W\rVert_{1,1}(1+6e)\Delta
    \le K_C\Delta,
    \qquad K_C=\eta C_W(1+6e).
    \end{aligned}
    \label{eq:representation_residual_lip}
\end{equation}
The constant $K_C$ is independent of $N$, $W$, and the smallest coordinates of $Z$ and $Z'$.

We now apply the parameter construction in the proof of Theorem~\ref{thm:alignment} with
\begin{equation*}
    0<a\le
    \min\left\{
    \frac{\varepsilon_{\mathrm{align}}}{3},
    \frac{\varepsilon_{\mathrm{stat}}}{2K_C}
    \right\}.
\end{equation*}
The same parameters satisfy~\eqref{eq:alignment} and~\eqref{eq:representation_normalized_alignment}.
In particular,
\begin{equation*}
    \max_i
    \lVert\widehat Y_i^{(m_\star)}-X_i^{(m_\star)}\rVert_1
    \le a.
\end{equation*}
Applying~\eqref{eq:representation_residual_lip} at the index $m_\star$ from~\eqref{eq:representation_half_gap}, we obtain
\begin{equation*}
    \begin{aligned}
    S(\widehat Y^{(m_\star)})=\rho(\widehat Y^{(m_\star)})\le\rho(X^{(m_\star)})+K_C\max_i\lVert\widehat Y_i^{(m_\star)}-X_i^{(m_\star)}\rVert_1\le\frac{\varepsilon_{\mathrm{stat}}}{2}+K_Ca\le\varepsilon_{\mathrm{stat}}.
    \end{aligned}
\end{equation*}
This proves~\eqref{eq:lga_stationarity}.
The construction preserves the depth $M$ and the prescribed layer widths, and all parameter choices are independent of $N$, $W$, and the initialization.
\end{proof}

\subsection{Justification of Remark~\ref{rem:risk}}

\begin{proof}
Let $H=MT_{\mathrm{train}}$ be the total unrolled depth.
For each graph $W\in\mathcal D$, let $X_W^{(\ell)}$ denote the analytical GA-KL iterates initialized at the same state as the learned recurrence.
With $M$ analytical updates per recurrent step, the comparator is
\begin{equation*}
    \mathcal L_{\mathrm{GAKL}} = \frac1{\lvert\mathcal D\rvert} \sum_{W\in\mathcal D} \sum_{t=1}^{T_{\mathrm{train}}} \frac{f(X_W^{(tM)})}{\lvert\mathcal E_W\rvert}.
\end{equation*}

If every layer has width $k$, the identity construction in the proof of Theorem~\ref{thm:alignment} gives exact equality of the two objectives.
Otherwise, fix $a>0$ and take
\begin{equation*}
    c=2H+1,\qquad
    b\ge\max\left\{\frac1k,\frac{\log(q_\star/a)}{k\log k}\right\},
    \qquad
    \lambda_m=\eta.
\end{equation*}
For each layer position $m$ within the shared block, use the matrices in~\eqref{eq:representation_choice_UV}.
Their dimensions depend only on the position within the block, and $b$, $c$, and $\eta$ remain unchanged across recurrent steps.
The resulting depth-$H$ network therefore repeats the same parameter tuple at every occurrence of each layer position.

Applying the error argument in the proof of Theorem~\ref{thm:alignment} over the horizon $H$ gives a normalized row error of at most $a$ at every layer.
At each block boundary the width is $k$, so the learned output is already normalized.
Writing $Y_W^t$ for the output after recurrent step $t$, we have
\begin{equation}
    \max_i\lVert Y_{W,i}^t-X_{W,i}^{(tM)}\rVert_1
    \le a,
    \qquad
    W\in\mathcal D,\quad 1\le t\le T_{\mathrm{train}}.
    \label{eq:representation_shared_alignment}
\end{equation}

It remains to control the empirical objective.
For any $Z,X\in\Delta_k^N$, the quadratic objective satisfies
\begin{equation*}
    \begin{aligned}
    f(Z)-f(X)=\frac12\sum_{i,j}W_{ij}
      \bigl(\langle Z_i,Z_j\rangle
            -\langle X_i,X_j\rangle\bigr)=\frac12\sum_{i,j}W_{ij}
      \bigl(\langle Z_i-X_i,Z_j\rangle
            +\langle X_i,Z_j-X_j\rangle\bigr).
    \end{aligned}
\end{equation*}
All rows are probability vectors, so
$\lVert X_i\rVert_\infty,\lVert Z_i\rVert_\infty\le1$.
If $\max_i\lVert Z_i-X_i\rVert_1\le a$, the nonnegativity of $W$ gives
\begin{equation*}
    \begin{aligned}
    \lvert f(Z)-f(X)\rvert\le\frac12\sum_{i,j}W_{ij}
       \bigl(\lVert Z_i-X_i\rVert_1+\lVert Z_j-X_j\rVert_1\bigr)\le a\sum_{i,j}W_{ij}=a\lVert W\rVert_{1,1}.
    \end{aligned}
\end{equation*}
Using~\eqref{eq:representation_shared_alignment} in the finite objective~\eqref{eq:train_objective} therefore yields
\begin{equation*}
    \begin{aligned} 
    \lvert\mathcal L_\Theta-\mathcal L_{\mathrm{GAKL}}\rvert \le \frac1{\lvert\mathcal D\rvert} \sum_{W\in\mathcal D} \sum_{t=1}^{T_{\mathrm{train}}} \frac{\lvert f(Y_W^t)-f(X_W^{(tM)})\rvert}{\lvert\mathcal E_W\rvert}\le \frac{aT_{\mathrm{train}}}{\lvert\mathcal D\rvert} \sum_{W\in\mathcal D} \frac{\lVert W\rVert_{1,1}}{\lvert\mathcal E_W\rvert}. 
    \end{aligned}
\end{equation*}

For any $\delta>0$, choose
\begin{equation*}
    0<a\le \frac{\delta}{ 1+\dfrac{T_{\mathrm{train}}}{|\mathcal D|} \sum_{W\in\mathcal D} \dfrac{\|W\|_{1,1}}{|\mathcal E_W|}}.
\end{equation*}
Then $|\mathcal L_\Theta-\mathcal L_{\mathrm{GAKL}}|\le\delta$, and in particular
$\mathcal L_\Theta\le\mathcal L_{\mathrm{GAKL}}+\delta$.
Taking the infimum over $\Theta$ and then letting $\delta\downarrow0$ proves~\eqref{eq:risk_containment}.
\end{proof}

\begin{table}[tb]
  \centering
  \caption{Architecture ablation on the 14 real-world graphs.
  The first three columns after $k$ give the mean Cut and standard deviation.
  Wins, ties, and losses compare \texttt{LGA-GNN} with the indicated architecture using each graph's five-run mean.}
  \label{tab:lgaarchitecture}
  \small
  \begin{tabular}{@{}r r r r rr@{}}
    \toprule
    & \multicolumn{3}{c}{Cut (\%) $\uparrow$} & \multicolumn{2}{c}{\texttt{LGA-GNN} W/T/L} \\
    \cmidrule(lr){2-4}\cmidrule(l){5-6}
    $k$ & \texttt{GNN} & \texttt{Uniform-KL-GNN} & \texttt{LGA-GNN} & vs.\ \texttt{GNN} & vs.\ \texttt{Uniform-KL-GNN} \\
    \midrule
    2 & $73.296\pm 0.010$ & $72.499\pm 0.034$ & $\mathbf{74.474\pm 0.012}$ & 14/0/0 & 14/0/0 \\
    3 & $88.196\pm 0.013$ & $87.994\pm 0.029$ & $\mathbf{88.846\pm 0.006}$ & 13/0/1 & 14/0/0 \\
    4 & $93.549\pm 0.010$ & $93.607\pm 0.018$ & $\mathbf{93.978\pm 0.009}$ & 13/0/1 & 13/0/1 \\
    5 & $95.939\pm 0.006$ & $96.097\pm 0.014$ & $\mathbf{96.349\pm 0.003}$ & 14/0/0 & 12/0/2 \\
    \bottomrule
  \end{tabular}
\end{table}

\begin{figure}[t]
  \centering
  \includegraphics[width=0.8\linewidth]{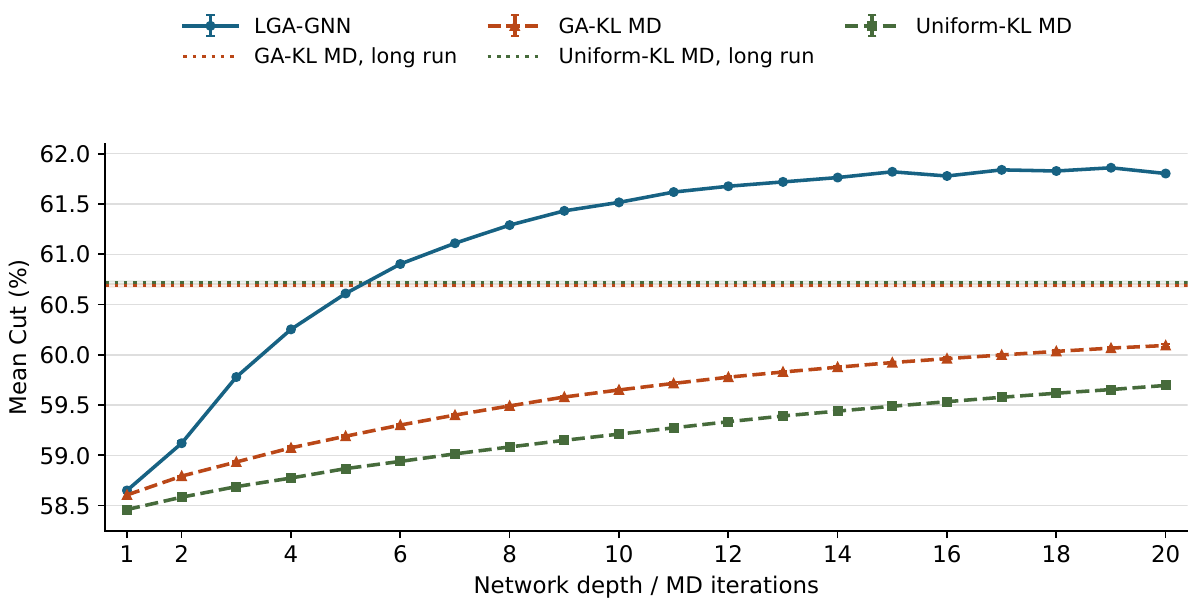}
  \caption{Effect of depth on mean Cut on ten RGGs. Each learned point represents a separately trained network. One learned layer corresponds to one MD iteration. Horizontal dotted lines show the long-run MD references obtained with up to $300{,}000$ iterations.}
  \label{fig:lga-ablation-capacity}
\end{figure}

\section{Ablation Study}
\label{app:ablation}

Across all ablation experiments, we report the mean and sample standard deviation over five inference repeats, with each repeat first averaged equally across the graphs in the corresponding experiment. Error bars indicate one sample standard deviation.

\subsection{Effect of GA-KL divergence}
\label{app:signed-geometry-ablation}

To assess the contribution of the lifted geometry-aligned update, we compare \texttt{LGA-GNN} with a matched generic \texttt{GNN} and a uniform-KL variant, \texttt{Uniform-KL-GNN}, on the $14$ real-world graphs. All three networks use the same training and inference procedures, with GraphNorm applied separately to their self-feature and neighbor-aggregation branches.
At layer $m$, the generic \texttt{GNN} updates its node states according to
\begin{align*}
    Y^{(m+1)} = \text{Softmax}\left(Y^{(m)}U^{(m)}+WY^{(m)}V^{(m)}\right).  
\end{align*}
\texttt{Uniform-KL-GNN} follows the same update as \texttt{LGA-GNN}, with the preconditioner set to $p=1$.
We train a separate model for each architecture and each $k\in\{2,3,4,5\}$, using $T_{\mathrm{train}}=5$ recurrent steps during training and $T_{\mathrm{infer}}=100$ at test time.
Each inference run uses eight trajectories and applies CER to obtain the final discrete solution.

\begin{table}[t]
  \centering
  \caption{Recurrent refinement on the same ten graphs. Inference time is averaged over five runs per graph.}
  \label{tab:lga-ablation-horizons}
  \small
  \setlength{\tabcolsep}{4pt}
  \begin{tabular}{@{}rrr@{\qquad}rrr@{}}
    \toprule
    \multicolumn{3}{c}{$T_{\mathrm{infer}}=100$} &
    \multicolumn{3}{c}{$T_{\mathrm{train}}=5$} \\
    \cmidrule(r){1-3}\cmidrule(l){4-6}
    $T_{\mathrm{train}}$ & Cut (\%) & Time (s) &
    $T_{\mathrm{infer}}$ & Cut (\%) & Time (s) \\
    \midrule
    1 & $62.260\pm 0.003$ & $1.694\pm 0.004$ & 1 & $61.861\pm 0.009$ & $0.175\pm 0.002$ \\
    2 & $62.294\pm 0.004$ & $1.667\pm 0.001$ & 5 & $62.188\pm 0.008$ & $0.235\pm 0.001$ \\
    5 & $\mathbf{62.326\pm 0.005}$ & $1.694\pm 0.054$ & 10 & $62.238\pm 0.008$ & $0.312\pm 0.002$ \\
    10 & $62.170\pm 0.004$ & $1.690\pm 0.003$ & 20 & $62.272\pm 0.005$ & $0.464\pm 0.002$ \\
       & &  & 50 & $62.306\pm 0.007$ & $0.926\pm 0.001$ \\
       & &  & 100 & $\mathbf{62.326\pm 0.005}$ & $1.694\pm 0.054$ \\
    \bottomrule
  \end{tabular}
\end{table}

Table~\ref{tab:lgaarchitecture} shows that \texttt{LGA-GNN} achieves the highest mean Cut at every $k$. \texttt{Uniform-KL-GNN} performs worse than the generic \texttt{GNN} at $k=2$ and $3$. Incorporating degree scaling improves mean Cut over \texttt{Uniform-KL-GNN} at all four values of $k$.

\subsection{Depth, width, and recurrent refinement}
\label{app:lga-ablation-details}

We conduct the depth, width, and recurrent-refinement ablations on ten fixed RGGs with $(N, k)=(10{,}000, 2)$ and target mean degree $16$.
We use the same five inference seeds across configurations, with eight trajectories per run and CER for all methods. 
Training budgets are fixed within each sweep, and we select checkpoints on $20$ validation graphs.

\paragraph{Network depth and width.}

We train a separate network at each depth from $1$ to $20$ with hidden width $128$, and at each width in $\{2,32,64,128,256\}$ with depth $20$. Each network is trained for $12,500$ optimizer updates.
Both sweeps use $T_{\mathrm{train}}=T_{\mathrm{infer}}=1$ to compare depth and width at a fixed recurrence count.
We compare a depth-$D$ network with $D$ steps of Uniform-KL MD and GA-KL MD from the same initial states.
For $f(X)=\frac12\tr(X^\top WX)$, the coefficient multiplying $(WX)_i$ in~\eqref{eq:gakl_update} is $\eta/p_i$.
GA-KL MD uses $\eta=2/\bar d$, the reciprocal of its exact relative smoothness constant, giving $\eta/p_i^\star=2/d_i$.
For Uniform-KL MD, the bound $\lambda_{\max}(W)\le d_{\max}=\max_i d_i$ motivates the conservative choice $\eta=2/d_{\max}$.
Both choices satisfy the descent condition in~\eqref{eq:gakl_descent_geometry}.
For GA-KL MD, substituting $L_{p^\star}=\bar d$ and $\lVert W\rVert_{1,1}=N\bar d$ into Theorem~\ref{thm:gakl_convergence} gives $\min_{0\le m<M} S(X^{(m)})/N\le 2/M$.
We additionally run both MD methods for up to $300{,}000$ iterations with the same initial states, step sizes, and CER procedure to obtain long-run references.
As shown in Figure~\ref{fig:lga-ablation-capacity}, the depth-$20$ \texttt{LGA-GNN} cuts $61.803\%$ of edges, compared with $60.093\%$ for GA-KL MD and $59.695\%$ for Uniform-KL MD after $20$ steps.
The long-run mean Cuts reach $60.690\%$ for GA-KL MD and $60.719\%$ for Uniform-KL MD, remaining $1.113$ and $1.084$ percentage points below the depth-$20$ network, respectively. These results demonstrate that the learned updates achieve higher solution quality even when the analytical methods are given substantially more iterations.
Overall, solution quality improves as the network becomes deeper, with gains gradually diminishing as performance approaches saturation.

For the width experiments shown in Table~\ref{tab:lga-ablation-width}, the width-$k$ network achieves a mean Cut of $61.721\%$ without dimensional lifting at depth 20. 
It exceeds the long-run GA-KL MD and Uniform-KL MD results by $1.031$ and $1.002$ percentage points, respectively.
Increasing the width to $32$--$256$ yields a further $0.082$--$0.141$ percentage points, with no consistent improvement as width increases.

\begin{table}[tb]
  \centering
  \caption{Effect of hidden width at depth $20$, with $T_{\mathrm{train}}=T_{\mathrm{infer}}=1$.}
  \label{tab:lga-ablation-width}
  \small
  \setlength{\tabcolsep}{4pt}
  \begin{tabular}{@{}lrrrrr@{}}
    \toprule
    Hidden width & 2 & 32 & 64 & 128 & 256 \\
    \midrule
    Mean Cut $\uparrow$ (\%) & $61.721\pm 0.007$ & $61.853\pm 0.011$ & $\mathbf{61.862\pm 0.009}$ & $61.803\pm 0.006$ & $61.842\pm 0.006$ \\
    \bottomrule
  \end{tabular}
\end{table}

\paragraph{Training and inference iterations.}
With depth $20$ and width $128$, we vary the number of recurrent updates per training batch while fixing the total budget at $62{,}500$ optimizer updates.
We select checkpoints using $T_{\mathrm{infer}}=100$ on the validation graphs.
As shown in Table~\ref{tab:lga-ablation-horizons}, training with five recurrent steps yields the highest mean Cut among the tested settings ($62.326\%$).
With $T_{\mathrm{train}}=5$ fixed, increasing $T_{\mathrm{infer}}$ produces better solutions at the cost of longer inference time.

\clearpage 

\section{Detailed Results on Each Instance}
\label{app:obj-time}
We evaluate \texttt{LGA-GNN} at $T_{\mathrm{infer}}\in\{10,20,\ldots,100\}$ and each baseline at $10\%,20\%,\ldots,100\%$ of its full runtime budget.
Each curve setting is evaluated separately over five runs, with full-budget results reused from the main experiments. The horizontal dashed lines show the one-hour \texttt{COPT} reference.
\begin{figure*}[h]
  \centering
  \includegraphics[width=0.92\textwidth]{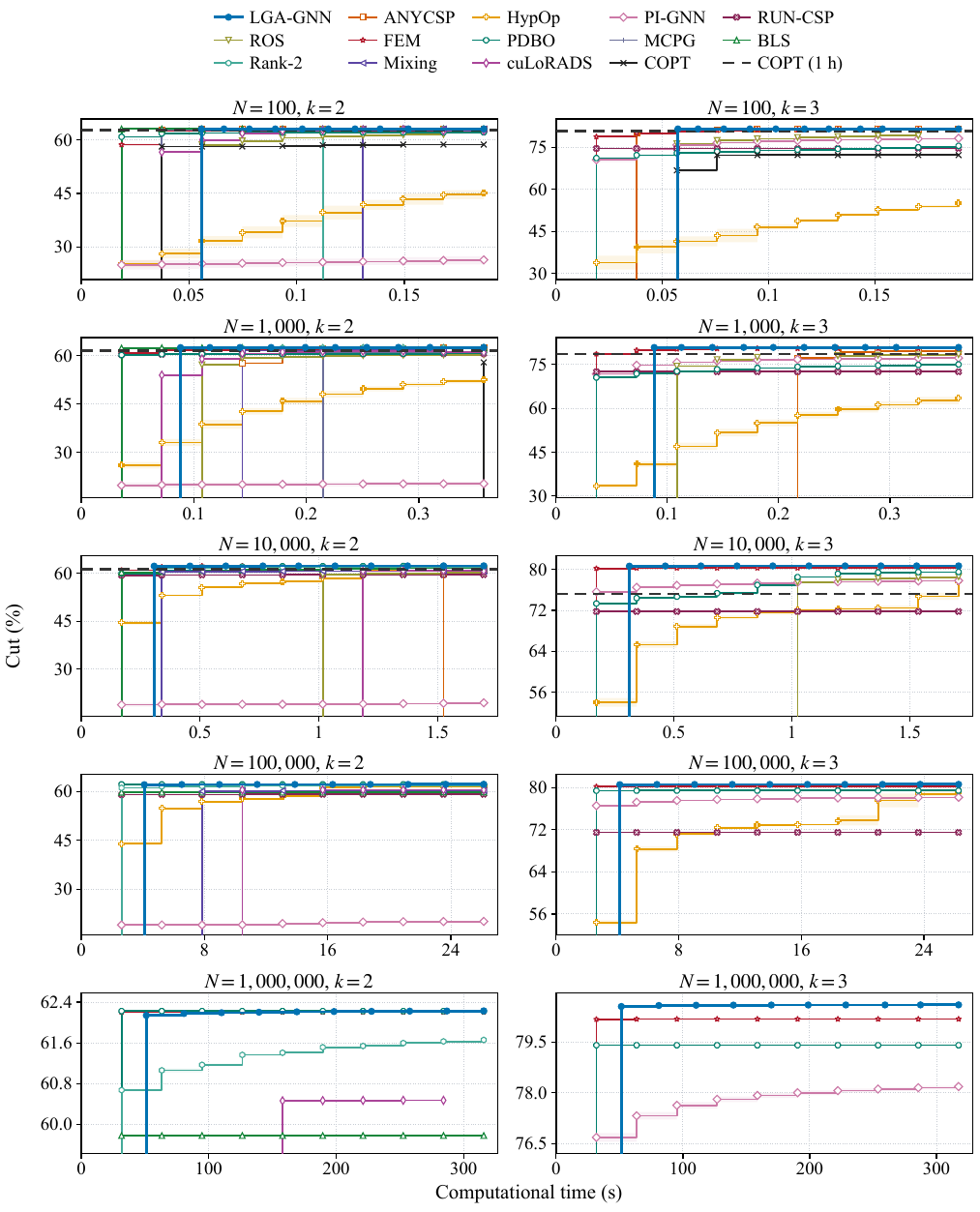}
  \caption{Objective--time results on RGGs for $k=2,3$. Points show means over five runs, and shaded bands indicate one standard deviation. Each run is averaged over ten graphs at the same size. Dashed horizontal lines show the COPT (1 h) reference.}
  \label{fig:obj-time-rgg-k23-01}
\end{figure*}

\begin{figure*}[!p]
  \centering
  \includegraphics[width=\textwidth]{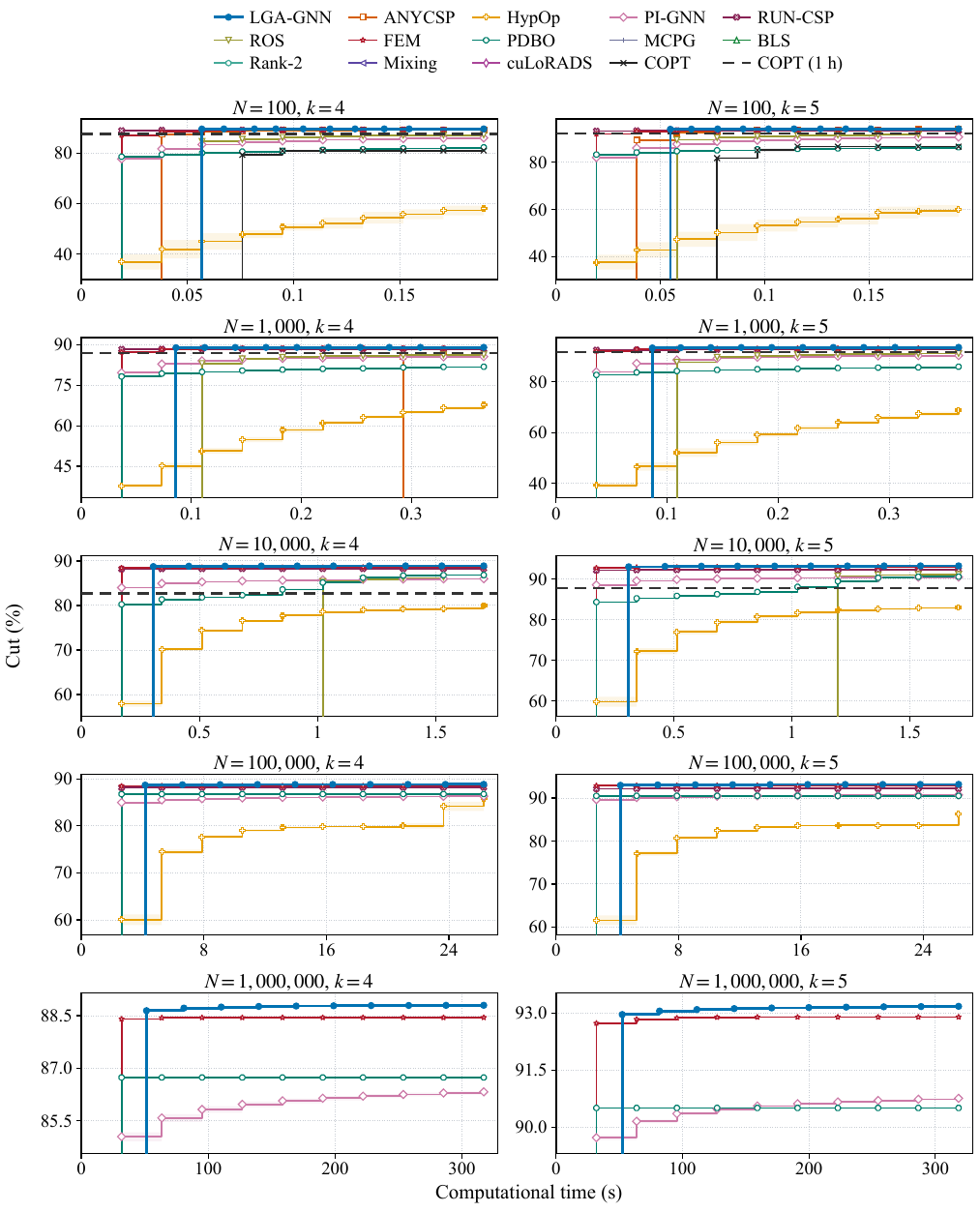}
  \caption{Objective--time results on RGGs for $k=4,5$. Points show means over five runs, and shaded bands indicate one standard deviation. Each run is averaged over ten graphs at the same size. Dashed horizontal lines show the COPT (1 h) reference.}
  \label{fig:obj-time-rgg-k45-01}
\end{figure*}

\begin{figure*}[!p]
  \centering
  \includegraphics[width=\textwidth]{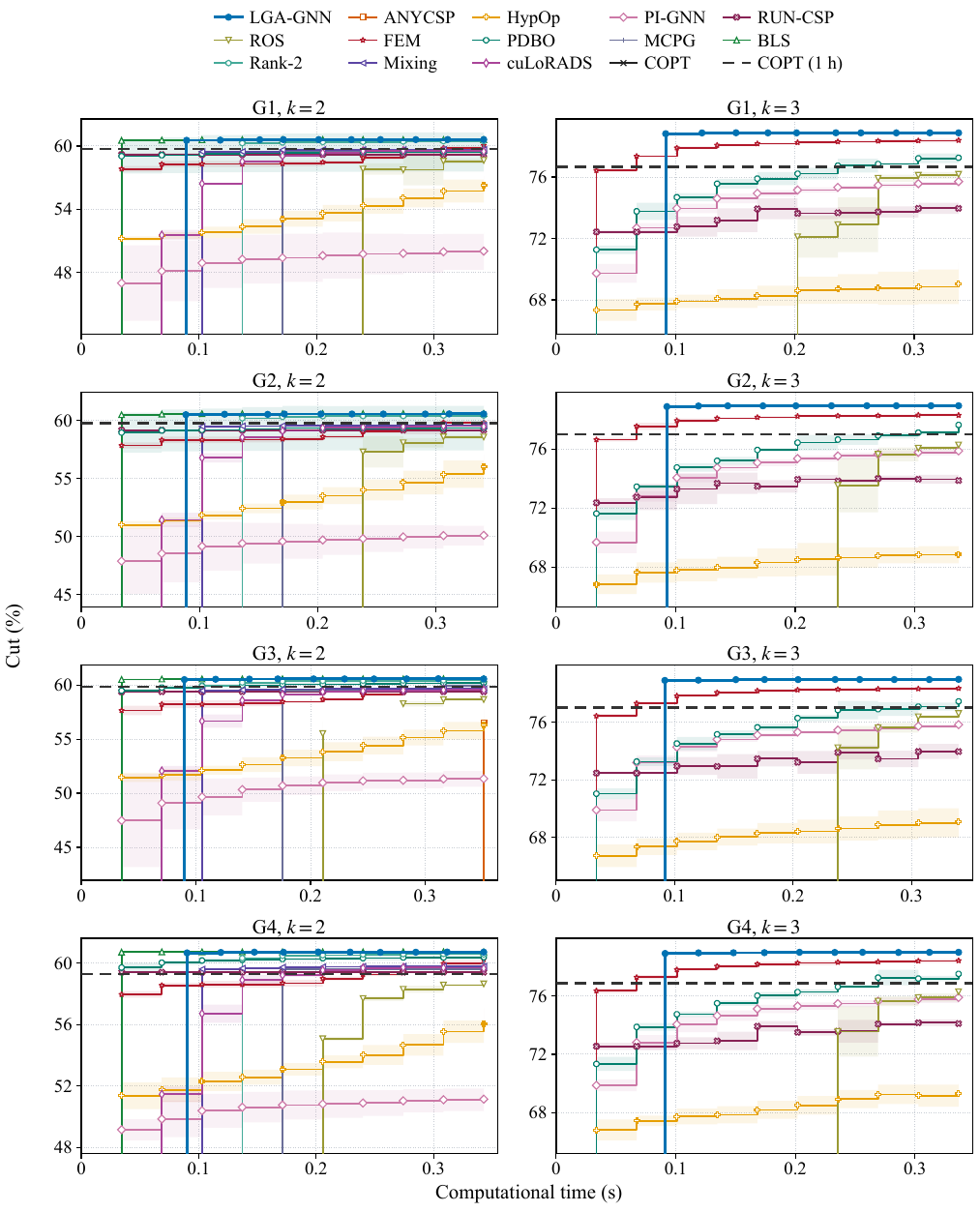}
  \caption{Objective--time results on Gset instances for $k=2,3$. Points show means over five runs, and shaded bands indicate one standard deviation. Dashed horizontal lines show the COPT (1 h) reference.}
  \label{fig:obj-time-gset-k23-01}
\end{figure*}

\begin{figure*}[!p]
  \centering
  \includegraphics[width=\textwidth]{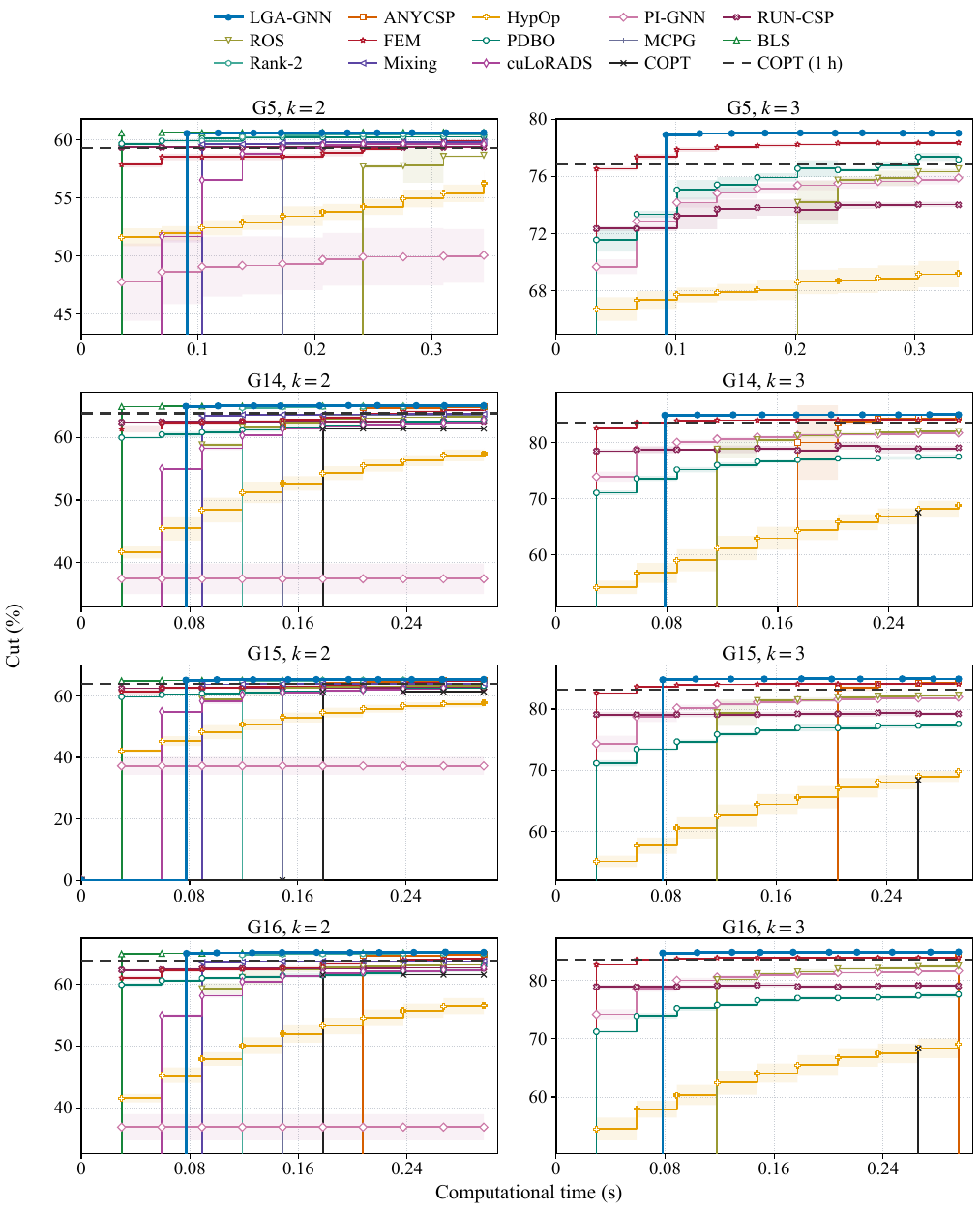}
  \caption{Objective--time results on Gset instances for $k=2,3$. Points show means over five runs, and shaded bands indicate one standard deviation. Dashed horizontal lines show the COPT (1 h) reference.}
  \label{fig:obj-time-gset-k23-02}
\end{figure*}

\begin{figure*}[!p]
  \centering
  \includegraphics[width=\textwidth]{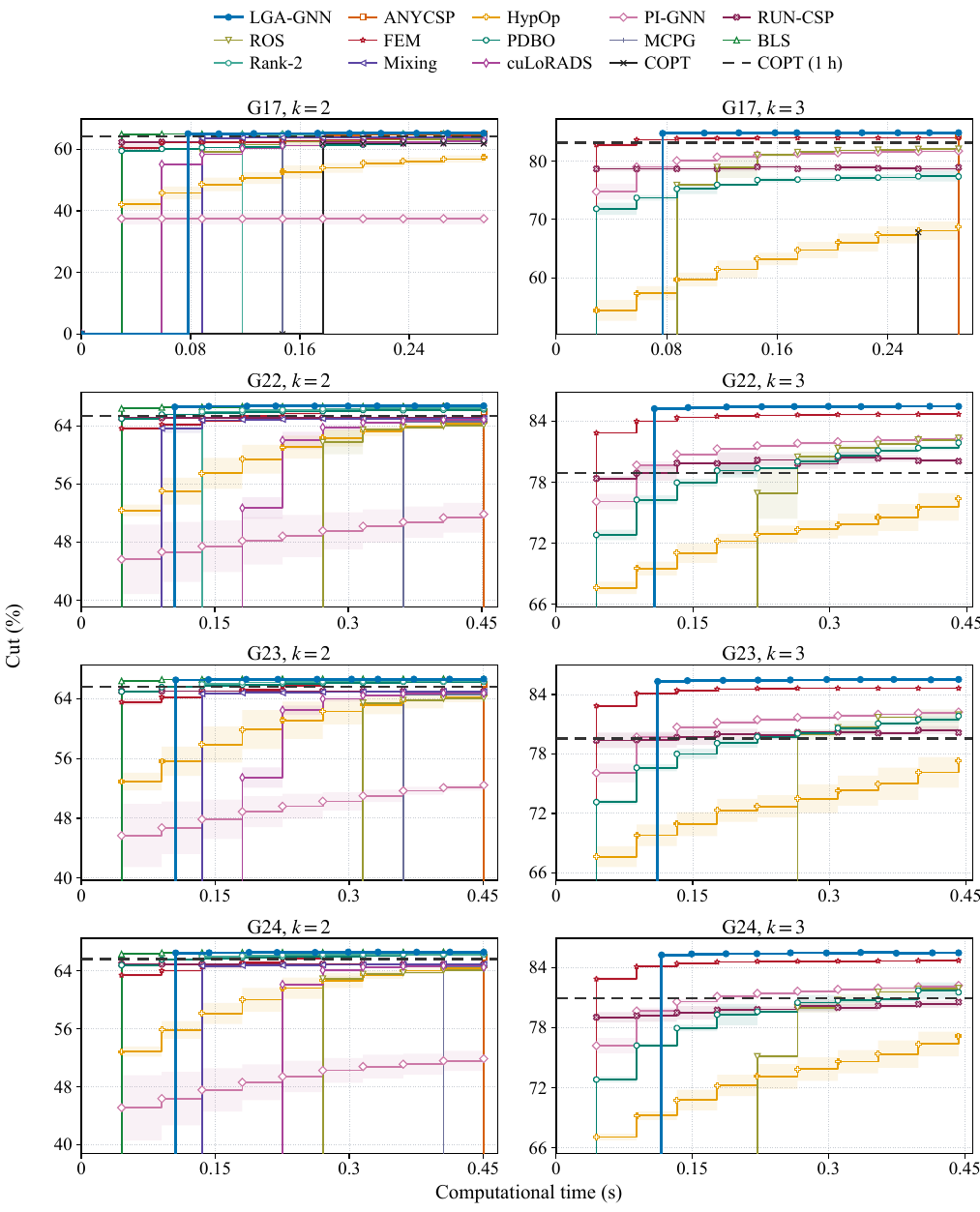}
  \caption{Objective--time results on Gset instances for $k=2,3$. Points show means over five runs, and shaded bands indicate one standard deviation. Dashed horizontal lines show the COPT (1 h) reference.}
  \label{fig:obj-time-gset-k23-03}
\end{figure*}

\begin{figure*}[!p]
  \centering
  \includegraphics[width=\textwidth]{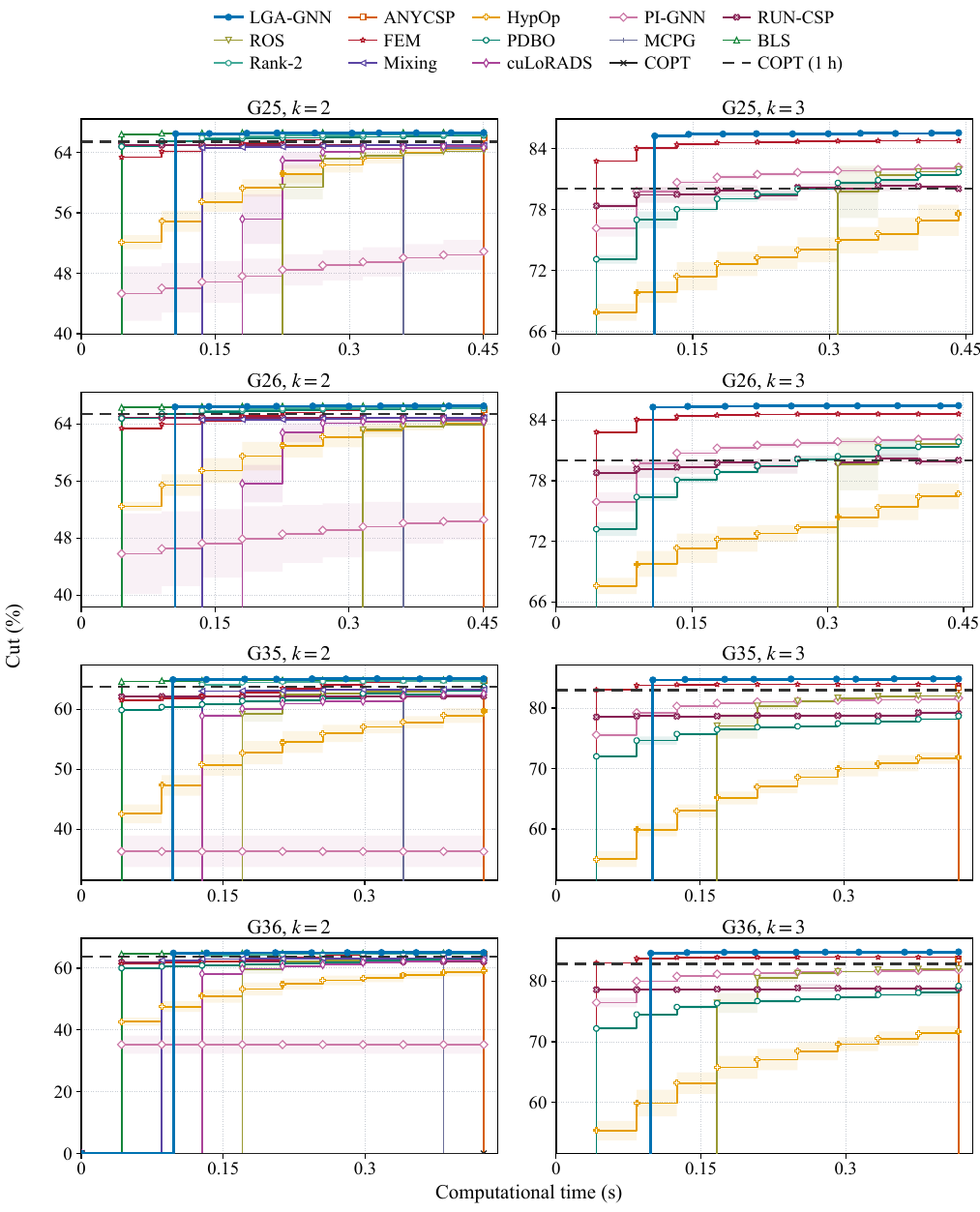}
  \caption{Objective--time results on Gset instances for $k=2,3$. Points show means over five runs, and shaded bands indicate one standard deviation. Dashed horizontal lines show the COPT (1 h) reference.}
  \label{fig:obj-time-gset-k23-04}
\end{figure*}

\begin{figure*}[!p]
  \centering
  \includegraphics[width=\textwidth]{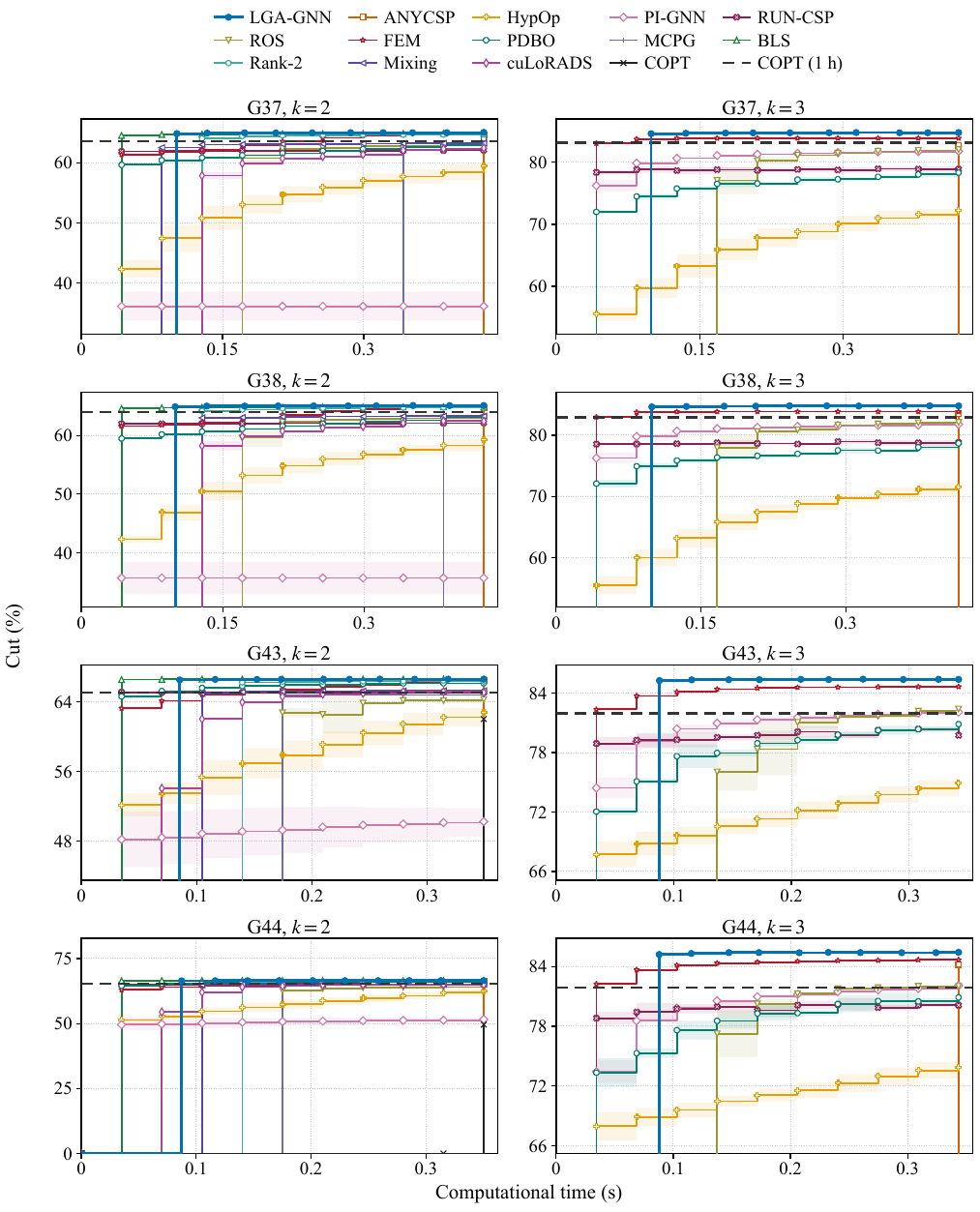}
  \caption{Objective--time results on Gset instances for $k=2,3$. Points show means over five runs, and shaded bands indicate one standard deviation. Dashed horizontal lines show the COPT (1 h) reference.}
  \label{fig:obj-time-gset-k23-05}
\end{figure*}

\begin{figure*}[!p]
  \centering
  \includegraphics[width=\textwidth]{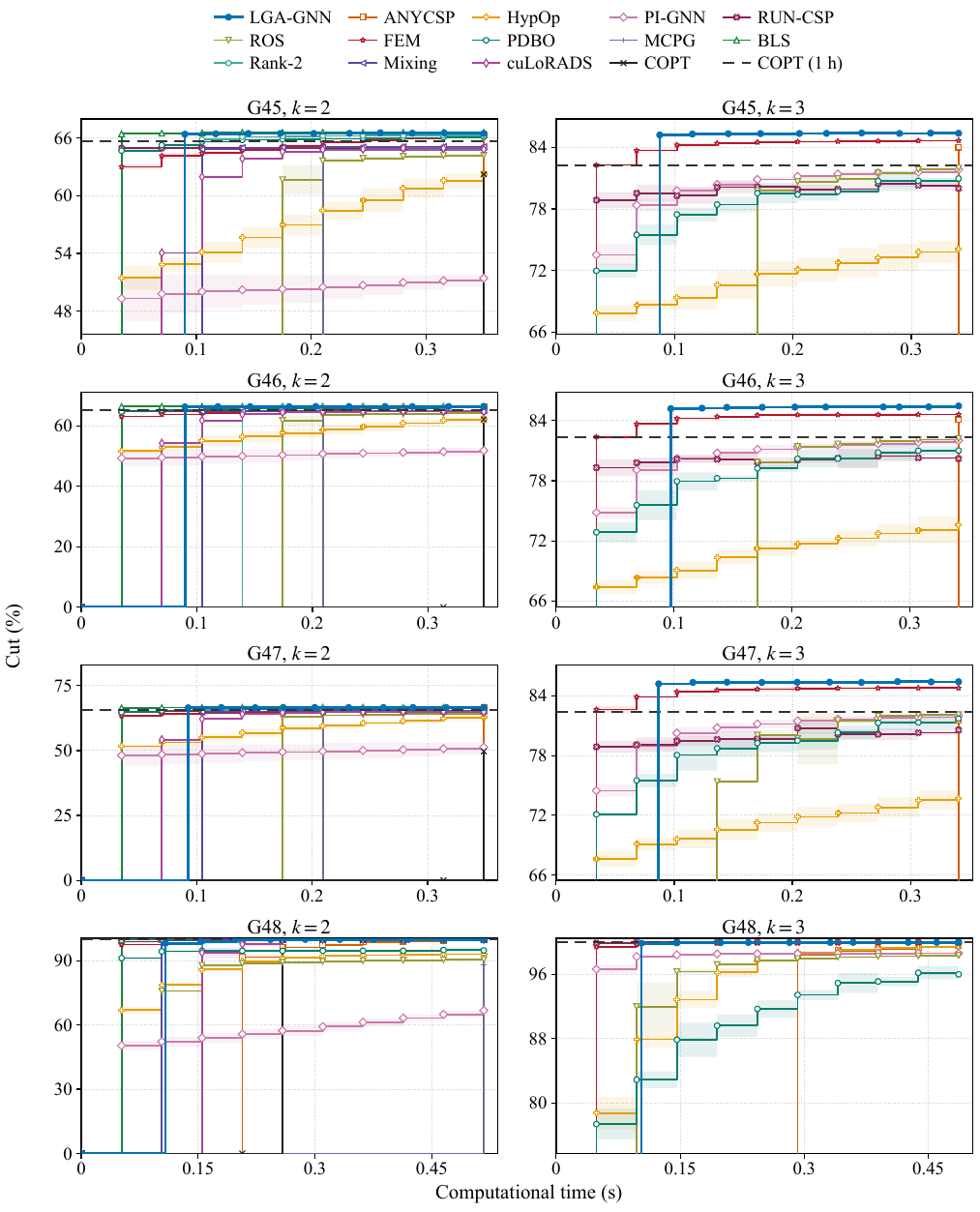}
  \caption{Objective--time results on Gset instances for $k=2,3$. Points show means over five runs, and shaded bands indicate one standard deviation. Dashed horizontal lines show the COPT (1 h) reference.}
  \label{fig:obj-time-gset-k23-06}
\end{figure*}

\begin{figure*}[!p]
  \centering
  \includegraphics[width=\textwidth]{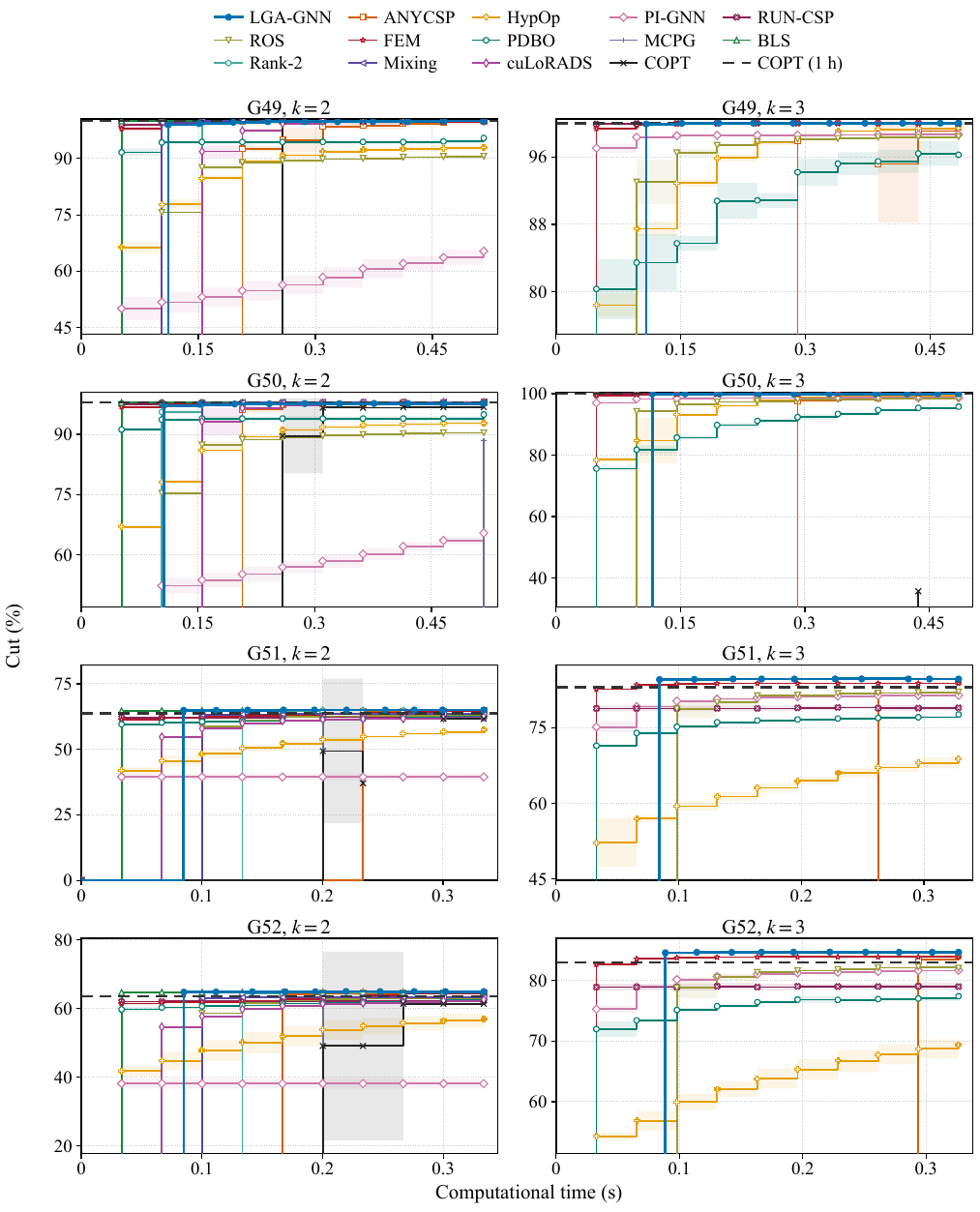}
  \caption{Objective--time results on Gset instances for $k=2,3$. Points show means over five runs, and shaded bands indicate one standard deviation. Dashed horizontal lines show the COPT (1 h) reference.}
  \label{fig:obj-time-gset-k23-07}
\end{figure*}

\begin{figure*}[!p]
  \centering
  \includegraphics[width=\textwidth]{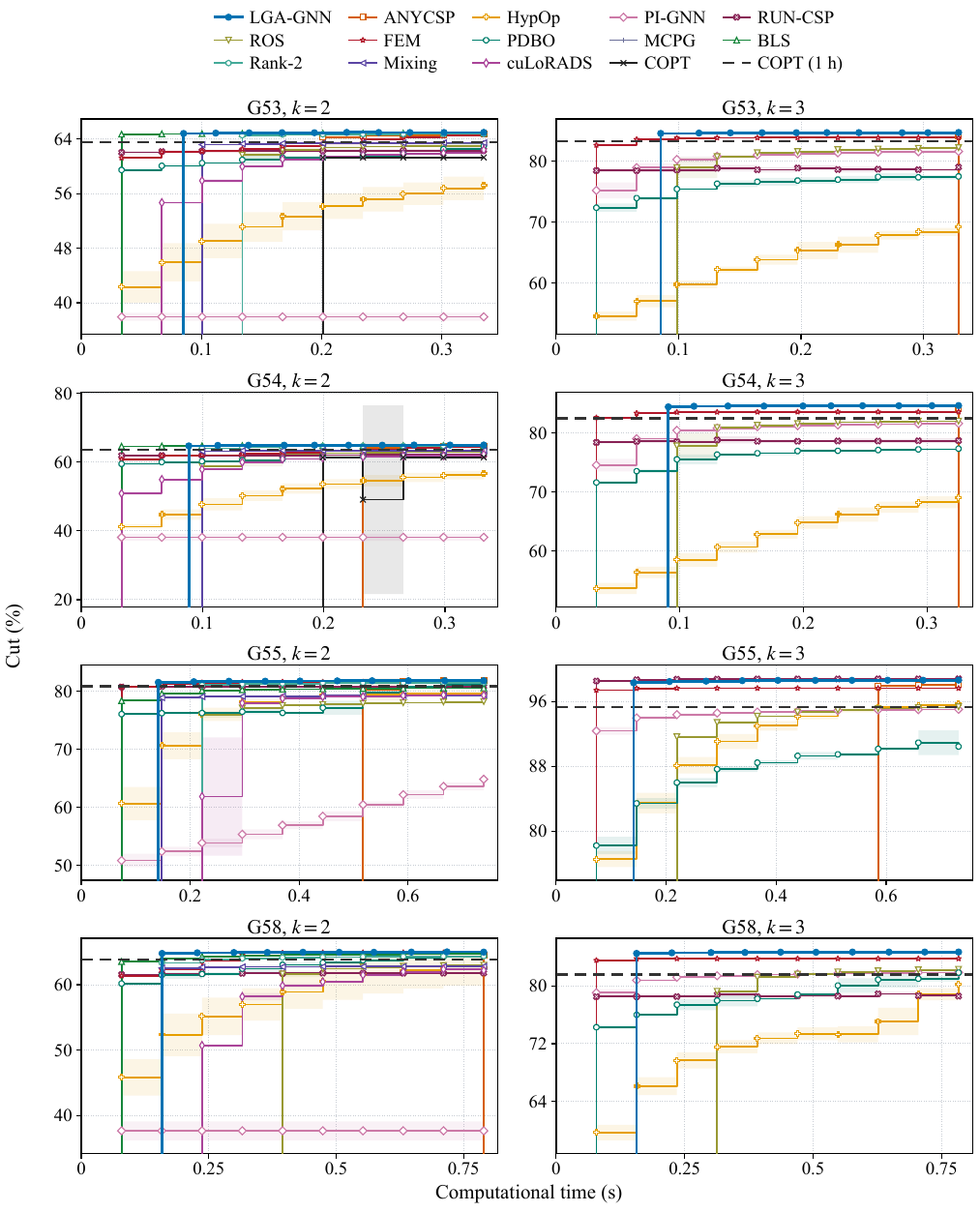}
  \caption{Objective--time results on Gset instances for $k=2,3$. Points show means over five runs, and shaded bands indicate one standard deviation. Dashed horizontal lines show the COPT (1 h) reference.}
  \label{fig:obj-time-gset-k23-08}
\end{figure*}

\begin{figure*}[!p]
  \centering
  \includegraphics[width=\textwidth]{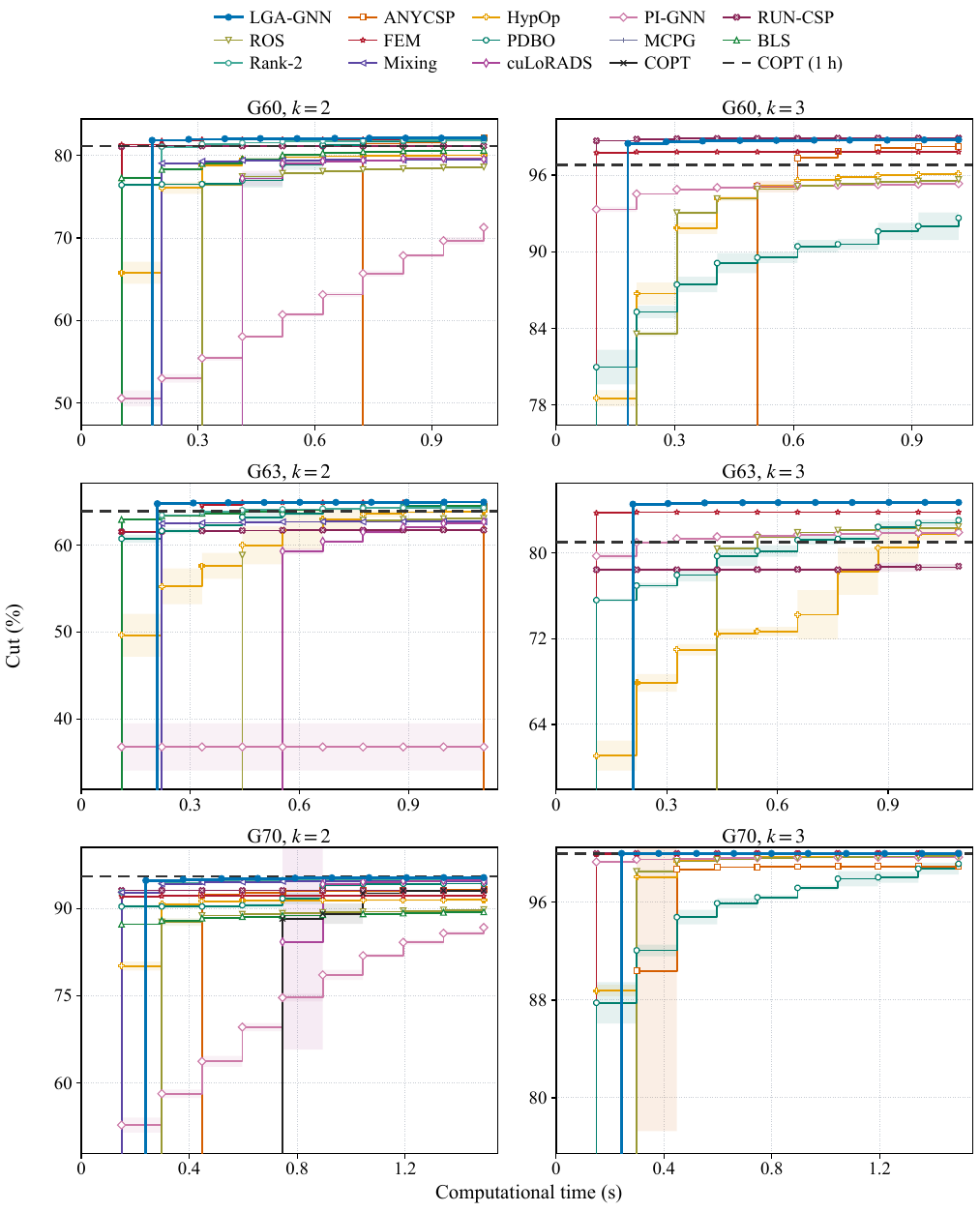}
  \caption{Objective--time results on Gset instances for $k=2,3$. Points show means over five runs, and shaded bands indicate one standard deviation. Dashed horizontal lines show the COPT (1 h) reference.}
  \label{fig:obj-time-gset-k23-09}
\end{figure*}

\begin{figure*}[!p]
  \centering
  \includegraphics[width=\textwidth]{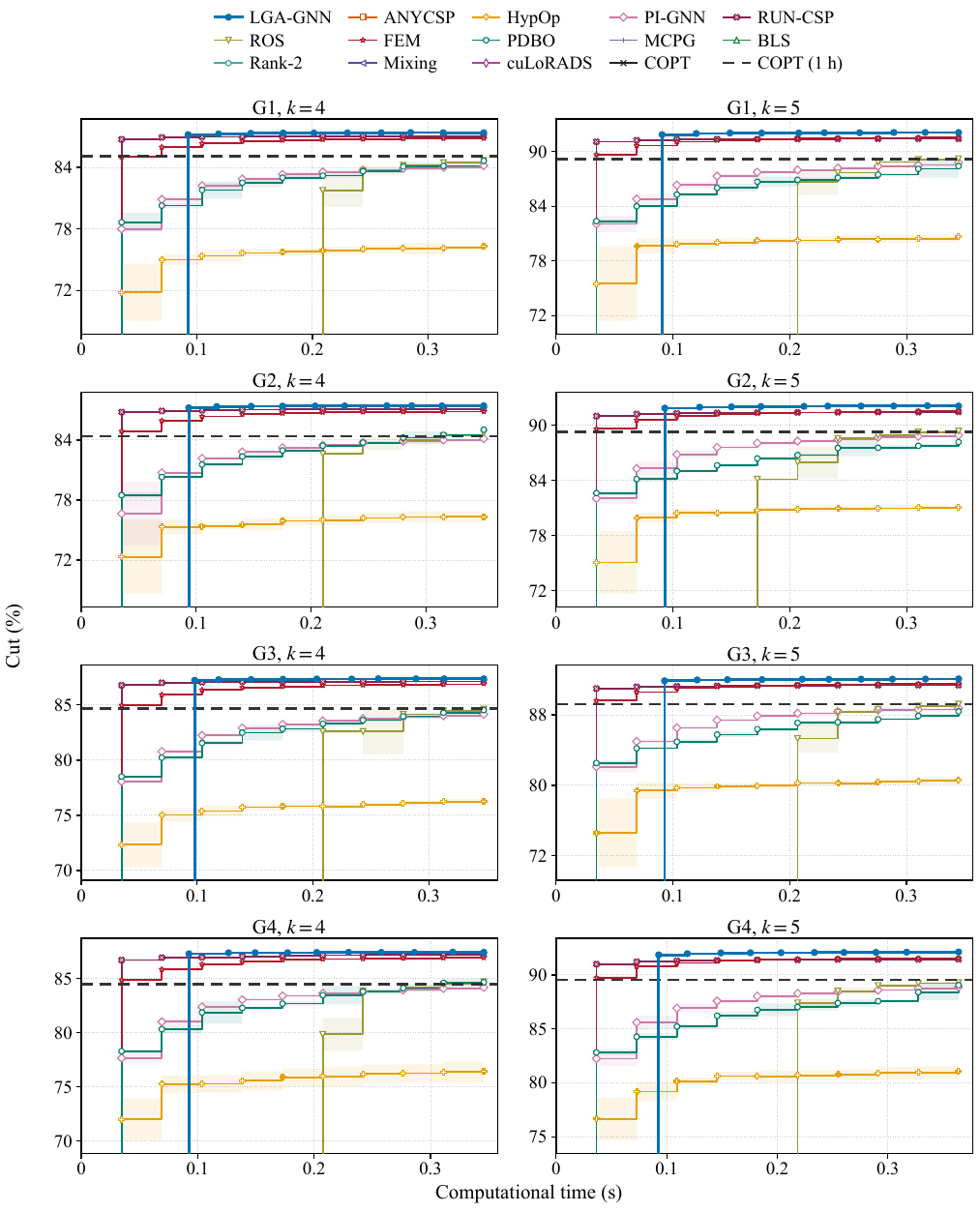}
  \caption{Objective--time results on Gset instances for $k=4,5$. Points show means over five runs, and shaded bands indicate one standard deviation. Dashed horizontal lines show the COPT (1 h) reference.}
  \label{fig:obj-time-gset-k45-01}
\end{figure*}

\begin{figure*}[!p]
  \centering
  \includegraphics[width=\textwidth]{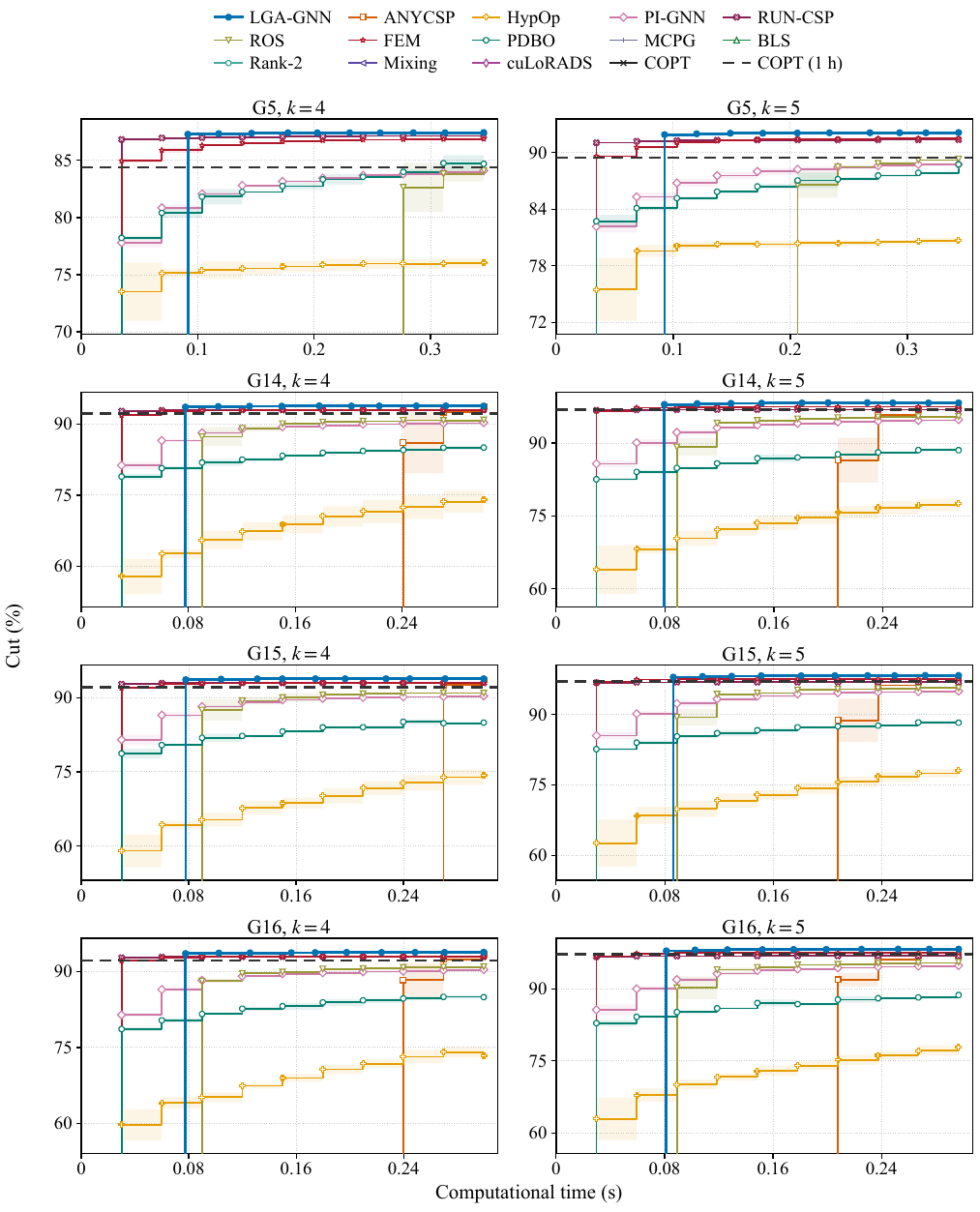}
  \caption{Objective--time results on Gset instances for $k=4,5$. Points show means over five runs, and shaded bands indicate one standard deviation. Dashed horizontal lines show the COPT (1 h) reference.}
  \label{fig:obj-time-gset-k45-02}
\end{figure*}

\begin{figure*}[!p]
  \centering
  \includegraphics[width=\textwidth]{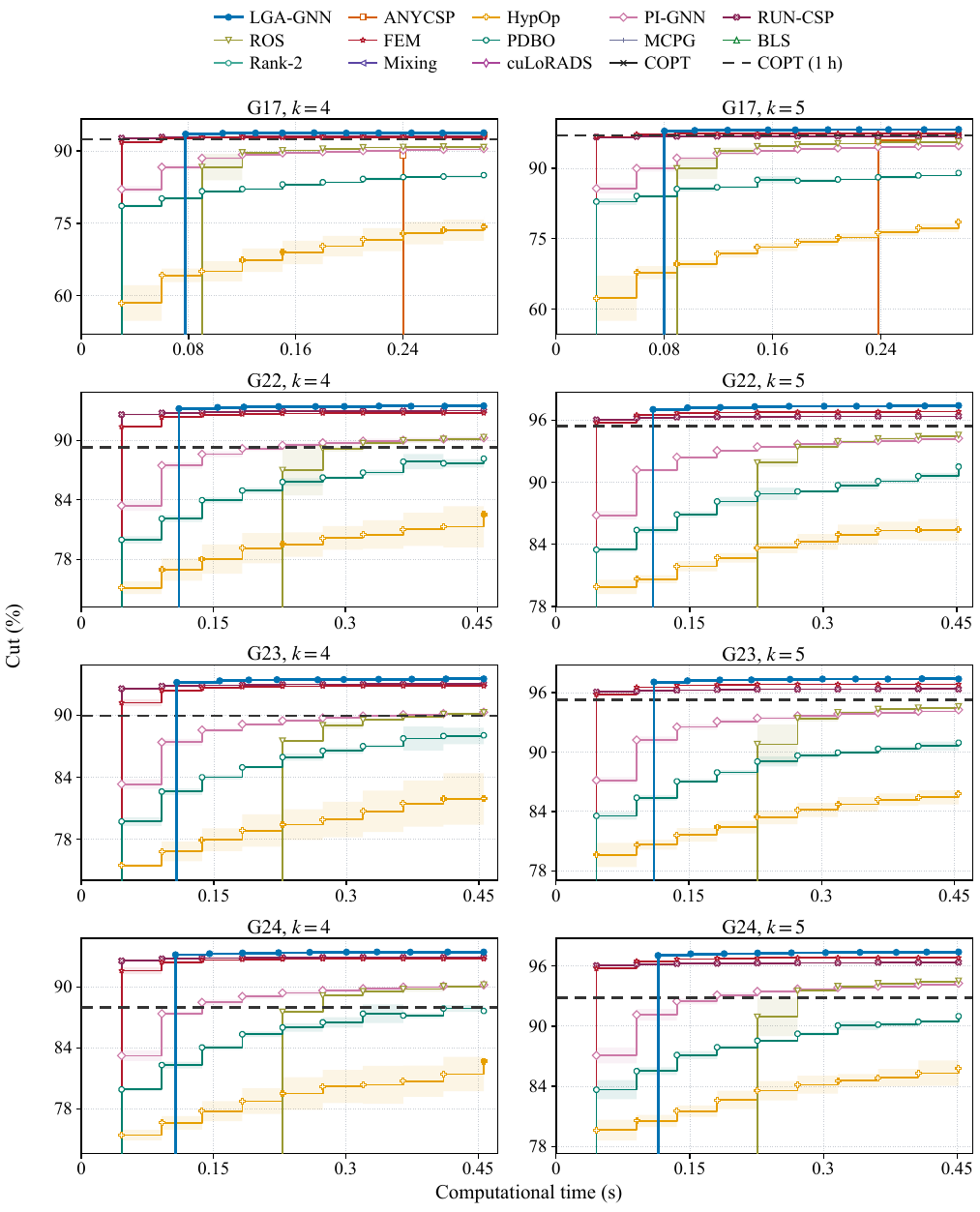}
  \caption{Objective--time results on Gset instances for $k=4,5$. Points show means over five runs, and shaded bands indicate one standard deviation. Dashed horizontal lines show the COPT (1 h) reference.}
  \label{fig:obj-time-gset-k45-03}
\end{figure*}

\begin{figure*}[!p]
  \centering
  \includegraphics[width=\textwidth]{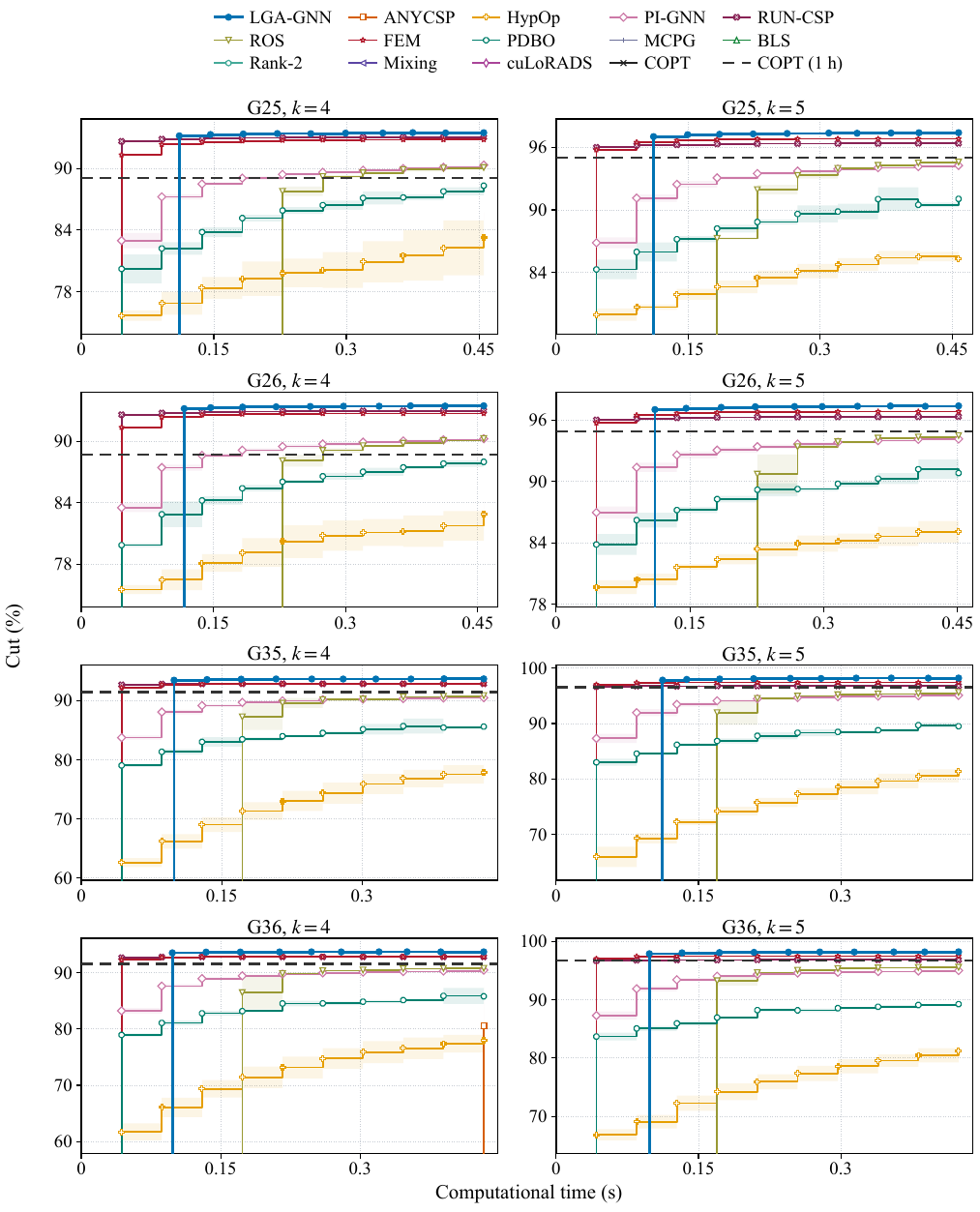}
  \caption{Objective--time results on Gset instances for $k=4,5$. Points show means over five runs, and shaded bands indicate one standard deviation. Dashed horizontal lines show the COPT (1 h) reference.}
  \label{fig:obj-time-gset-k45-04}
\end{figure*}

\begin{figure*}[!p]
  \centering
  \includegraphics[width=\textwidth]{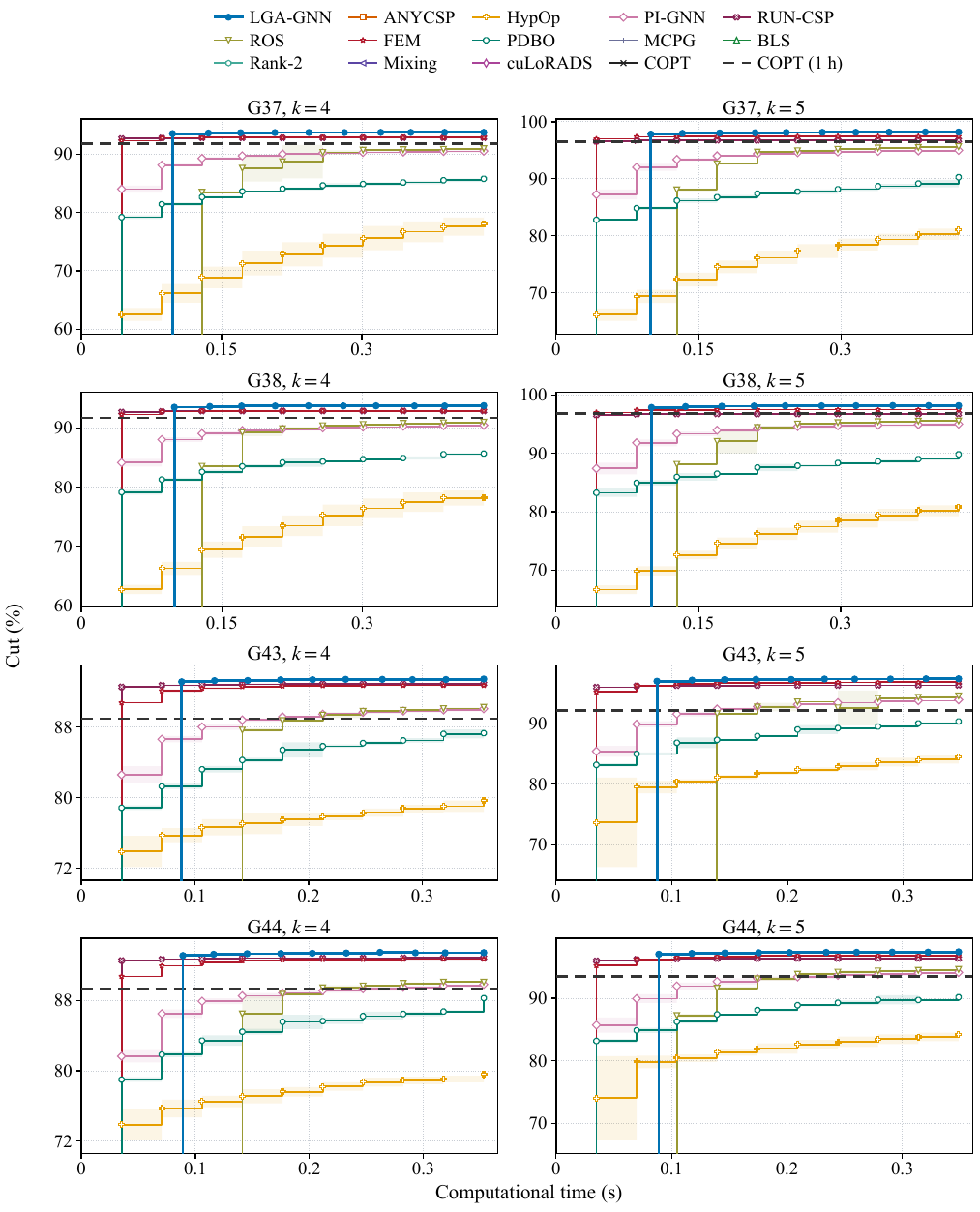}
  \caption{Objective--time results on Gset instances for $k=4,5$. Points show means over five runs, and shaded bands indicate one standard deviation. Dashed horizontal lines show the COPT (1 h) reference.}
  \label{fig:obj-time-gset-k45-05}
\end{figure*}

\begin{figure*}[!p]
  \centering
  \includegraphics[width=\textwidth]{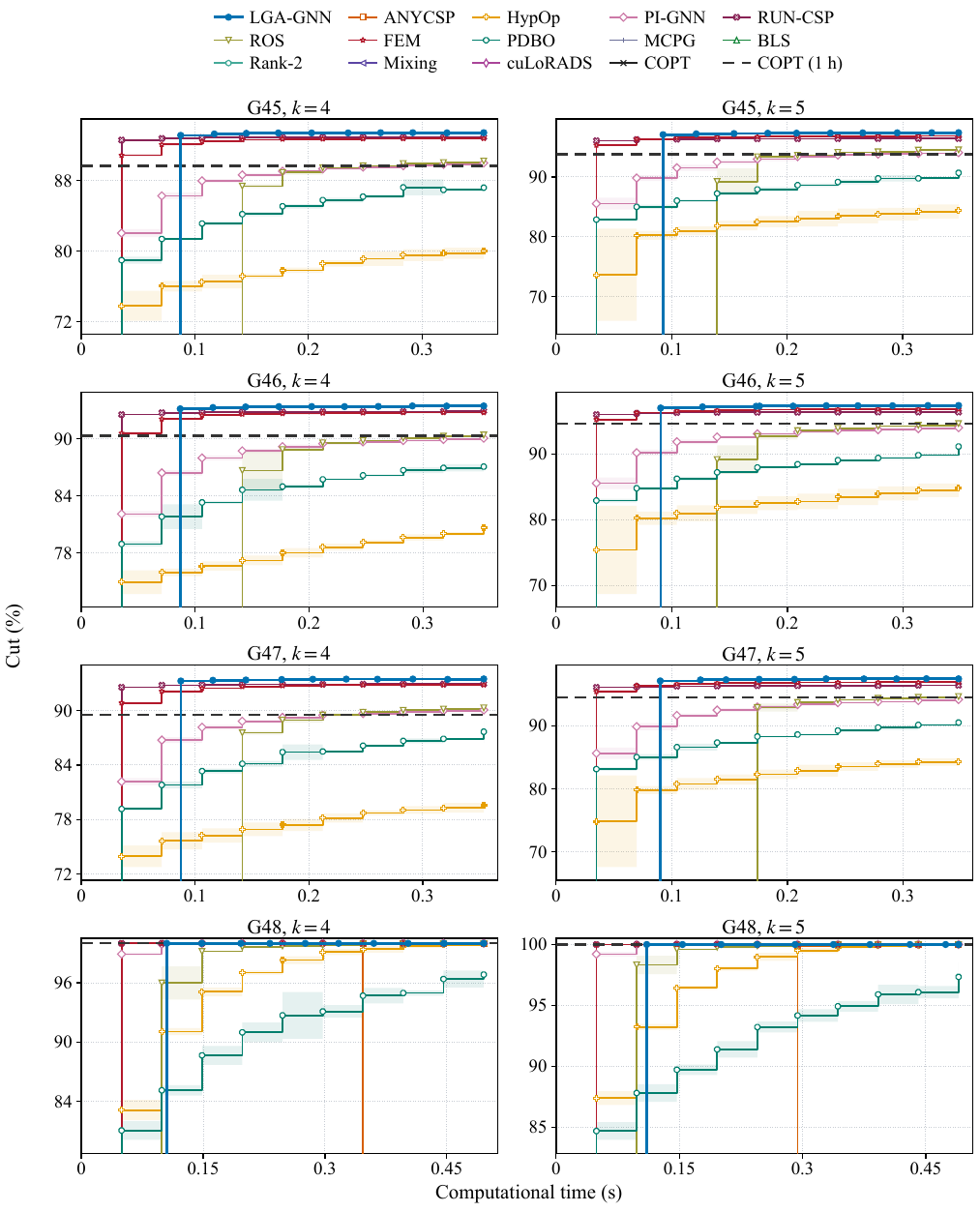}
  \caption{Objective--time results on Gset instances for $k=4,5$. Points show means over five runs, and shaded bands indicate one standard deviation. Dashed horizontal lines show the COPT (1 h) reference.}
  \label{fig:obj-time-gset-k45-06}
\end{figure*}

\begin{figure*}[!p]
  \centering
  \includegraphics[width=\textwidth]{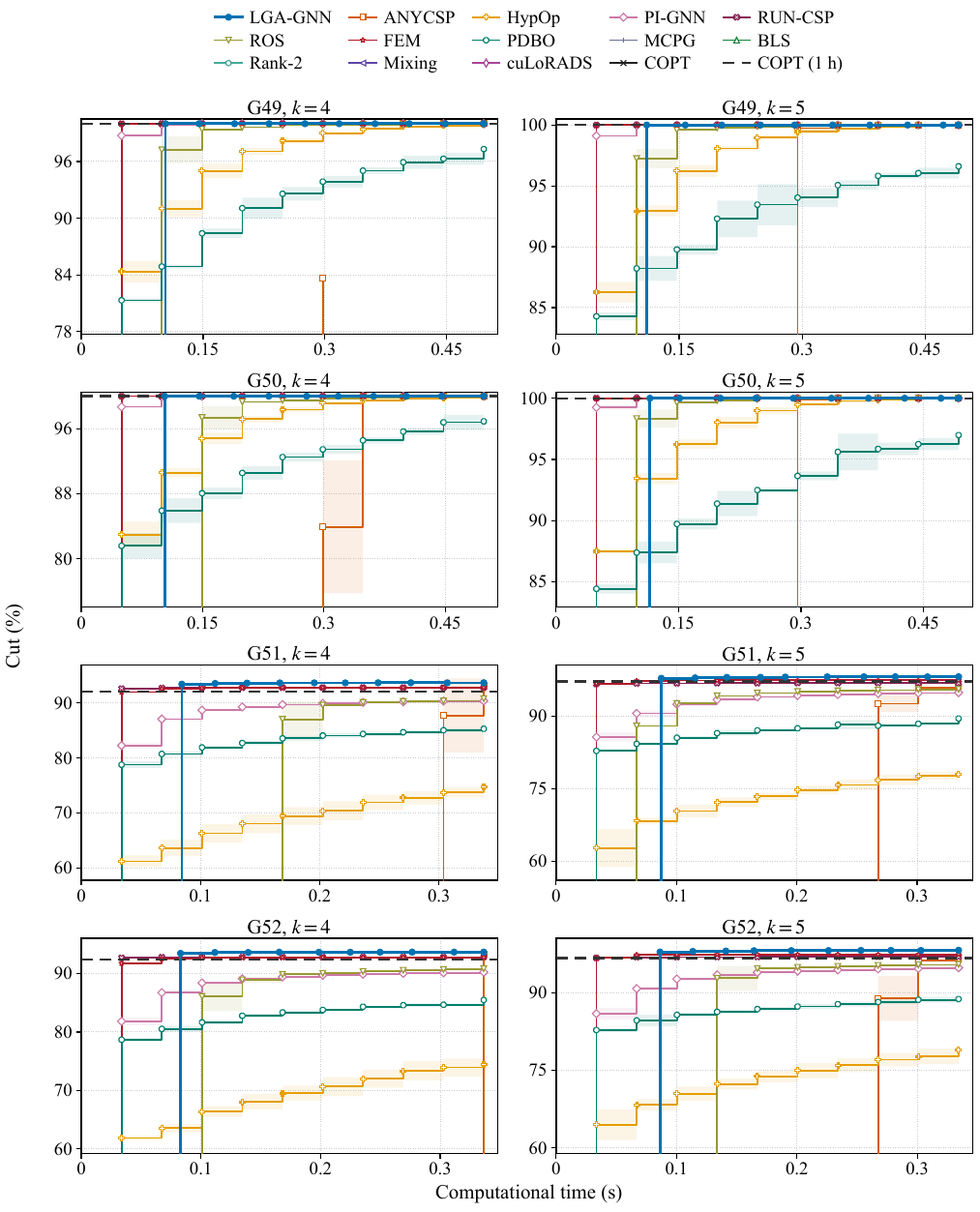}
  \caption{Objective--time results on Gset instances for $k=4,5$. Points show means over five runs, and shaded bands indicate one standard deviation. Dashed horizontal lines show the COPT (1 h) reference.}
  \label{fig:obj-time-gset-k45-07}
\end{figure*}

\begin{figure*}[!p]
  \centering
  \includegraphics[width=\textwidth]{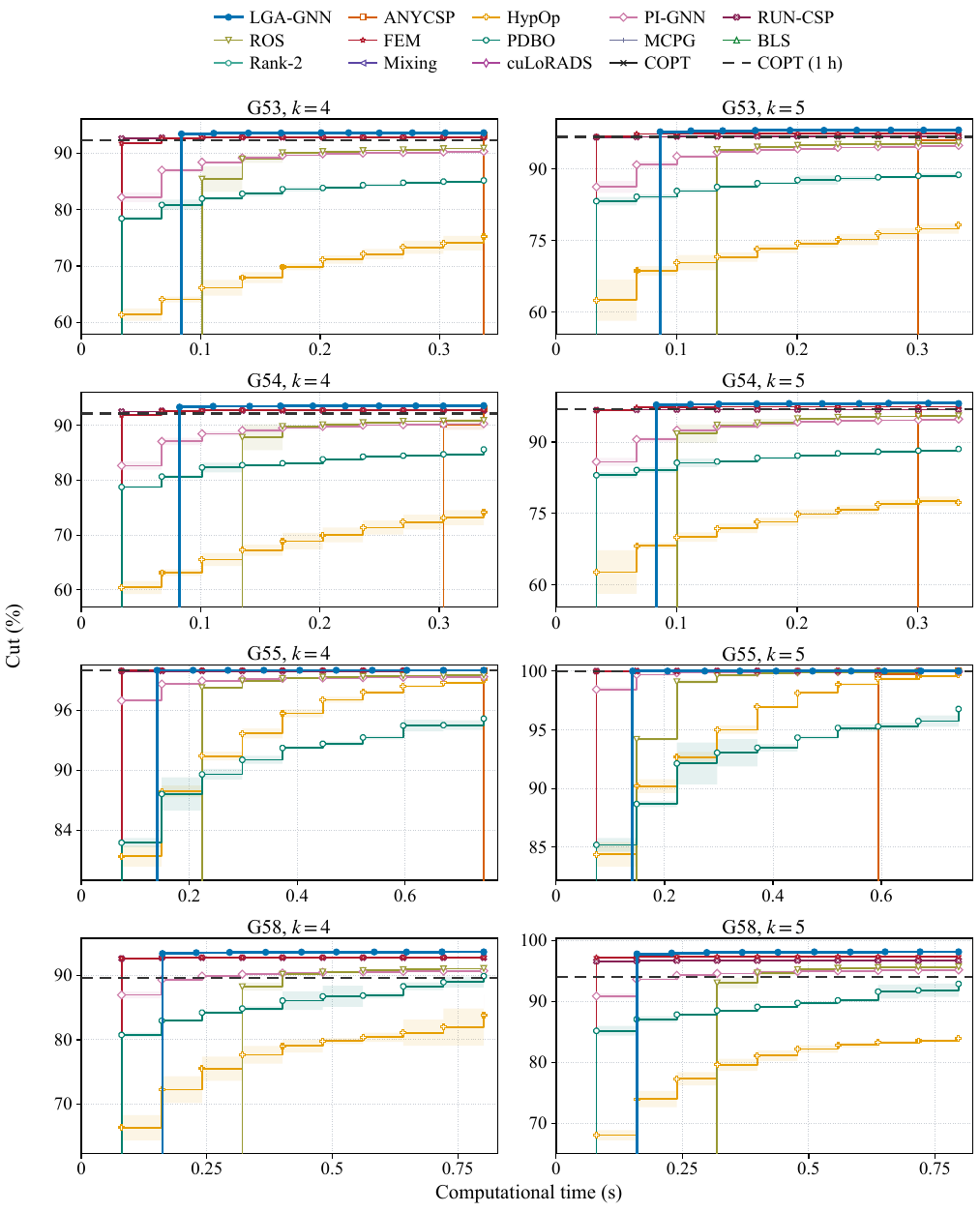}
  \caption{Objective--time results on Gset instances for $k=4,5$. Points show means over five runs, and shaded bands indicate one standard deviation. Dashed horizontal lines show the COPT (1 h) reference.}
  \label{fig:obj-time-gset-k45-08}
\end{figure*}

\begin{figure*}[!p]
  \centering
  \includegraphics[width=\textwidth]{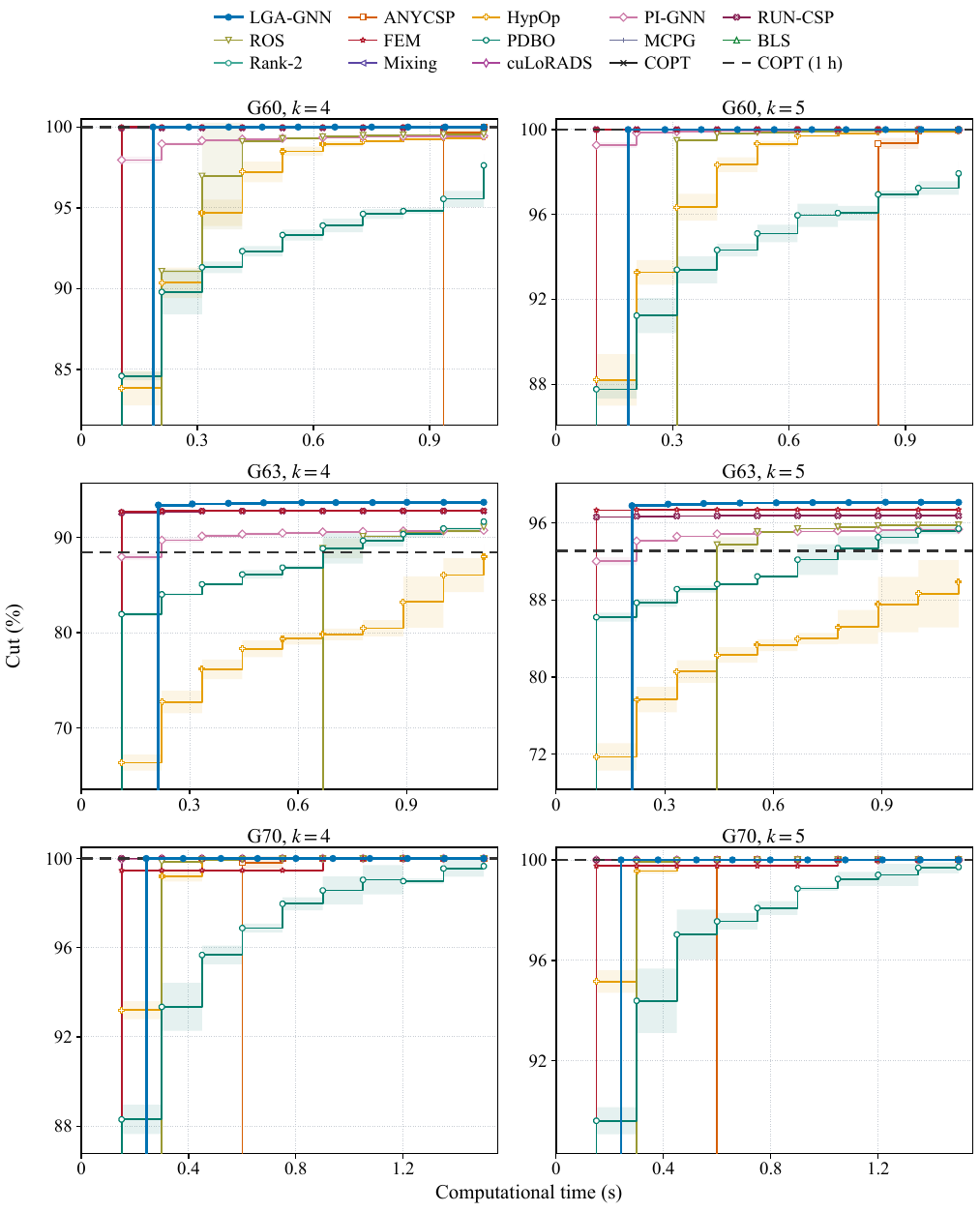}
  \caption{Objective--time results on Gset instances for $k=4,5$. Points show means over five runs, and shaded bands indicate one standard deviation. Dashed horizontal lines show the COPT (1 h) reference.}
  \label{fig:obj-time-gset-k45-09}
\end{figure*}

\begin{figure*}[!p]
  \centering
  \includegraphics[width=\textwidth]{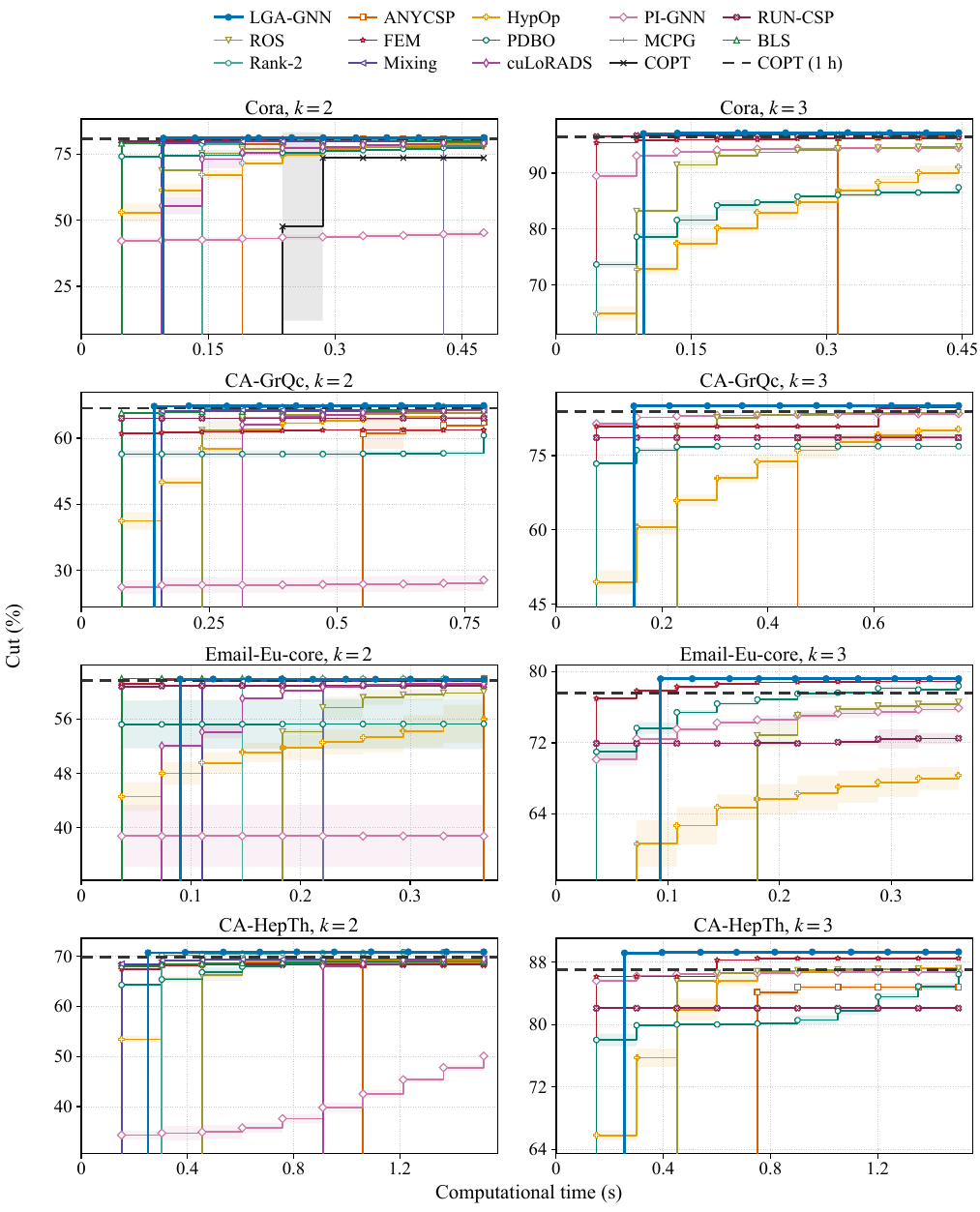}
  \caption{Objective--time results on real-world instances for $k=2,3$. Points show means over five runs, and shaded bands indicate one standard deviation. Dashed horizontal lines show the COPT (1 h) reference.}
  \label{fig:obj-time-realworld-k23-01}
\end{figure*}

\begin{figure*}[!p]
  \centering
  \includegraphics[width=\textwidth]{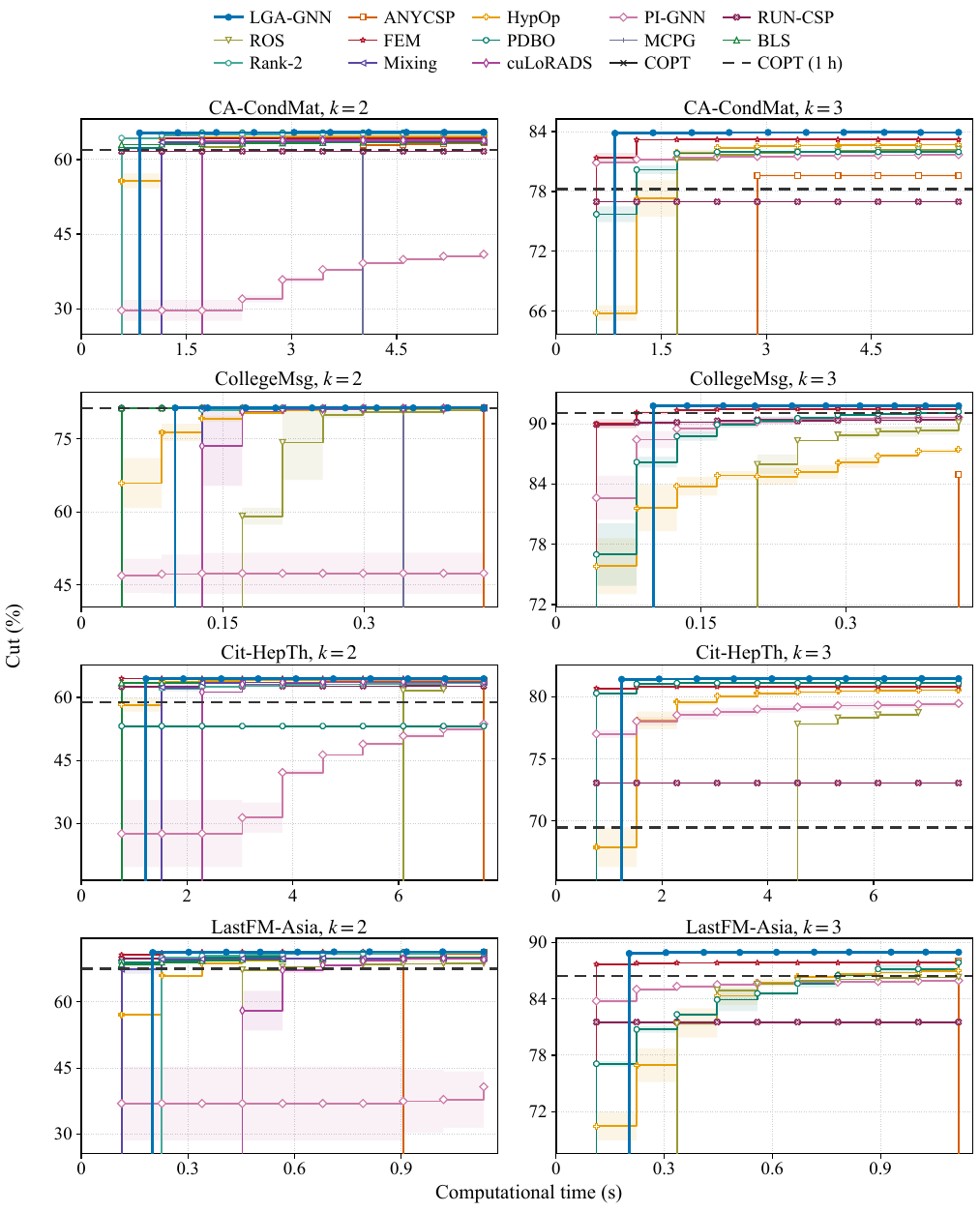}
  \caption{Objective--time results on real-world instances for $k=2,3$. Points show means over five runs, and shaded bands indicate one standard deviation. Dashed horizontal lines show the COPT (1 h) reference.}
  \label{fig:obj-time-realworld-k23-02}
\end{figure*}

\begin{figure*}[!p]
  \centering
  \includegraphics[width=\textwidth]{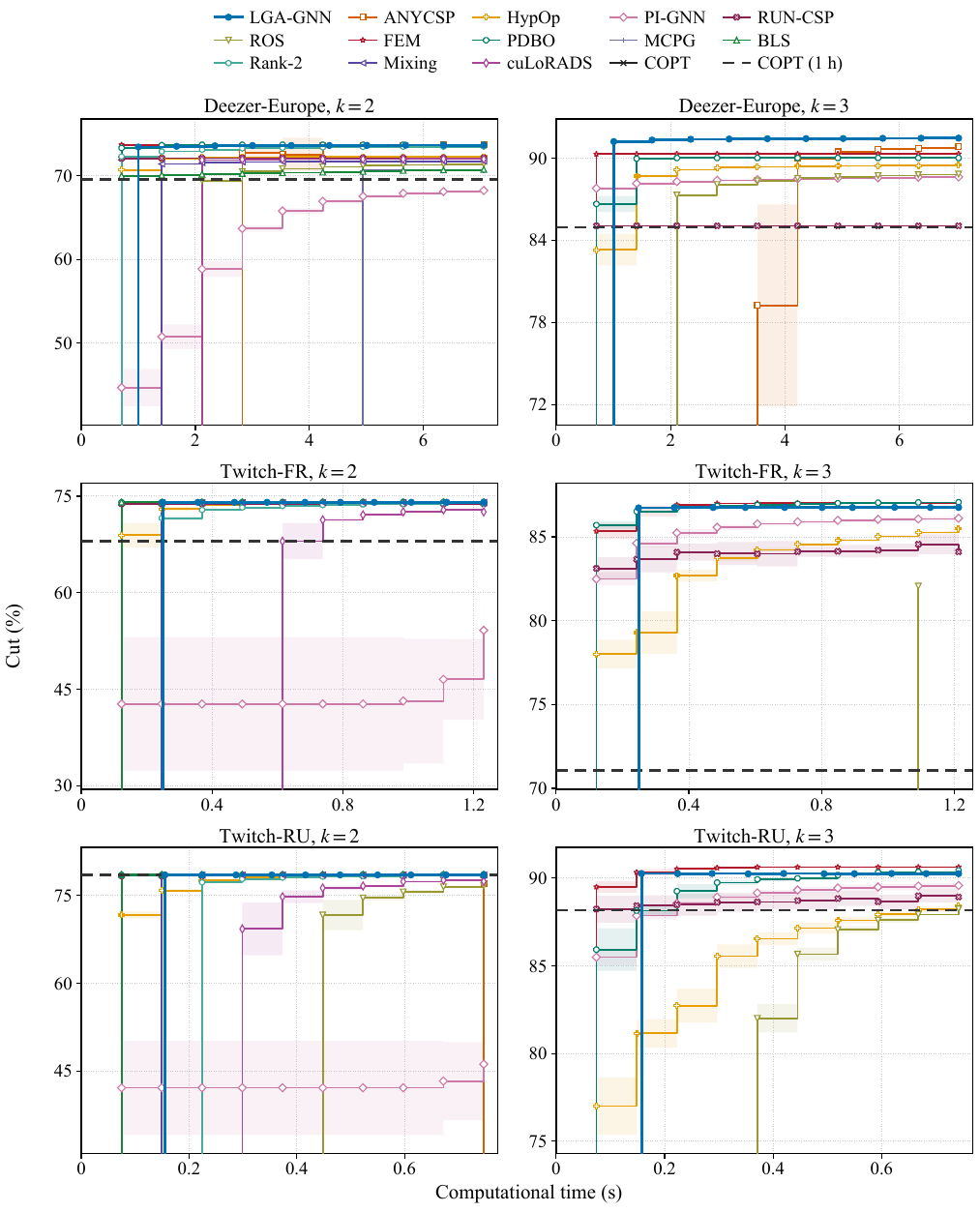}
  \caption{Objective--time results on real-world instances for $k=2,3$. Points show means over five runs, and shaded bands indicate one standard deviation. Dashed horizontal lines show the COPT (1 h) reference.}
  \label{fig:obj-time-realworld-k23-03}
\end{figure*}

\begin{figure*}[!p]
  \centering
  \includegraphics[width=\textwidth]{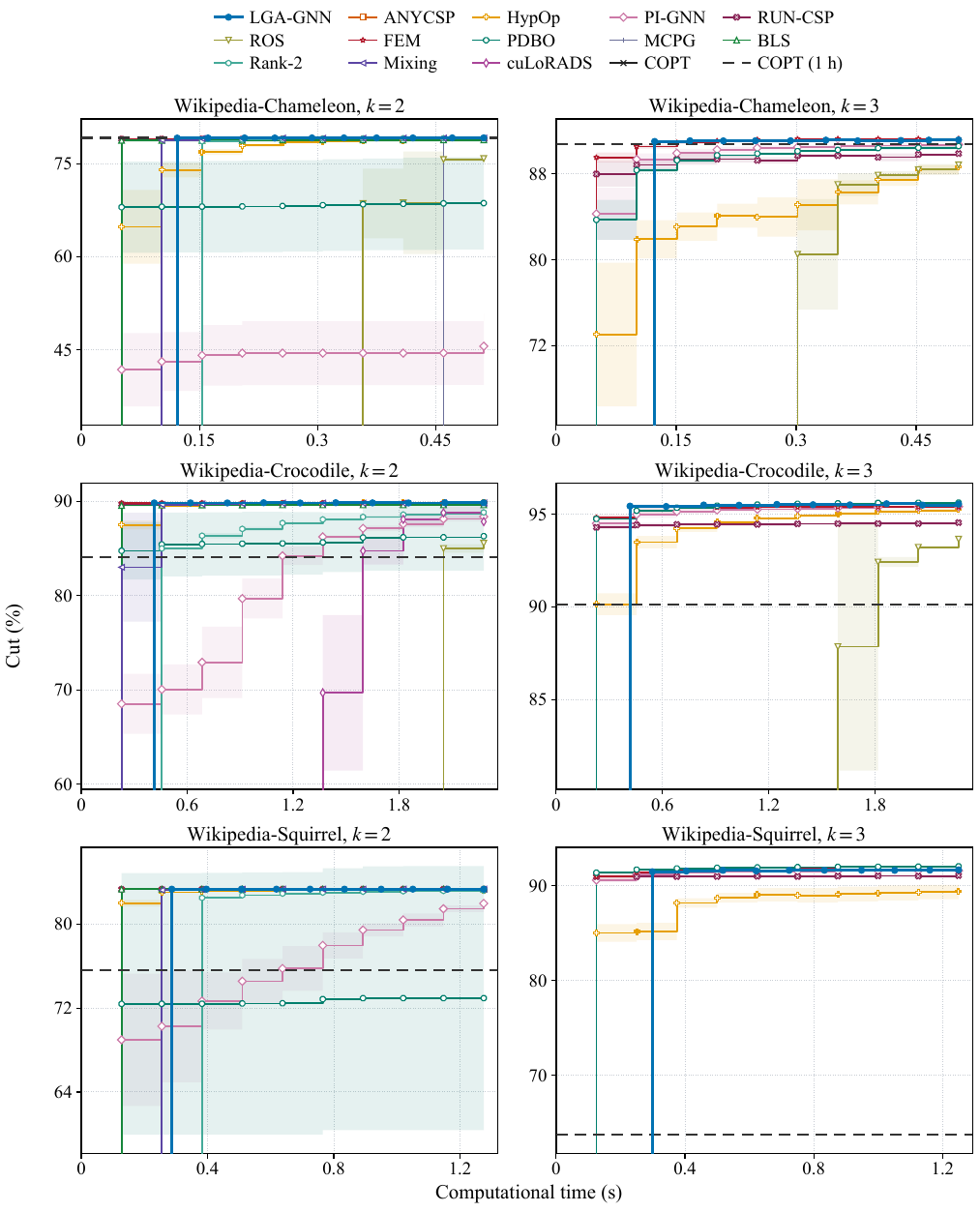}
  \caption{Objective--time results on real-world instances for $k=2,3$. Points show means over five runs, and shaded bands indicate one standard deviation. Dashed horizontal lines show the COPT (1 h) reference.}
  \label{fig:obj-time-realworld-k23-04}
\end{figure*}

\begin{figure*}[!p]
  \centering
  \includegraphics[width=\textwidth]{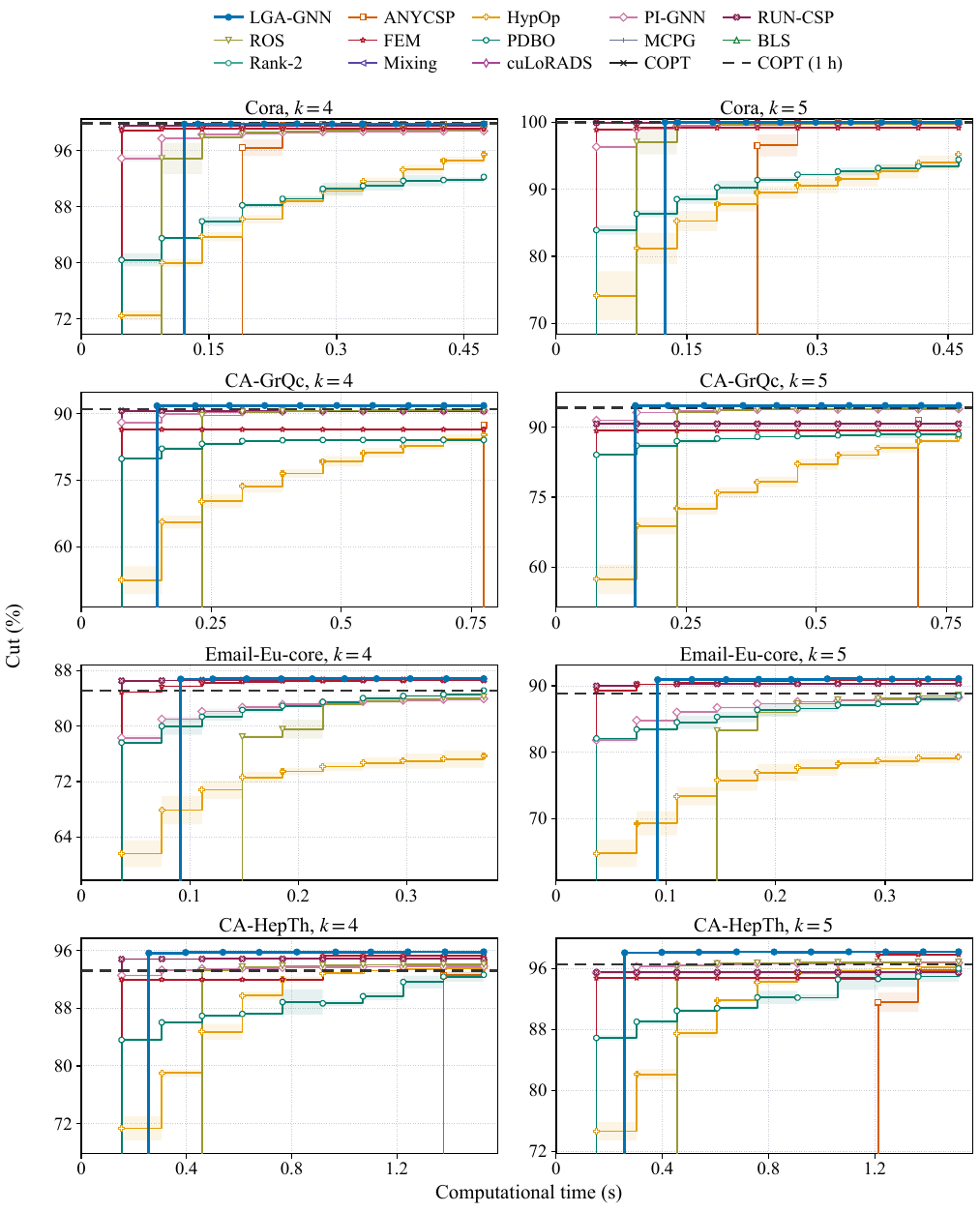}
  \caption{Objective--time results on real-world instances for $k=4,5$. Points show means over five runs, and shaded bands indicate one standard deviation. Dashed horizontal lines show the COPT (1 h) reference.}
  \label{fig:obj-time-realworld-k45-01}
\end{figure*}

\begin{figure*}[!p]
  \centering
  \includegraphics[width=\textwidth]{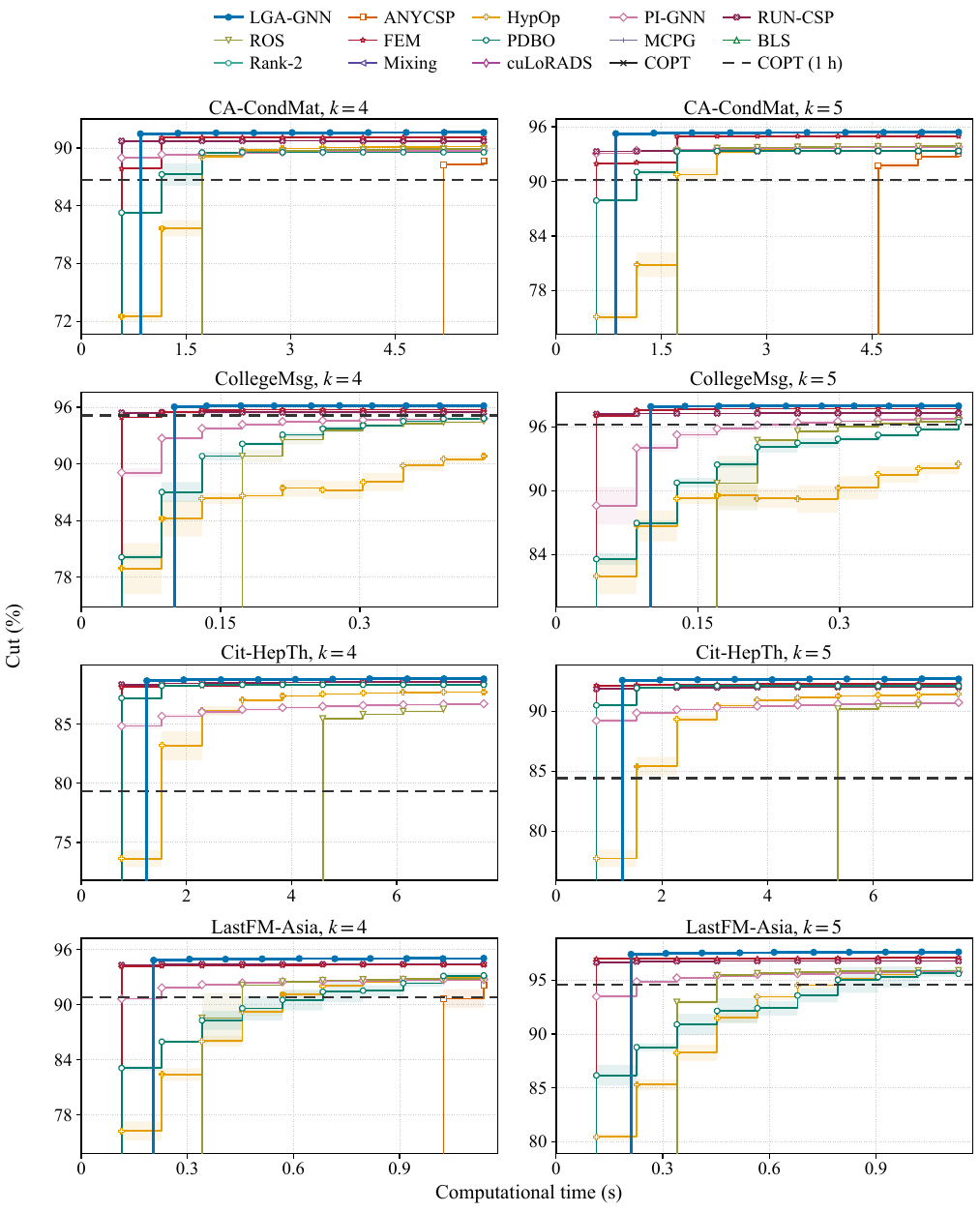}
  \caption{Objective--time results on real-world instances for $k=4,5$. Points show means over five runs, and shaded bands indicate one standard deviation. Dashed horizontal lines show the COPT (1 h) reference.}
  \label{fig:obj-time-realworld-k45-02}
\end{figure*}

\begin{figure*}[!p]
  \centering
  \includegraphics[width=\textwidth]{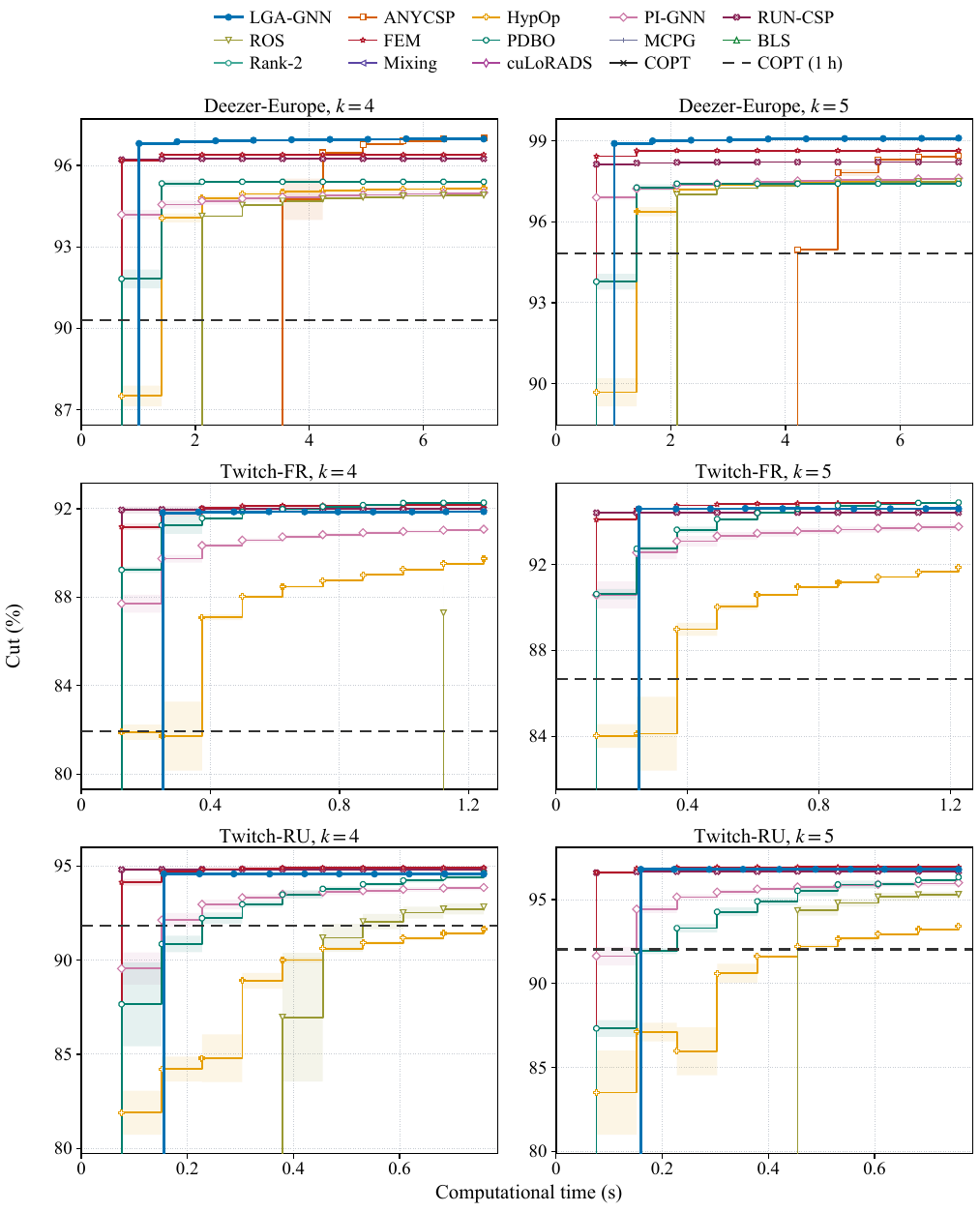}
  \caption{Objective--time results on real-world instances for $k=4,5$. Points show means over five runs, and shaded bands indicate one standard deviation. Dashed horizontal lines show the COPT (1 h) reference.}
  \label{fig:obj-time-realworld-k45-03}
\end{figure*}

\begin{figure*}[!p]
  \centering
  \includegraphics[width=\textwidth]{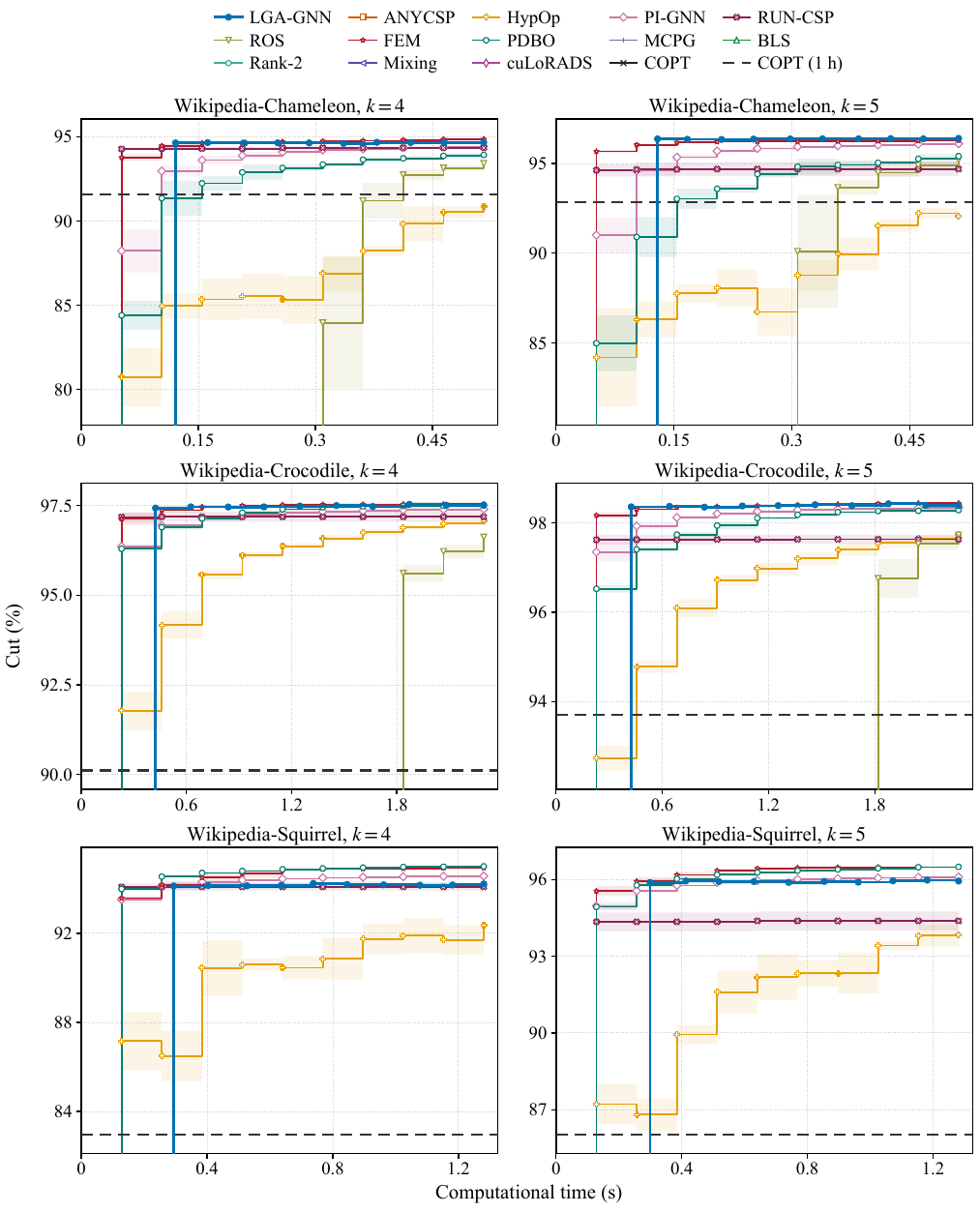}
  \caption{Objective--time results on real-world instances for $k=4,5$. Points show means over five runs, and shaded bands indicate one standard deviation. Dashed horizontal lines show the COPT (1 h) reference.}
  \label{fig:obj-time-realworld-k45-04}
\end{figure*}